\documentclass{article}


\usepackage{xspace}
\usepackage[normalem]{ulem}
\usepackage{soul}
\usepackage{agenticlearning-xelatex}
\usepackage{threeparttable}
\usepackage{placeins}
\newcommand{\bl}[1]{\textsuperscript{[#1]}}

\newcommand{\name}{\textit{Canonical}\xspace}

\shorttitle{Canonical Observation Pretraining for Visuomotor Control}
\shortauthor{Yeung, Hoang, Zhao \& Ren}

\title{Canonical Observation Pretraining for Visuomotor Control}

\author{
  Yuen-Hei Yeung, Christopher Hoang, Zifan Zhao, and Mengye Ren \\
  New York University \\
  \texttt{\{yy5259, ch3451, zz4330, mengye\}@nyu.edu}\\  \url{https://agenticlearning.ai/canonical/}
}

\begin{document}
\maketitle

\begin{abstract}
Visuomotor policies learned from human demonstrations are brittle to camera viewpoint changes. Existing remedies each make a different assumption: novel-view synthesis requires a rendering pipeline, equivariant architectures require 3D inputs or symmetry hard-coded into the network, and view-invariant pretraining requires only multi-view RGB but does not model how a viewpoint change acts on the features.
We present \textbf{\name}, a self-supervised pretraining method that instead keeps viewpoint as a recoverable latent factor.
It models camera viewpoint change as a rotation in SO(3) and warps features into a shared canonical frame before passing them to a standard behavior cloning policy that needs no viewpoint-specific changes.
In pretraining, the model receives multi-view RGB and one rotation label per camera.
At deployment, an angle predictor recovers the rotation from the image itself, requiring no pose information.
On vision-only LIBERO-Goal, \name generalizes to viewpoints unseen by the policy, reaching $78\%$ success on completely novel views versus 50\% for the strongest multi-view baseline.
On MetaWorld, \name is the only tested visual representation that does not degrade a proprioceptive policy under viewpoint shift.
When extended to a real-world xArm robot, it remains the strongest method from viewpoints unseen during policy training.
\end{abstract}

\section{Introduction}
Visual pretraining underlies the standard recipe for acquiring robotic manipulation skills via imitation learning from human demonstrations~\citep{chi2024diffusionpolicy,lee2024behavior}.
Because these demonstrations are expensive to collect, visual pretraining approaches, ranging from Internet-scale pre-training~\citep{nair2023r3m,Xiao2022mvp,Radosavovic2022mvp,majumdar2023vc1} to in-domain self-supervised objectives that learn directly from demonstration trajectories~\citep{cui2024dynamo, Chen_2025_Moto}, aim to learn representations that enable downstream policies to generalize better.

Unlike visual representations trained on large datasets, policies often learn from limited demonstration trials and can be brittle under common distribution shifts, such as changes in camera viewpoint, object placement, or embodiment configuration, causing large performance drops~\citep{chen2024roviaug,jiang2025knowyourcamera,xie2024generalization}.
In particular, systematic evaluations show that camera viewpoint shifts can deteriorate policy success rates from 80--90\% to below 30\%~\citep{fei2025liberoplus,peri2024pointcloud}, a failure mode that persists across policy architectures and evaluations.
Existing visuomotor pretraining methods do not address this failure mode directly. 

Prior work has tackled viewpoint robustness by expanding coverage through augmentation or novel-view synthesis~\citep{chen2024roviaug,tian2024view}, hard-coding geometric symmetries into the architecture~\citep{wang2022so2equivariant,wang2024equidiff}, or factoring viewpoint out of the policy's representation~\citep{pang2025reviwo,jeong2026vila} (full taxonomy in Section~\ref{sec:related_work}).
These approaches typically rely on external generative models, known test-time pose or a symmetry group fixed in advance, or an invariance objective, and none uses a learned rotation-conditioned operator in the policy-facing feature space.

\begin{figure*}[t!]
    \centering
    \includegraphics[width=0.95\linewidth]{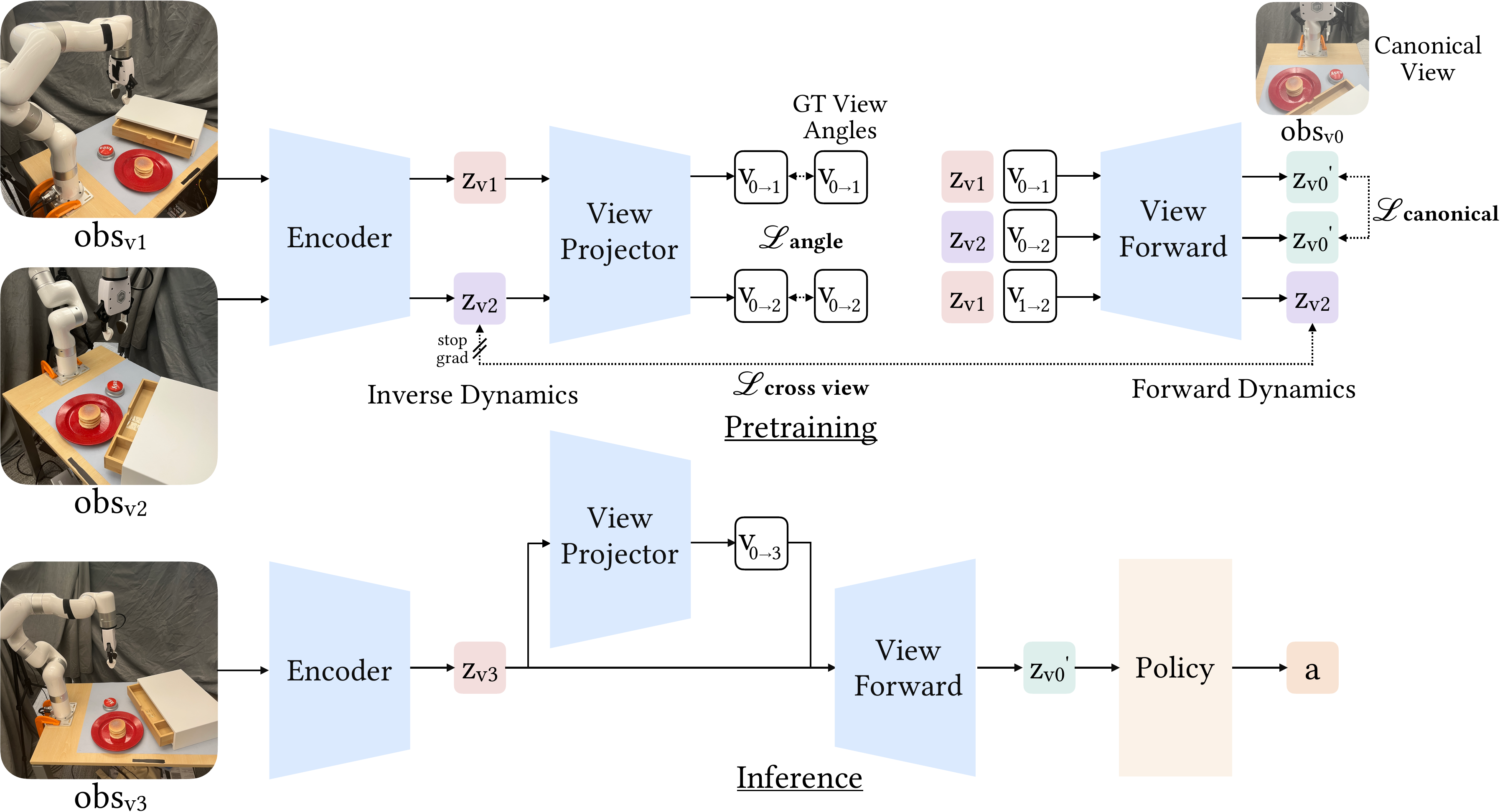}
    \caption{
        \textbf{\name pretraining and inference.}
        \textbf{(Top) Pretraining.} Paired views are encoded. The view predictor $g_\omega$ (``View Projector'') estimates each camera's rotation $\mathbf{R}_k$ relative to the canonical view (drawn as $v_{0\to k}$), and the view forward module warps features across views and, conditioned on $\mathbf{R}_k^\top$, to the canonical frame. $\mathcal{L}_{\mathrm{canonical}}$ aligns the two canonical predictions with each other ($\mathrm{obs}_{v_0}$ is shown for reference, not as a target), alongside the angle loss and the variance and covariance terms of VICReg (Section~\ref{sec:pretraining}).
        \textbf{(Bottom) Inference.} The same modules infer the rotation of an arbitrary-viewpoint observation and warp its features to $\hat{\mathbf{z}}^{\mathrm{can}}$ (drawn as $\mathbf{z}'_{v_0}$), the input the policy was trained on (Section~\ref{sec:policy_training}).
    }
    \label{fig:canon_diagram}
\end{figure*}

Prior latent-dynamics, equivariant self-supervised learning (SSL), and multi-view representation-learning methods motivate preserving transformation structure rather than enforcing invariance~\citep{cui2024dynamo,aubret2024self,suau2023duet,dangovski2022equivariant,keller2022homomorphic,gao2021multiview, xiong2021flowequivariance}. 

Rather than discarding viewpoint information through invariance, we propose to predict this information and use it to transform the visual features into a canonical space.
In this paper, we present \textbf{\name}, a self-supervised framework that maps observations in latent space from any camera viewpoint into a shared canonical feature space.
At test-time, the encoder self-calibrates by inferring the camera rotation directly from observations and rotating features to the canonical view, without requiring external pose information.
This enables single-viewpoint policies to generalize to camera angles unseen by the policy.
Figure~\ref{fig:canon_diagram} illustrates the full pretraining and inference pipeline.

We evaluate \name on MetaWorld~\citep{yu2020metaworld} and LIBERO-Goal~\citep{liu2023libero} benchmarks under systematic viewpoint perturbations, targeting generalization to camera angles unseen by the policy, including angles outside the encoder pretraining pool.
On out-of-distribution views, \name
substantially outperforms the strongest multi-view baseline on vision-only LIBERO-Goal and visuo-proprioceptive MetaWorld. Under viewpoint shift, its performance is robust, while the in-domain SSL baseline remains weak.

In summary, our contributions are:
\begin{enumerate}
  \setlength{\itemsep}{0pt}
  \setlength{\parskip}{0pt}
  \setlength{\topsep}{0pt}
  \item We propose \name, a self-supervised framework that models camera viewpoint change as a latent rotation operator, making single-viewpoint policies robust to camera angles unseen by the policy without viewpoint-specific changes to the policy.
  \item We show consistent viewpoint-generalization advantages: absolute gains over SSL and view-invariant baselines on LIBERO-Goal and xArm, and no degradation under viewpoint shift on MetaWorld.
  \item Through ablations and representation-level analysis, we show that removing the canonical warp 
  greatly reduces performance and identify that camera placement is more impactful than camera count.

\end{enumerate}

\section{Related Work}
\label{sec:related_work}

\textbf{Equivariant and Geometric Robot Learning.} Incorporating geometric inductive biases through equivariant neural networks improves sample efficiency and generalization~\citep{wang2022so2equivariant, wang2022onrobot}, extending from early $\text{SE}(2)$ symmetries in spatial action spaces~\citep{wang2021equivariant, huang2022equivariant_transporter} to $\text{SO}(3)$ and $\text{SE}(3)$ symmetries for 6-DoF manipulation~\citep{wang2024equidiff, tie2025etseed, yang2024equibot, yang2024equivact}, typically via specialized architectures such as steerable convolutions or spherical projections~\citep{hu2025isp} operating on structured 3D inputs like point clouds or voxels~\citep{wang2024rise}. Recent work such as RAVEN~\citep{klee2026raven} and ISP~\citep{hu2025isp} instead achieves equivariance from monocular RGB via ray-based tokenization and spherical projections, but still requires precise camera calibration or complex projection layers. 
Canonical Policy~\citep{zhang2025canonicalpolicy} instead learns a canonical 3D representation of point-cloud observations for an equivariant policy, requiring point-cloud or depth input rather than RGB.
In contrast, \name learns a rotation-conditioned latent transformation rather than enforcing equivariance through architectural constraints, acting on the input representation rather than the policy architecture, so it does not require an equivariant downstream policy.

\textbf{View-Invariant and Multi-View Representations.} A complementary line of work learns implicit view-invariance: ReViWo~\citep{pang2025reviwo} decomposes observations into view-invariant and view-dependent components via a multi-view autoencoder, while VILA~\citep{jeong2026vila} aligns latent action representations across viewpoints through action-guided contrastive objectives. These methods avoid hard-coded geometric constraints, but their objectives reward agreement across viewpoints rather than modeling how camera rotation acts on the latent state, and neither provides a mechanism for estimating camera rotation at inference. Augmentation-based approaches improve robustness through data diversity or explicit camera conditioning~\citep{tian2024view, chen2024roviaug, acar2024multiview, jiang2025knowyourcamera, yang2025invariance, xie2026multicameraviewscalingdataefficient}, at the cost of rendering pipelines, multi-camera hardware, or known pose at test time (Appendix~\ref{app:family_comparison} summarizes what each family of approaches requires and provides). 
An earlier line of work established a related idea for visual navigation: augmenting training data with predicted embeddings at nearby viewpoints via learned equivariant maps~\citep{sharma2022equivariant}. That approach targets small translational viewpoint shifts with known camera poses and augments pre-policy embeddings directly. \name instead targets full $SO(3)$ rotations for manipulation and self-calibrates the rotation from the observation itself, with no known pose at inference.
A closely related family predicts or synthesizes one view from another as a self-supervised signal, either at the pixel level~\citep{liu2023viewsynthesis} or through a rendered 3D-consistent object representation~\citep{hani2020corn}. \name also uses cross-view prediction, but performs it entirely in feature space and passes the resulting canonicalized latent directly to the policy, rather than synthesizing an image. This avoids both test-time rendering and the reconstruction-quality bottleneck between representation and control that pixel-level methods introduce.

\textbf{Self-Supervised Dynamics Pretraining.} Our approach builds upon the DynaMo framework~\citep{cui2024dynamo}, which uses forward and inverse dynamics as a pretext task for visuomotor control.
Broader pretraining methods use internet-scale or egocentric video to build general-purpose encoders~\citep{nair2023r3m, Xiao2022mvp, Radosavovic2022mvp, majumdar2023vc1, tong2022videomae, assran2025vjepa2}, capturing visual features at the cost of domain specificity.
Similar in-domain self-supervised methods have explored auto-encoding 3D transformations between views~\citep{gao2021multiview}, temporal contrast across camera angles~\citep{sermanet2018tcn}, and masked multi-view prediction~\citep{seo2023multiview}.
While DynaMo focuses on temporal transitions, it treats observations from all camera viewpoints uniformly, with no mechanism to exploit the geometric relationship between views.
\name instead uses a forward model to predict viewpoint changes in latent space, conditioned on relative camera rotation.

\section{Canonical Observation Pretraining}
\label{sec:method}
From multi-view robot demonstration data, \name learns a feature space that
supports a rotation-conditioned warp from any one view to a shared canonical frame (Appendix~\ref{app:composition}).
\name consists of (a) a visual encoder, (b) a view predictor, which estimates the camera rotation relative to a canonical viewpoint from encoded latents, and (c) a view forward module that maps encoded latents from one viewpoint to another.
The three modules are trained jointly on self-supervised objectives, namely viewpoint rotation prediction, canonical consistency, and cross-view dynamics prediction, computed between observation latents from different camera rotations, then frozen and used to canonicalize the policy's inputs in both training and deployment (Section~\ref{sec:policy_training}).

\subsection{Preliminaries}
\label{sec:preliminaries}
Let $\mathcal{D}_{\text{pre}} = \{(\mathbf{o}^{v_1}, \mathbf{o}^{v_2}, \mathbf{R}_1, \mathbf{R}_2)\}$ denote a pretraining dataset of synchronized two-view demonstration trajectories.
Each sample consists of image observations from two cameras at rotations $\mathbf{R}_1, \mathbf{R}_2 \in SO(3)$, spanning azimuth and elevation variations.
A downstream policy $\pi$ is trained on a separate dataset $\mathcal{D}_{\text{bc}} = \{(\mathbf{o}, \mathbf{a})\}$ collected from a canonical viewpoint with rotation $\mathbf{R}_0$.
At evaluation, the camera is placed at an unknown rotation $\mathbf{R}_{\text{test}} \in SO(3)$, which may lie outside of the pretraining distribution. 

Following prior work~\citep{zhou2019continuity}, we represent each rotation as a 6D continuous vector $\mathbf{r}(\mathbf{R}) \in \mathbb{R}^6$ formed by concatenating the first two columns of $\mathbf{R}$. This representation is discontinuity-free and well-suited to regression with neural networks (alternative representations ablated in Appendix~\ref{app:rotation_repr}).
The visual encoder $f_\phi$ is shared across all views and timesteps, producing frame-level spatial feature maps $\mathbf{z} \in \mathbb{R}^{d \times H' \times W'}$.
The view predictor and view forward module operate on these spatial maps, applying the rotation-conditioned warp across the feature grid.

We describe the $SO(3)$ instantiation used on MetaWorld and xArm below. LIBERO-Goal, which varies azimuth only, uses a simpler $SO(2)$ instantiation on globally pooled features with a different canonical-loss weighting. Its angle head replaces the $6$D output and geodesic loss with a unit-norm $[\sin\theta, \cos\theta]$ prediction and squared-error loss. Its rotation projector receives each conditioning angle as a flattened $2 \times 2$ matrix (Appendices~\ref{app:impl},~\ref{app:arch_interface}, and~\ref{app:benchmark_adaptive}).
$\mathbf{z}_{v_1}$ and $\mathbf{z}_{v_2}$ denote per-view spatial feature tensors.

\subsection{Viewpoint-Equivariant Pretraining}
\label{sec:pretraining}

\paragraph{View prediction.}
On MetaWorld, a lightweight head $g_{\omega}$ maps the stop-gradiented spatial feature map to a 6D output $\hat{\mathbf{r}} = g_\omega(\overline{\mathbf{z}}) \in \mathbb{R}^6$, where $\overline{(\cdot)}$ denotes stop-gradient~\citep{chen2020simsiam,cui2024dynamo}.
Gram-Schmidt orthonormalization of its two 3D column blocks then maps $\hat{\mathbf{r}}$ to a valid rotation $\hat{\mathbf{R}} \in SO(3)$~\citep{zhou2019continuity}.
The head is supervised by the geodesic distance between the predicted and target rotations,
\begin{equation}
  \mathcal{L}_{\text{angle}}
  =
  \frac{1}{2}
  \sum_{k \in \{1, 2\}}
  \arccos\!\left(
    \frac{\mathrm{tr}(\hat{\mathbf{R}}_k^{\top}\mathbf{R}_k) - 1}{2}
  \right) ,
\end{equation}
where $\mathbf{R}_k$ is the ground-truth rotation of camera $v_k$ relative to the canonical view, the same $\mathbf{R}_1, \mathbf{R}_2$ from $\mathcal{D}_{\text{pre}}$, and $\hat{\mathbf{R}}_k$ is the prediction for that camera.
The geodesic form is invariant to the choice of rotation parameterization.
On MetaWorld, the stop-gradient keeps $\mathcal{L}_{\text{angle}}$ out of the encoder. Letting it reach the encoder is mildly detrimental (Table~\ref{tab:ablation_components}).
On LIBERO-Goal, $\mathcal{L}_{\text{angle}}$ is instead allowed to reach the encoder, which improves success there (Appendix~\ref{app:benchmark_adaptive}).

\paragraph{View latent transformation.}
The rotation projector $P_\eta : \mathbb{R}^6 \to \mathbb{R}^{d_r}$ maps a 6D rotation vector $\mathbf{r}(\Delta \mathbf{R})$ to a $d_r$-dimensional rotation latent ($d_r = 64$) through a lightweight MLP.
The view forward module $h_{\psi}$ is a transformer that flattens the $H' \times W'$ spatial feature map into $H'W'$ position tokens, appends the rotation latent $v_{\mathrm{rel}} = P_\eta(\mathbf{r}(\Delta\mathbf{R}))$ as an additional token, and predicts the target spatial feature map $\hat{\mathbf{z}}_{\mathrm{tgt}} = h_{\psi}(\mathbf{z}_{\mathrm{src}}, v_{\mathrm{rel}})$, treating each frame independently.

For each batch of two-view pairs $(\mathbf{o}^{v_1}, \mathbf{o}^{v_2}, \mathbf{R}_1, \mathbf{R}_2)$, we compute encoder features $\mathbf{z}_{v_1}, \mathbf{z}_{v_2}$.
We then form three predictions: the cross-view prediction conditioned on the relative rotation $\mathbf{R}_1^{\top} \mathbf{R}_2$, and two canonical predictions conditioned on the respective inverse absolute rotations $\mathbf{R}_k^{\top}$:
\begin{equation}
  \hat{\mathbf{z}}_{v_2} = h_{\psi}\!\left(\mathbf{z}_{v_1}, P_{\eta}(\mathbf{r}(\mathbf{R}_1^{\top} \mathbf{R}_2))\right), \quad
  \hat{\mathbf{z}}_{v_1}^{\mathrm{can}} = h_{\psi}\!\left(\mathbf{z}_{v_1}, P_{\eta}(\mathbf{r}(\mathbf{R}_1^{\top}))\right), \quad
  \hat{\mathbf{z}}_{v_2}^{\mathrm{can}} = h_{\psi}\!\left(\mathbf{z}_{v_2}, P_{\eta}(\mathbf{r}(\mathbf{R}_2^{\top}))\right).
\label{eq:canonical}
\end{equation}
Here, $\hat{\mathbf{z}}_{v}^{\mathrm{can}}$ denotes the predicted canonical-view features for view $v$. We drop the source-view subscript and write $\hat{\mathbf{z}}^{\mathrm{can}}$ wherever the source view is clear from context.

The cross-view and canonical losses defined below are both built from one feature-prediction objective $\mathcal{L}_\mathrm{feat}$, a mean cosine similarity between a predicted spatial feature map and a stop-gradient target, 
where $p$ indexes spatial positions.
\begin{equation}
  \mathcal{L}_\mathrm{feat}(\hat{\mathbf{z}},\, \mathbf{z}^\star)
  =
  1
  -
  \frac{1}{H'W'}
  \sum_{p=1}^{H'W'}
  \frac{
    \hat{\mathbf{z}}_p^{\top}\,\overline{\mathbf{z}^\star}_p
  }{
    \|\hat{\mathbf{z}}_p\|_2\,\|\overline{\mathbf{z}^\star}_p\|_2
  },
  \label{eq:l_feat}
\end{equation}

The \textit{cross-view loss} applies this objective, batch-averaged over $N$ paired views, using the encoded target features as ground truth: $\mathcal{L}_\mathrm{xview} = \frac{1}{N}\sum_{i=1}^{N} \mathcal{L}_\mathrm{feat}\!\left(\hat{\mathbf{z}}_{v_2,i},\, \mathbf{z}_{v_2,i}\right)$.

The \textit{canonical consistency loss} $\mathcal{L}_\mathrm{canonical}$ applies the same objective symmetrically to both canonical predictions.
The canonical camera belongs to the pretraining pool, so when a pair includes it, the cross-view loss predicts its recorded features. The canonical consistency loss, however, never uses a recorded canonical-view feature as a target: each view's canonical prediction is the pseudo-target for the other, so the canonical representation is defined by agreement between views:
\begin{equation}
  \mathcal{L}_\mathrm{canonical}
  =
  \frac{1}{2N}
  \sum_{i=1}^{N}
  \Bigl[
    \mathcal{L}_\mathrm{feat}\!\left(\hat{\mathbf{z}}_{v_1,i}^{\mathrm{can}},\, \hat{\mathbf{z}}_{v_2,i}^{\mathrm{can}}\right)
    +
    \mathcal{L}_\mathrm{feat}\!\left(\hat{\mathbf{z}}_{v_2,i}^{\mathrm{can}},\, \hat{\mathbf{z}}_{v_1,i}^{\mathrm{can}}\right)
  \Bigr].
  \label{eq:l_can}
\end{equation}
The two losses act as path-consistency constraints in latent space, in the spirit of cycle consistency~\citep{zhou2016cycle,zhu2017cyclegan,adrian2024ccl}, except that each path is a single warp rather than a composition such as $v_1\to v_2\to v_0$ compared against the direct $v_1\to v_0$.
This agreement alone does not rule out convergence to a shared point decoupled from the canonical camera's actual features. Appendix~\ref{app:encoder_quality} analyzes how it is anchored to the real canonical-view feature distribution. The canonical branch predicts features toward one fixed view, and the policy consumes its output directly, with no rendering.

\paragraph{Regularization.}
To prevent representation collapse, we apply only the variance and covariance terms from VICReg~\citep{bardes2022vicreg} to three pooled feature sets on MetaWorld: the encoder features, the rotation latents, and the canonical predictions. LIBERO-Goal uses the pooled-feature variant described in Appendix~\ref{app:benchmark_adaptive}.

The full pretraining objective is
\begin{equation}
  \mathcal{L}
  =
  \mathcal{L}_{\mathrm{xview}}
  +
  \alpha_{\mathrm{canonical}}\mathcal{L}_{\mathrm{canonical}}
  +
  \alpha_{\mathrm{angle}}\mathcal{L}_{\mathrm{angle}}
  +
  \mathcal{L}_{\mathrm{VICReg}}.
\end{equation}
The canonical consistency and angle prediction losses are disabled for the first several epochs and enabled thereafter, which stabilizes training while the encoder features are relatively noisy.
Appendix~\ref{app:impl} gives the per-benchmark schedules and VICReg settings, including the LIBERO-Goal variant.

\subsection{Policy Training and Inference}

\name has three stages: 
\begin{enumerate}
\item
\textbf{pretraining}
trains the encoder $f_\phi$, view predictor $g_\omega$, rotation projector $P_\eta$, and view forward module $h_\psi$, 
\item
\textbf{behavior cloning} keeps the modules frozen and trains only the policy $\pi$ on $\hat{\mathbf{z}}^{\mathrm{can}}$,
\item \textbf{deployment} keeps all modules fixed.
\end{enumerate}
As detailed below, the same canonicalization pipeline runs at every stage, so the policy receives the same type of canonicalized input at deployment as during training, even at cameras it never saw.
Per-benchmark policy architectures are given in Section~\ref{sec:impl}. Optimizers and schedules are in Appendix~\ref{app:impl}.

\paragraph{Policy training.}
\label{sec:policy_training}

After pretraining, the encoder $f_\phi$, view predictor $g_\omega$, rotation projector $P_\eta$, and view forward module $h_\psi$ are frozen, and only the policy $\pi$ is trained, by behavior cloning on the canonical-camera dataset $\mathcal{D}_{\text{bc}}$.
Each observation $\mathbf{o}$ is mapped to the policy input by the canonicalization pipeline
\begin{equation}
  \mathbf{z} = f_\phi(\mathbf{o}), \quad
  \hat{\mathbf{R}} = \mathrm{GramSchmidt}\bigl(g_\omega(\mathbf{z})\bigr), \quad
  \hat{\mathbf{z}}^{\mathrm{can}} = h_\psi\bigl(\mathbf{z},\, P_\eta(\mathbf{r}(\hat{\mathbf{R}}^{\top}))\bigr),
  \label{eq:canon_pipeline}
\end{equation}
and the policy maps $\hat{\mathbf{z}}^{\mathrm{can}}$ to an action, $\mathbf{a} = \pi(\hat{\mathbf{z}}^{\mathrm{can}})$.
Every training image comes from the canonical camera, so the true rotation is trivially known. We nonetheless use the predicted rotation and train $\pi$ on $\hat{\mathbf{z}}^{\mathrm{can}}$ rather than on the recorded canonical-view feature $\mathbf{z}$.
Per-benchmark policy architectures are given in Section~\ref{sec:impl}.
Optimizers and schedules are in Appendix~\ref{app:impl}.

\paragraph{Inference.}
\label{sec:inference}

At test time the camera is at an unknown rotation $\mathbf{R}_{\text{test}}$, possibly outside the pretraining range, and Eq.~\ref{eq:canon_pipeline} runs unchanged: the view predictor infers $\hat{\mathbf{R}}$ from the image itself, and the view forward module warps the features to the canonical frame before they reach $\pi$.
Since the policy was trained on the output of this same pipeline (Section~\ref{sec:policy_training}), it receives the same kind of input at an unseen camera as in training and is deployed without modification.
No pose sensor or camera calibration is needed, as \name calibrates itself from visual input alone.

\section{Experiments}
\label{sec:experiments}
We evaluate Canonical on three manipulation benchmarks under systematic camera-viewpoint shifts, identify which objective terms and camera configurations drive its robustness, and test whether robustness is visible in the learned representations.

\subsection{Experimental Setup}
\label{sec:setup}

\begin{figure}[t]
    \centering
    \includegraphics[width=0.20\linewidth]{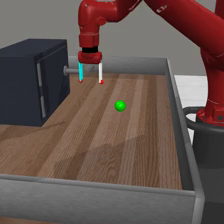}
    \hspace{0.5em}
    \includegraphics[width=0.20\linewidth]{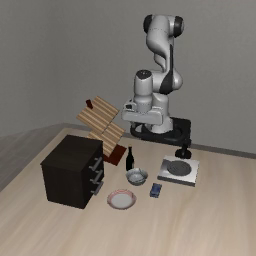}
    \hspace{0.5em}
    \includegraphics[
        width=0.20\linewidth,
    ]{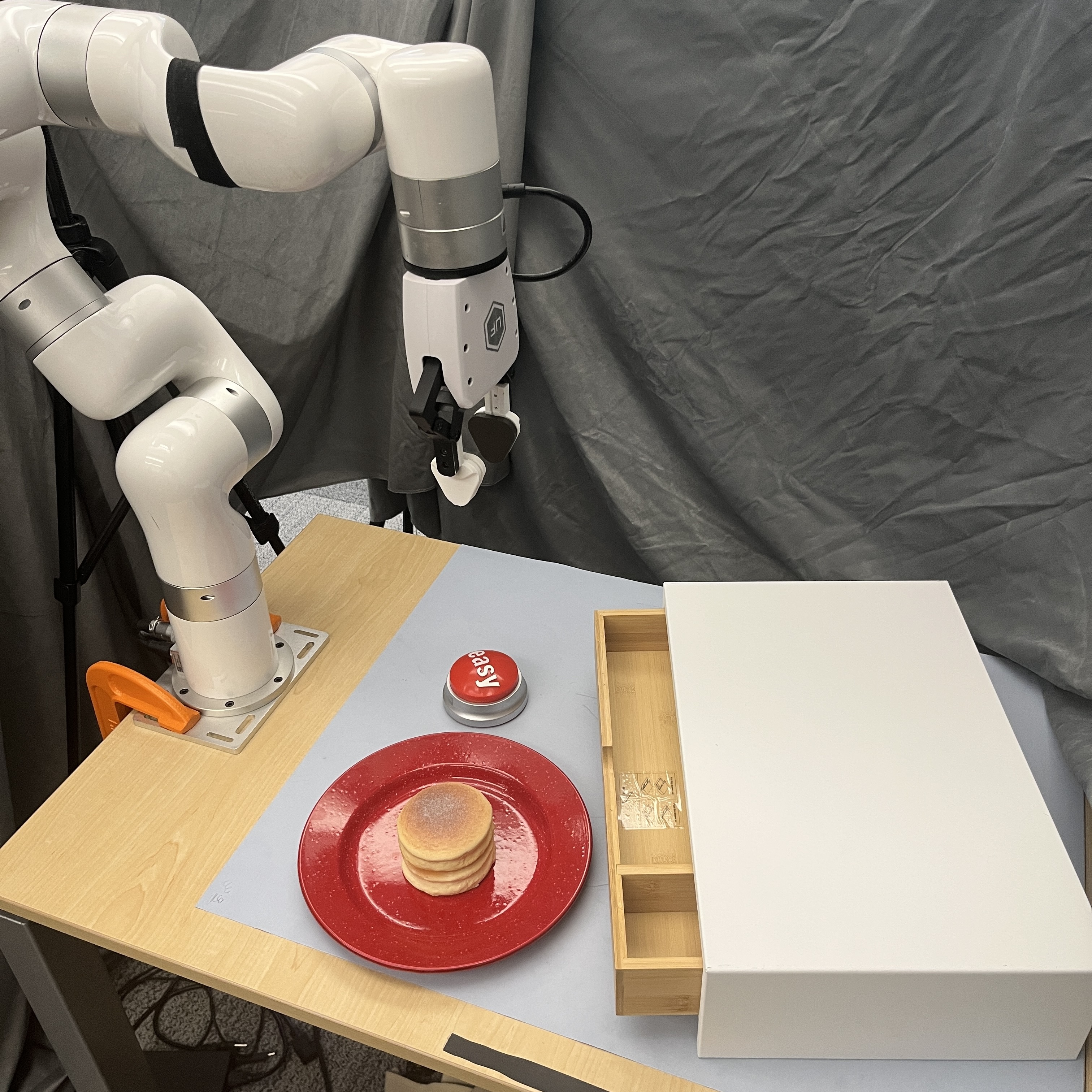}
    \caption{
        \textbf{Evaluation benchmarks.}
        \textit{(Left)} MetaWorld.
        \textit{(Middle)} LIBERO-Goal.
        \textit{(Right)} xArm real-world setup.
    }
    \label{fig:datasets}
\end{figure}

\paragraph{Benchmarks and protocol.}
Figure~\ref{fig:datasets} shows representative views from each benchmark.
\begin{itemize}
    \item \textbf{MetaWorld}~\citep{yu2020metaworld}: a manipulation suite used to test generalization across fixed camera views. Policies are trained from a canonical view and evaluated on six ID cameras from the encoder's pretraining pool and four held-out OOD cameras (Appendix~\ref{app:metaworld_cameras}).
    \item \textbf{LIBERO-Goal}~\citep{liu2023libero}:  a multi-task long-horizon suite used to test azimuth generalization. The policy is trained at the canonical view and evaluated on five ID cameras from the pretraining pool and five held-out OOD cameras (Appendix~\ref{app:angles}).
    \item \textbf{xArm}: we evaluate \name on three real-robot manipulation tasks. The $160^\circ$ and $300^\circ$ pretraining cameras are ID (with $300^\circ$ also the policy-training view). The $280^\circ$ and $250^\circ$ are held-out OOD cameras, pooled over $10$ trials per camera $\times$ $2$ cameras ($20$ per split)    (Table~\ref{tab:xarm}).
\end{itemize}

\subsection{Implementation Details}
\label{sec:impl}

\paragraph{Encoder pretraining.}
The ResNet-18 backbone is trained from scratch as part of the self-supervised objective, with no ImageNet initialization.
Per-benchmark epoch counts are in Appendix~\ref{app:impl} and checkpoint selection in Appendix~\ref{app:checkpoint}.

\paragraph{Policy training.}
We train a \textbf{DiTFlow} policy (a diffusion transformer~\citep{peebles2023dit} trained with a flow-matching objective~\citep{lipman2023flow}) on MetaWorld and xArm, and a \textbf{VQ-BeT}~\citep{lee2024behavior} policy (a vector-quantized behavior transformer) on LIBERO-Goal, testing \name with two distinct architectures.

\subsection{Baselines}
\label{sec:baselines}
We compare \name against the following methods, all using the same policy architecture and training recipe per benchmark (feature interfaces in Appendix~\ref{app:baseline_interface}).

\newpage
\textbf{Frozen pretrained:}
\begin{itemize}
    \item \textbf{ResNet-18}: supervised ImageNet~\citep{he2016deep}
    \item \textbf{VC-1}: masked autoencoding on egocentric video and ImageNet~\citep{majumdar2023vc1}
    \item \textbf{DINOv2}: image self-distillation~\citep{oquab2024dinov2}
    \item \textbf{V-JEPA2}: latent prediction on internet video~\citep{assran2025vjepa2}
\end{itemize}
\textbf{In-domain self-supervised:}
\begin{itemize}
    \item \textbf{DynaMo}: latent dynamics-based SSL encoder with no viewpoint-awareness, sharing \name's architecture and training data~\citep{cui2024dynamo}
\end{itemize}
\textbf{Multi-view and view-invariant:}
\begin{itemize}
    \item \textbf{ReViWo}: decomposes observations into view-invariant and view-dependent components via a multi-view autoencoder~\citep{pang2025reviwo}
    \item \textbf{VILA}: aligns latent action representations across viewpoints through action-guided contrastive objectives (Section~\ref{sec:related_work})~\citep{jeong2026vila}.
\end{itemize}

For every MetaWorld and LIBERO-Goal method, we evaluate the policy checkpoint with the best success in periodic training-time rollouts, whose cameras differ by benchmark (Appendix~\ref{app:checkpoint}).

\begin{table}[t]
  \centering
  \begin{threeparttable}
  \caption{
    Per-task success rates on MetaWorld.
    Per-camera results in Appendix~\ref{app:mw-evals}.
  }
  \label{tab:mw_main}
  \small
  \setlength{\tabcolsep}{2pt}
  \begin{tabular}{l cc cc cc cc}
    \toprule
    & \multicolumn{2}{c}{\textbf{Assembly}} & \multicolumn{2}{c}{\textbf{Door Open}} & \multicolumn{2}{c}{\textbf{Drawer Close}} & \multicolumn{2}{c}{\textbf{Window Open}} \\
    \cmidrule(lr){2-3} \cmidrule(lr){4-5} \cmidrule(lr){6-7} \cmidrule(lr){8-9}
    \textbf{Method} & \textbf{ID} & \textbf{OOD} & \textbf{ID} & \textbf{OOD} & \textbf{ID} & \textbf{OOD} & \textbf{ID} & \textbf{OOD} \\
    \midrule
    \multicolumn{9}{l}{\textit{Pretrained Representations}} \\
    ResNet~\citep{he2016deep}\bl{1} & $0.06{\pm}0.12$ & $0.01{\pm}0.01$ & $0.16{\pm}0.36$ & $0.00{\pm}0.00$ & $0.61{\pm}0.44$ & $0.53{\pm}0.40$ & $0.17{\pm}0.37$ & $0.02{\pm}0.03$ \\
    VC-1~\citep{majumdar2023vc1}\bl{2} & $0.02{\pm}0.04$ & $0.02{\pm}0.03$ & $0.14{\pm}0.31$ & $0.21{\pm}0.36$ & $0.46{\pm}0.46$ & $0.54{\pm}0.38$ & $0.15{\pm}0.25$ & $0.10{\pm}0.17$ \\
    DINOv2~\citep{oquab2024dinov2}\bl{3} & $0.07{\pm}0.15$ & $0.03{\pm}0.04$ & $0.13{\pm}0.29$ & $0.00{\pm}0.00$ & $0.47{\pm}0.38$ & $0.72{\pm}0.40$ & $0.14{\pm}0.31$ & $0.21{\pm}0.36$ \\
    V-JEPA2~\citep{assran2025vjepa2}\bl{4} & $0.03{\pm}0.06$ & $0.00{\pm}0.00$ & $0.10{\pm}0.22$ & $0.00{\pm}0.00$ & $0.84{\pm}0.16$ & $0.82{\pm}0.19$ & $0.07{\pm}0.15$ & $0.00{\pm}0.00$ \\
    \midrule
    \multicolumn{9}{l}{\textit{In-Domain SSL}} \\
    DynaMo~\citep{cui2024dynamo}\bl{5} & $0.03{\pm}0.06$ & $0.00{\pm}0.00$ & $0.10{\pm}0.22$ & $0.00{\pm}0.00$ & $0.48{\pm}0.48$ & $0.66{\pm}0.34$ & $0.09{\pm}0.17$ & $0.07{\pm}0.13$ \\
    \midrule
    \multicolumn{9}{l}{\textit{Multi-View}} \\
    ReViWo~\citep{pang2025reviwo}\bl{6} & $0.31{\pm}0.07$ & $0.10{\pm}0.15$ & $0.42{\pm}0.13$ & $0.15{\pm}0.15$ & $0.89{\pm}0.05$ & $0.88{\pm}0.08$ & $\mathbf{0.53{\pm}0.14}$ & $0.26{\pm}0.16$ \\
    VILA~\citep{jeong2026vila}\bl{7} & $0.03{\pm}0.05$ & $0.00{\pm}0.00$ & $0.46{\pm}0.37$ & $0.22{\pm}0.17$ & $0.27{\pm}0.36$ & $0.02{\pm}0.03$ & $0.17{\pm}0.15$ & $0.13{\pm}0.19$ \\
    \midrule
    \multicolumn{9}{l}{\textit{Ours}} \\
    \rowblue\name                                     & $\mathbf{0.42{\pm}0.07}$ & $\mathbf{0.44{\pm}0.06}$ & $\mathbf{0.63{\pm}0.12}$ & $\mathbf{0.65{\pm}0.12}$ & $\mathbf{0.90{\pm}0.04}$ & $\mathbf{0.89{\pm}0.05}$ & $0.52{\pm}0.09$ & $\mathbf{0.57{\pm}0.14}$ \\
    \bottomrule
  \end{tabular}
  \end{threeparttable}
  \vspace{-3mm}
\end{table}

\subsection{MetaWorld}
\label{sec:main_results_mw}
In Table~\ref{tab:mw_main}, \name achieves the strongest mean ID and OOD success across the four tasks, and these results hold under a diversity-matched evaluation that controls for the OOD split's greater camera diversity (Appendix~\ref{app:matched_diversity}).
Under out-of-distribution cameras, the best multi-view baseline ReViWo declines and DynaMo stays weak throughout, while \name remains flat from ID to OOD, holding across both interpolation and extrapolation cameras.
Across assembly, door-open, and window-open, every non-multiview baseline attains its per-camera maximum at the policy's training camera, whereas \name remains nonzero at all ten cameras. Drawer-close is the exception. However, at that camera some baseline exceeds \name on three of the four tasks, so \name trades peak training-camera success for robustness across views (Appendix~\ref{app:mw_per_camera}).

\paragraph{Robustness to viewpoint shift versus the blind reference.}
Because the MetaWorld setup carries non-visual structure, including fixed goal configurations for three of the four tasks, and a 3D goal coordinate for the fourth task (assembly),a proprioception-only policy is already a strong behavioral reference. This blind policy is therefore the relevant behavioral reference, since every method in Table~\ref{tab:mw_main} adds visual features to it. ReViWo matches this reference ID but falls well below it OOD, DynaMo is below it in both, and \name exceeds it in both. Removing \name's canonical warp decreases the performance below this reference  (Appendix~\ref{app:rotation_input_ladder}). On randomized-goal assembly, \name is likewise the strongest visual method and does not decline from ID to OOD, whereas ReViWo falls sharply (Table~\ref{tab:mw_main}). Appendix~\ref{app:vision_contribution} gives the per-method comparison.

\noindent\textbf{Representation-level evidence for the canonical warp.} 
Canonicalization raises feature similarity, closing 77\% of the gap to the true canonical features.
\name and VILA both retain azimuth information, whereas ReViWo's view-invariant features do not ( Figure~\ref{fig:azimuth_pred}).
After the warp, source rotation stays MLP-decodable, so the warp aligns views while preserving viewpoint information.
Appendix~\ref{app:encoder_quality} reports the full alignment, nearest-neighbor, embedding, and reconstruction probes.

\subsection{LIBERO-Goal}
\label{sec:libero_results}

\begin{wraptable}{r}{0.4\linewidth}
  \centering
  \captionof{table}{
    Task success rates on LIBERO-Goal. Per-camera results in Appendix~\ref{app:per_condition_figures}.
  }
  \label{tab:libero_main}
  \small
  \setlength{\tabcolsep}{4pt}
  \begin{tabular}{l cc}
    \toprule
    \textbf{Method} & \textbf{ID} & \textbf{OOD} \\
    \midrule
    \multicolumn{3}{l}{\textit{Pretrained}} \\
    ResNet\bl{1}                               & $0.19{\pm}0.19$ & $0.05{\pm}0.03$ \\
    VC-1\bl{2}                                & $0.06{\pm}0.10$ & $0.00{\pm}0.00$ \\
    DINOv2\bl{3}                              & $0.31{\pm}0.28$ & $0.07{\pm}0.07$ \\
    V-JEPA2\bl{4}                             & $0.11{\pm}0.20$ & $0.00{\pm}0.00$ \\
    \midrule
    \multicolumn{3}{l}{\textit{In-Domain SSL}} \\
    DynaMo\bl{5}                              & $0.13{\pm}0.16$ & $0.01{\pm}0.03$ \\
    \midrule
    \multicolumn{3}{l}{\textit{Multi-View / View-Invariant}} \\
    ReViWo\bl{6}                              & $0.65{\pm}0.04$ & $0.50{\pm}0.27$ \\
    VILA\bl{7}                                & $0.40{\pm}0.10$ & $0.32{\pm}0.15$ \\
    \midrule
    \multicolumn{3}{l}{\textit{Ours}} \\
    \rowblue\name                                     & $\mathbf{0.87{\pm}0.08}$ & $\mathbf{0.78{\pm}0.07}$ \\
    \bottomrule
  \end{tabular}
  \vspace{-0.15in}
\end{wraptable}

\name reaches the strongest success in Table~\ref{tab:libero_main}, ahead of the next-best baseline, ReViWo.
Across the four OOD cameras through $20^\circ$, ReViWo holds its ID level while \name leads  at every one. The gap widens further at $25^\circ$, where ReViWo collapses while \name remains strong (Appendix~\ref{app:per_condition_figures}).
The two LIBERO-specific objective adjustments (Appendix~\ref{app:benchmark_adaptive}) were selected using rollouts at the canonical camera only (the policy's training view and one of Table~\ref{tab:libero_main}'s five ID cameras). The appendix reports the ablation cost of each adjustment under the full protocol.
At the canonical camera ($\theta\!=\!0^\circ$) \name reaches only $0.77$, below both its ID and OOD means, hence the pooled average is not inflated by an easy canonical view. Excluding it raises the ID mean to $0.90$.
Appendix~\ref{app:libero_warp_intervention} retrains the policy under substituted warp rotations and separately intervenes on the warp at rollout.

\subsection{xArm: Real-World Robot Environment}
\label{sec:real_robot}

We test \name on a physical xArm setup to evaluate transfer outside simulation. At test time, a single uncalibrated RGB camera feeds the policy from one of four placements.
\name leads every out-of-distribution split and in-distribution button press. ReViWo is the strongest in-distribution competitor on pick-and-place and drawer close (Table~\ref{tab:xarm}, task details and rollouts in Appendix~\ref{app:xarm}).

\subsection{Ablation Studies}
\label{sec:ablations}

We ablate \name's pretraining objective, holding the architecture, camera protocol, and policy fixed.
MetaWorld success retains a substantial proprioceptive component (Appendix~\ref{app:vision_contribution}), so Table~\ref{tab:ablation_components} should be read as a relative comparison between variants.
Representation quality is assessed directly by the probes of Section~\ref{sec:main_results_mw}.

Removing both predictive losses while keeping the warp roughly halves success (Table~\ref{tab:ablation_components}), indicating both contribute to the objective's effectiveness.
Whether the angle loss updates the encoder is benchmark-dependent, and the cross-view stop-gradient and VICReg terms have little effect on MetaWorld success rate (Appendices~\ref{app:benchmark_adaptive} and~\ref{app:null_objective_terms}). 
On MetaWorld, where proprioception carries much of the success, view-independent conditioning (encoder fixed, policy retrained) recovers at most $44\%$ of the warp's gain.
On vision-only LIBERO-Goal, the same test leaves the fixed random rotation close to no warp, so there the gain depends on the view-dependent rotation (Appendices~\ref{app:rotation_input_ladder} and~\ref{app:libero_warp_intervention}).

\paragraph{Camera placement versus camera count.}
Pretraining on a single well-separated camera pair at azimuths $136^\circ$ and $324^\circ$ matches a 4-camera configuration on mixed-view evaluation, but falls below the full 20-camera pool, while an adjacent pair and a clustered 3-camera configuration both fall short (Appendices~\ref{app:camera_count} and~\ref{app:camera_count_analysis}). As a result, camera separation matters more than camera count for this configuration.

\paragraph{Harder camera split.}
\label{par:interp_extrap}
The main protocol's out-of-distribution cameras vary azimuth at fixed elevation and distance, so we also test six occlusion-verified cameras spanning elevation $-90^\circ$ to $-20^\circ$ and distance $0.8$--$3.5$\,m, evaluated both centered on the workspace and with each aim point translated off it.
On this stress test, every visual method falls below the blind reference. \name stays closest to it, reaching $0.543$ centered and $0.507$ translated. ReViWo, the strongest centered baseline,
reaches about half of \name's centered success and collapses once the aim point moves. The remaining baselines remain near floor and far below \name in either condition.
Within the centered condition, \name's success drops by 21$\%$ from interpolation to extrapolation cameras,
versus $81\%$ for ReViWo on the same split.
Appendices~\ref{app:translation} and~\ref{app:harder_per_camera} give the construction and full results (Table~\ref{tab:interp_extrap}).

\paragraph{Aim-point shifts.}
\label{par:translation}
Each harder camera's aim point is shifted independently, with policies and encoders unchanged. Appendix~\ref{app:translation} gives the homography-planarity check and the matched $9$D pose-conditioned encoder result.

\begin{table*}[t]
  \begin{minipage}{0.58\linewidth}
    \centering
    \captionof{table}{
      Task success rates on xArm. Per-camera results in Appendix Figure~\ref{fig:xarm_per_camera}.
    }
    \label{tab:xarm}
    \small
    \setlength{\tabcolsep}{5pt}
    \begin{tabular}{l cc cc cc}
      \toprule
      & \multicolumn{2}{c}{\textbf{Button}} & \multicolumn{2}{c}{\textbf{Pick-Place}} & \multicolumn{2}{c}{\textbf{Drawer}} \\
      \cmidrule(lr){2-3} \cmidrule(lr){4-5} \cmidrule(lr){6-7}
      \textbf{Method} & \textbf{ID} & \textbf{OOD} & \textbf{ID} & \textbf{OOD} & \textbf{ID} & \textbf{OOD} \\
      \midrule
      DynaMo\bl{5} & $8/20$ & $1/20$ & $5/20$ & $2/20$ & $8/20$ & $7/20$ \\
      ReViWo\bl{6} & $7/20$ & $1/20$ & $\mathbf{9/20}$ & $3/20$ & $\mathbf{17/20}$ & $14/20$ \\
      VILA\bl{7}   & $7/20$ & $2/20$ & $8/20$ & $2/20$ & $6/20$ & $3/20$ \\
      \rowblue\textbf{\name} & $\mathbf{10/20}$ & $\mathbf{8/20}$ & $8/20$ & $\mathbf{7/20}$ & $16/20$ & $\mathbf{17/20}$ \\
      \bottomrule
    \end{tabular}
  \end{minipage}
  \hfill
  \begin{minipage}{0.37\linewidth}
    \centering
    \captionof{table}{
      Objective and rotation-input ablations on MetaWorld (DiTFlow). $\dagger$: both losses removed, warp kept. $\ddagger$: both losses removed, warp removed.
    }
    \label{tab:ablation_components}
    \small
    \renewcommand{\arraystretch}{0.9}
    \setlength{\tabcolsep}{5pt}
    \begin{tabular}{l cc}
      \toprule
      \textbf{Variant} & \textbf{ID} & \textbf{OOD} \\
      \midrule
      \textbf{\name\ (full)}                   & $\mathbf{0.62}$ & $\mathbf{0.64}$ \\
      \midrule
      $-\mathcal{L}_\text{xview}$              & $0.59$ & $0.60$ \\
      $-$canonical branch                      & $0.62$ & $0.59$ \\
      $-$both$^\dagger$                        & $0.30$ & $0.32$ \\
      $-$both, no warp$^\ddagger$              & $0.29$ & $0.24$ \\
      $\mathcal{L}_\text{angle}$ not detached   & $0.60$ & $0.60$ \\
      \midrule
      No warp                                  & $0.43$ & $0.46$ \\
      Identity conditioning                    & $0.44$ & $0.49$ \\
      Fixed random rotation                    & $0.52$ & $0.53$ \\
      \bottomrule
    \end{tabular}
  \end{minipage}
\end{table*}

\section{Conclusion}
\label{sec:conclusion}

We presented \name, a self-supervised pretraining method that learns viewpoint-robust visual representations by treating camera viewpoint change as a rotation in $SO(3)$. A latent view forward predictor conditioned on relative rotation, a canonical-consistency objective, and an angle prediction head let \name deploy at camera rotations unseen by the policy without test-time calibration or viewpoint-specific policy changes.
Results on MetaWorld, LIBERO-Goal, and a real xArm robot support modeling viewpoint change as a latent rotation, rather than enforcing invariance to it, as an inductive bias for generalizing visuomotor policies to camera viewpoints unseen by the policy.

\paragraph{Limitations.}
\textit{\name} assumes fixed cameras with known aim points and models viewpoint change as a rotation while leaving translation and intrinsics to the encoder, which absorbs them at some cost (Appendices~\ref{app:translation}, \ref{app:intrinsics}).
The warp can add feature noise on high-precision tasks, and performance also drops when a steeply inclined view is chosen(Appendix~\ref{app:frame_choice}).
These results point to next steps to relax the method's fixed-camera and known-aim-point assumptions.

\paragraph{Future work.}
Future extensions include enabling uncertainty awareness and multi-camera views to allow more flexible training in more realistic environments.
Our latent operator formulation may also extend to other structured visual shifts beyond viewpoint, such as changing object configurations.

\section*{Acknowledgments}
We thank Zichen (Jeff) Cui and Seungjae Lee for advice on reproducing DynaMo and VQ-BeT, respectively.
This research was supported by NSF BCS Award 2545541, Visko Platform, Pionex, a Google TPU Award, a Google ML and System Junior Faculty Award, the NYU-KAIST Award A25-0081-002, and the Institute of Information \& Communications Technology Planning \& Evaluation (IITP) under grant RS-2024-00469482, funded by the Ministry of Science and ICT (MSIT) of the Republic of Korea in connection with the Global AI Frontier Lab International Collaborative Research. The compute is supported by the NYU High Performance Computing resources, services, and staff expertise.

\bibliographystyle{apalike}
\bibliography{ref}

\begin{thebibliography}{}

\bibitem[Acar et~al., 2024]{acar2024multiview}
Acar, C., Binici, K., Tekirdağ, A., and Wu, Y. (2024).
\newblock Visual-policy learning through multi-camera view to single-camera
  view knowledge distillation for robot manipulation tasks.
\newblock {\em IEEE Robotics and Automation Letters}, 9(1):691--698.

\bibitem[Adrian et~al., 2024]{adrian2024ccl}
Adrian, D.~B., Kupcsik, A.~G., Spies, M., and Neumann, H. (2024).
\newblock Cycle-correspondence loss: Learning dense view-invariant visual
  features from unlabeled and unordered {RGB} images.
\newblock {\em arXiv preprint arXiv:2406.12441}.

\bibitem[Assran et~al., 2025]{assran2025vjepa2}
Assran, M., Bardes, A., Fan, D., Garrido, Q., Howes, R., Komeili, M., Muckley,
  M., Rizvi, A., Roberts, C., Sinha, K., Zholus, A., Arnaud, S., Gejji, A.,
  Martin, A., Robert~Hogan, F., Dugas, D., Bojanowski, P., Khalidov, V.,
  Labatut, P., Massa, F., Szafraniec, M., Krishnakumar, K., Li, Y., Ma, X.,
  Chandar, S., Meier, F., LeCun, Y., Rabbat, M., and Ballas, N. (2025).
\newblock {V-JEPA~2}: Self-supervised video models enable understanding,
  prediction and planning.
\newblock {\em arXiv preprint arXiv:2506.09985}.

\bibitem[Aubret et~al., 2024]{aubret2024self}
Aubret, A., Teuli\`ere, C., and Triesch, J. (2024).
\newblock Self-supervised visual learning from interactions with objects.
\newblock In {\em European Conference on Computer Vision (ECCV)}, pages 54--71.

\bibitem[Bardes et~al., 2022]{bardes2022vicreg}
Bardes, A., Ponce, J., and LeCun, Y. (2022).
\newblock {VICReg}: Variance-invariance-covariance regularization for
  self-supervised learning.
\newblock In {\em ICLR}.

\bibitem[Chen et~al., 2024]{chen2024roviaug}
Chen, L.~Y., Xu, C., Dharmarajan, K., Cheng, R., Keutzer, K., Tomizuka, M.,
  Vuong, Q., and Goldberg, K. (2024).
\newblock {RoVi-Aug}: Robot and viewpoint augmentation for cross-embodiment
  robot learning.
\newblock In {\em Conference on Robot Learning (CoRL)}, Munich, Germany.

\bibitem[Chen and He, 2021]{chen2020simsiam}
Chen, X. and He, K. (2021).
\newblock Exploring simple siamese representation learning.
\newblock In {\em IEEE/CVF Conference on Computer Vision and Pattern
  Recognition (CVPR)}, pages 15750--15758.

\bibitem[Chen et~al., 2025]{Chen_2025_Moto}
Chen, Y., Ge, Y., Tang, W., Li, Y., Ge, Y., Ding, M., Shan, Y., and Liu, X.
  (2025).
\newblock Moto: Latent motion token as the bridging language for learning robot
  manipulation from videos.
\newblock In {\em Proceedings of the IEEE/CVF International Conference on
  Computer Vision (ICCV)}, pages 19752--19763.

\bibitem[Chi et~al., 2024]{chi2024diffusionpolicy}
Chi, C., Xu, Z., Feng, S., Cousineau, E., Du, Y., Burchfiel, B., Tedrake, R.,
  and Song, S. (2024).
\newblock Diffusion policy: Visuomotor policy learning via action diffusion.
\newblock {\em The International Journal of Robotics Research}.

\bibitem[Cui et~al., 2024]{cui2024dynamo}
Cui, Z.~J., Pan, H., Iyer, A., Haldar, S., and Pinto, L. (2024).
\newblock {DynaMo}: In-domain dynamics pretraining for visuo-motor control.
\newblock In {\em Advances in Neural Information Processing Systems}.

\bibitem[Dangovski et~al., 2022]{dangovski2022equivariant}
Dangovski, R., Jing, L., Loh, C., Han, S., Srivastava, A., Cheung, B., Agrawal,
  P., and Soljacic, M. (2022).
\newblock Equivariant self-supervised learning: Encouraging equivariance in
  representations.
\newblock In {\em International Conference on Learning Representations}.

\bibitem[Ding et~al., 2025]{ding2025imagination}
Ding, H., Duan, A., Sun, Z., Song, D., and Nakamura, Y. (2025).
\newblock Imagination at inference: Synthesizing in-hand views for robust
  visuomotor policy inference.
\newblock {\em arXiv preprint arXiv:2509.15717}.

\bibitem[Fei et~al., 2026]{fei2025liberoplus}
Fei, S., Wang, S., Shi, J., Dai, Z., Cai, J., Qian, P., Ji, L., He, X., Zhang,
  S., Fei, Z., Fu, J., Gong, J., and Qiu, X. (2026).
\newblock {LIBERO-Plus}: A progressive robustness benchmark for
  visual-language-action models.
\newblock In {\em IEEE/CVF Conference on Computer Vision and Pattern
  Recognition (CVPR)}, pages 38574--38583.

\bibitem[Gao et~al., 2023]{gao2021multiview}
Gao, X., Hu, W., and Qi, G.-J. (2023).
\newblock Self-supervised multi-view learning via auto-encoding {3D}
  transformations.
\newblock {\em ACM Transactions on Multimedia Computing, Communications, and
  Applications}.

\bibitem[H\"{a}ni et~al., 2020]{hani2020corn}
H\"{a}ni, N., Engin, S., Chao, J.-J., and Isler, V. (2020).
\newblock Continuous object representation networks: Novel view synthesis
  without target view supervision.
\newblock In {\em NeurIPS}.

\bibitem[He et~al., 2016]{he2016deep}
He, K., Zhang, X., Ren, S., and Sun, J. (2016).
\newblock Deep residual learning for image recognition.
\newblock In {\em Proceedings of the IEEE conference on computer vision and
  pattern recognition}, pages 770--778.

\bibitem[Hu et~al., 2025]{hu2025isp}
Hu, B., Wang, D., Klee, D., Tian, H., Zhu, X., Huang, H., Platt, R., and
  Walters, R. (2025).
\newblock {3D} equivariant visuomotor policy learning via spherical projection.
\newblock In {\em Advances in Neural Information Processing Systems}.

\bibitem[Huang et~al., 2022]{huang2022equivariant_transporter}
Huang, H., Wang, D., Walters, R., and Platt, R. (2022).
\newblock Equivariant transporter network.
\newblock In {\em Proceedings of Robotics: Science and Systems (RSS)}.

\bibitem[Iyer et~al., 2024]{iyer2024open}
Iyer, A., Peng, Z., Dai, Y., Guzey, I., Haldar, S., Chintala, S., and Pinto, L.
  (2024).
\newblock {OPEN TEACH}: A versatile teleoperation system for robotic
  manipulation.
\newblock In {\em Conference on Robot Learning (CoRL)}.

\bibitem[Jeong et~al., 2026]{jeong2026vila}
Jeong, Y., Chun, J., and Kim, T. (2026).
\newblock Learning to act robustly with view-invariant latent actions.
\newblock In {\em IEEE/CVF Conference on Computer Vision and Pattern
  Recognition (CVPR)}.

\bibitem[Jiang et~al., 2026]{jiang2025knowyourcamera}
Jiang, T., Ji, J., Tan, X., Fang, J., Bhattad, A., Guizilini, V., and Walter,
  M.~R. (2026).
\newblock Do you know where your camera is? {V}iew-invariant policy learning
  with camera conditioning.
\newblock In {\em IEEE International Conference on Robotics and Automation
  (ICRA)}.

\bibitem[Keller et~al., 2023]{keller2022homomorphic}
Keller, T.~A., Suau, X., and Zappella, L. (2023).
\newblock Homomorphic self-supervised learning.
\newblock {\em Transactions on Machine Learning Research}.

\bibitem[Klee et~al., 2026]{klee2026raven}
Klee, D., Hu, B., Cole, A., Tian, H., Wang, D., Platt, R., and Walters, R.
  (2026).
\newblock {RAVEN}: End-to-end equivariant robot learning with {RGB} cameras.
\newblock In {\em The Fourteenth International Conference on Learning
  Representations}.

\bibitem[Lee et~al., 2024]{lee2024behavior}
Lee, S., Wang, Y., Etukuru, H., Kim, H.~J., Shafiullah, N. M.~M., and Pinto, L.
  (2024).
\newblock Behavior generation with latent actions.
\newblock In {\em International Conference on Machine Learning (ICML)}.

\bibitem[Lipman et~al., 2023]{lipman2023flow}
Lipman, Y., Chen, R. T.~Q., Ben-Hamu, H., Nickel, M., and Le, M. (2023).
\newblock Flow matching for generative modeling.
\newblock In {\em International Conference on Learning Representations (ICLR)}.

\bibitem[Liu et~al., 2023a]{liu2023libero}
Liu, B., Zhu, Y., Gao, C., Feng, Y., qiang liu, Zhu, Y., and Stone, P. (2023a).
\newblock {LIBERO}: Benchmarking knowledge transfer for lifelong robot
  learning.
\newblock In {\em Thirty-seventh Conference on Neural Information Processing
  Systems Datasets and Benchmarks Track}.

\bibitem[Liu et~al., 2023b]{liu2023viewsynthesis}
Liu, S., Zhang, X., Hu, T., and Jia, J. (2023b).
\newblock Self-supervised learning by view synthesis.
\newblock {\em arXiv preprint arXiv:2304.11330}.

\bibitem[Majumdar et~al., 2023]{majumdar2023vc1}
Majumdar, A., Yadav, K., Arnaud, S., Ma, Y.~J., Chen, C., Silwal, S., Jain, A.,
  Berges, V.-P., Wu, T., Vakil, J., Abbeel, P., Malik, J., Batra, D., Lin, Y.,
  Maksymets, O., Rajeswaran, A., and Meier, F. (2023).
\newblock Where are we in the search for an artificial visual cortex for
  embodied intelligence?
\newblock In {\em Advances in Neural Information Processing Systems (NeurIPS)}.

\bibitem[Nair et~al., 2023]{nair2023r3m}
Nair, S., Rajeswaran, A., Kumar, V., Finn, C., and Gupta, A. (2023).
\newblock {R3M}: A universal visual representation for robot manipulation.
\newblock In Liu, K., Kulic, D., and Ichnowski, J., editors, {\em Proceedings
  of The 6th Conference on Robot Learning}, volume 205 of {\em Proceedings of
  Machine Learning Research}, pages 892--909. PMLR.

\bibitem[Oquab et~al., 2024]{oquab2024dinov2}
Oquab, M., Darcet, T., Moutakanni, T., Vo, H.~V., Szafraniec, M., Khalidov, V.,
  Fernandez, P., HAZIZA, D., Massa, F., El-Nouby, A., Assran, M., Ballas, N.,
  Galuba, W., Howes, R., Huang, P.-Y., Li, S.-W., Misra, I., Rabbat, M.,
  Sharma, V., Synnaeve, G., Xu, H., Jegou, H., Mairal, J., Labatut, P., Joulin,
  A., and Bojanowski, P. (2024).
\newblock {DINO}v2: Learning robust visual features without supervision.
\newblock {\em Transactions on Machine Learning Research}.
\newblock Featured Certification.

\bibitem[Pang et~al., 2025]{pang2025reviwo}
Pang, J.-C., Tang, N., Li, K., Tang, Y., Cai, X.-Q., Zhang, Z.-Y., Niu, G.,
  Sugiyama, M., and Yu, Y. (2025).
\newblock Learning view-invariant world models for visual robotic manipulation.
\newblock In {\em International Conference on Learning Representations (ICLR)}.

\bibitem[Peebles and Xie, 2023]{peebles2023dit}
Peebles, W. and Xie, S. (2023).
\newblock Scalable diffusion models with transformers.
\newblock In {\em IEEE/CVF International Conference on Computer Vision (ICCV)},
  pages 4195--4205.

\bibitem[Peri et~al., 2024]{peri2024pointcloud}
Peri, S., Lee, I., Kim, C., Li, F., Hermans, T., and Lee, S. (2024).
\newblock Point cloud models improve visual robustness in robotic learners.
\newblock In {\em Proceedings of the IEEE International Conference on Robotics
  and Automation (ICRA)}.

\bibitem[Radosavovic et~al., 2023]{Radosavovic2022mvp}
Radosavovic, I., Xiao, T., James, S., Abbeel, P., Malik, J., and Darrell, T.
  (2023).
\newblock Real-world robot learning with masked visual pre-training.
\newblock In {\em Conference on Robot Learning (CoRL)}, volume 205 of {\em
  Proceedings of Machine Learning Research}.

\bibitem[Seo et~al., 2023]{seo2023multiview}
Seo, Y., Kim, J., James, S., Lee, K., Shin, J., and Abbeel, P. (2023).
\newblock Multi-view masked world models for visual robotic manipulation.
\newblock In {\em International Conference on Machine Learning (ICML)}.

\bibitem[Sermanet et~al., 2018]{sermanet2018tcn}
Sermanet, P., Lynch, C., Chebotar, Y., Hsu, J., Jang, E., Schaal, S., and
  Levine, S. (2018).
\newblock Time-contrastive networks: Self-supervised learning from video.
\newblock In {\em IEEE International Conference on Robotics and Automation
  (ICRA)}, pages 1134--1141.

\bibitem[Sharma et~al., 2022]{sharma2022equivariant}
Sharma, D., Kuwajerwala, A., and Shkurti, F. (2022).
\newblock Augmenting imitation experience via equivariant representations.
\newblock In {\em IEEE International Conference on Robotics and Automation
  (ICRA)}.

\bibitem[Suau et~al., 2023]{suau2023duet}
Suau, X., Danieli, F., Keller, T.~A., Blaas, A., Huang, C., Ramapuram, J.,
  Busbridge, D., and Zappella, L. (2023).
\newblock {DUET}: {2D} structured and approximately equivariant
  representations.
\newblock In {\em International Conference on Machine Learning (ICML)}.

\bibitem[Tian et~al., 2024]{tian2024view}
Tian, S., Wulfe, B., Sargent, K., Liu, K., Zakharov, S., Guizilini, V., and Wu,
  J. (2024).
\newblock View-invariant policy learning via zero-shot novel view synthesis.
\newblock In {\em Conference on Robot Learning (CoRL)}.

\bibitem[Tie et~al., 2025]{tie2025etseed}
Tie, C., Chen, Y., Wu, R., Dong, B., Li, Z., Gao, C., and Dong, H. (2025).
\newblock {ET-SEED}: Efficient trajectory-level {SE(3)} equivariant diffusion
  policy.
\newblock In {\em International Conference on Learning Representations (ICLR)}.

\bibitem[Tong et~al., 2022]{tong2022videomae}
Tong, Z., Song, Y., Wang, J., and Wang, L. (2022).
\newblock {VideoMAE}: Masked autoencoders are data-efficient learners for
  self-supervised video pre-training.
\newblock In {\em Advances in Neural Information Processing Systems (NeurIPS)}.
\newblock Spotlight.

\bibitem[Wang et~al., 2024a]{wang2024rise}
Wang, C., Fang, H., Fang, H.-S., and Lu, C. (2024a).
\newblock {RISE}: {3D} perception makes real-world robot imitation simple and
  effective.
\newblock In {\em 2024 IEEE/RSJ International Conference on Intelligent Robots
  and Systems (IROS)}, pages 2870--2877.

\bibitem[Wang et~al., 2024b]{wang2024equidiff}
Wang, D., Hart, S., Surovik, D., Kelestemur, T., Huang, H., Zhao, H., Yeatman,
  M., Wang, J., Walters, R., and Platt, R. (2024b).
\newblock Equivariant diffusion policy.
\newblock In {\em 8th Annual Conference on Robot Learning}.

\bibitem[Wang et~al., 2022a]{wang2022onrobot}
Wang, D., Jia, M., Zhu, X., Walters, R., and Platt, R. (2022a).
\newblock On-robot learning with equivariant models.
\newblock In {\em 6th Annual Conference on Robot Learning}.

\bibitem[Wang et~al., 2022b]{wang2022so2equivariant}
Wang, D., Walters, R., and Platt, R. (2022b).
\newblock {SO(2)}-equivariant reinforcement learning.
\newblock In {\em International Conference on Learning Representations (ICLR)}.
\newblock Spotlight.

\bibitem[Wang et~al., 2021]{wang2021equivariant}
Wang, D., Walters, R., Zhu, X., and Platt, R. (2021).
\newblock Equivariant {$Q$} learning in spatial action spaces.
\newblock In {\em Conference on Robot Learning (CoRL)}.

\bibitem[Xiao et~al., 2022]{Xiao2022mvp}
Xiao, T., Radosavovic, I., Darrell, T., and Malik, J. (2022).
\newblock Masked visual pre-training for motor control.
\newblock {\em arXiv:2203.06173}.

\bibitem[Xie et~al., 2024]{xie2024generalization}
Xie, A., Lee, L., Xiao, T., and Finn, C. (2024).
\newblock Decomposing the generalization gap in imitation learning for visual
  robotic manipulation.
\newblock In {\em Proceedings of the IEEE International Conference on Robotics
  and Automation (ICRA)}.

\bibitem[Xie et~al., 2026]{xie2026multicameraviewscalingdataefficient}
Xie, Y., Wang, Y., Zhao, S., Wu, C.-E., Tomizuka, M., Xie, J., and Fang, H.-S.
  (2026).
\newblock Multi-camera view scaling for data-efficient robot imitation
  learning.
\newblock arXiv:2604.00557.

\bibitem[Xiong et~al., 2021]{xiong2021flowequivariance}
Xiong, Y., Ren, M., Zeng, W., and Urtasun, R. (2021).
\newblock Self-supervised representation learning from flow equivariance.
\newblock In {\em Proceedings of the IEEE/CVF International Conference on
  Computer Vision (ICCV)}.

\bibitem[Yang et~al., 2024a]{yang2024equibot}
Yang, J., Cao, Z.-a., Deng, C., Antonova, R., Song, S., and Bohg, J. (2024a).
\newblock {EquiBot}: {SIM(3)}-equivariant diffusion policy for generalizable
  and data efficient learning.
\newblock In {\em Conference on Robot Learning (CoRL)}.

\bibitem[Yang et~al., 2024b]{yang2024equivact}
Yang, J., Deng, C., Wu, J., Antonova, R., Guibas, L., and Bohg, J. (2024b).
\newblock {EquivAct}: {SIM(3)}-equivariant visuomotor policies beyond rigid
  object manipulation.
\newblock In {\em IEEE International Conference on Robotics and Automation
  (ICRA)}, pages 9249--9255.

\bibitem[Yang et~al., 2025]{yang2025invariance}
Yang, J., Finn, C., and Sadigh, D. (2025).
\newblock Invariance co-training for robot visual generalization.
\newblock {\em arXiv preprint arXiv:2512.05230}.

\bibitem[Yu et~al., 2020]{yu2020metaworld}
Yu, T., Quillen, D., He, Z., Julian, R., Hausman, K., Finn, C., and Levine, S.
  (2020).
\newblock Meta-world: A benchmark and evaluation for multi-task and meta
  reinforcement learning.
\newblock In {\em Proceedings of the Conference on Robot Learning (CoRL)}.

\bibitem[Zhang et~al., 2025]{zhang2025canonicalpolicy}
Zhang, Z., Xu, Z., Lakamsani, J.~N., and She, Y. (2025).
\newblock Canonical policy: Learning canonical 3d representation for
  se(3)-equivariant policy.

\bibitem[Zhou et~al., 2016]{zhou2016cycle}
Zhou, T., Kr{\"a}henb{\"u}hl, P., Aubry, M., Huang, Q., and Efros, A.~A.
  (2016).
\newblock Learning dense correspondence via {3D}-guided cycle consistency.
\newblock In {\em Proceedings of the IEEE Conference on Computer Vision and
  Pattern Recognition (CVPR)}.

\bibitem[Zhou et~al., 2019]{zhou2019continuity}
Zhou, Y., Barnes, C., Lu, J., Yang, J., and Li, H. (2019).
\newblock On the continuity of rotation representations in neural networks.
\newblock In {\em CVPR}.

\bibitem[Zhu et~al., 2017]{zhu2017cyclegan}
Zhu, J.-Y., Park, T., Isola, P., and Efros, A.~A. (2017).
\newblock Unpaired image-to-image translation using cycle-consistent
  adversarial networks.
\newblock In {\em Proceedings of the IEEE International Conference on Computer
  Vision (ICCV)}.

\end{thebibliography}

\appendix

\section{MetaWorld Camera Configuration}
\label{app:metaworld_cameras}

MetaWorld encoder pretraining uses fixed cameras whose azimuth and elevation vary, with distance varied as a pose augmentation (Table~\ref{tab:metaworld_cameras}). The 20-camera azimuth pool follows ReViWo~\citep{pang2025reviwo}.
This three-dimensional pose variation motivates our $SO(3)$ treatment of viewpoint on MetaWorld.

The main protocol evaluates in-distribution cameras from the pretraining pool and out-of-distribution cameras that vary in azimuth at fixed elevation and distance (Tables~\ref{tab:cam_results_tasks_merged} and~\ref{tab:mw_main}). Out-of-distribution azimuths are classified as interpolation within the training clusters or extrapolation in the gaps between them. A harder stress test spans a wider elevation and distance range (Section~\ref{sec:ablations}, Table~\ref{tab:interp_extrap}).
Pretraining covers 17 tasks: \textit{assembly}, \textit{basketball}, \textit{button-press}, \textit{coffee-button}, \textit{coffee-push}, \textit{dial-turn}, \textit{door-open}, \textit{door-unlock}, \textit{drawer-open}, \textit{faucet-open}, \textit{handle-pull-side}, \textit{pick-place}, \textit{push}, \textit{reach}, \textit{soccer}, \textit{window-close}, and \textit{window-open}.
For the main evaluation, each camera is evaluated with three policy-training seeds and ten trials per seed. Reported mean$\pm$std is across cameras.

\section{LIBERO-Goal Camera Viewpoint Pool}
\label{app:angles}

All LIBERO-Goal views share elevation $= 30^\circ$ and distance $= 1.3$m from the scene center. The canonical viewpoint faces the manipulation workspace from across the tabletop and robot arm. We restrict the main pretraining pool to a narrow azimuth range because tabletop objects begin to occlude the workspace beyond it (Tables~\ref{tab:angle_pool_20} and~\ref{tab:angle_pool_40} list the main and wider pools). With elevation and distance fixed, we model viewpoint as an $SO(2)$ rotation, which is sufficient in this regime and avoids the extra degrees of freedom of the full $SO(3)$ model used on MetaWorld.

The evaluation split follows pretraining coverage rather than a fixed angular range. ID angles are drawn from the pretraining pool, while OOD angles include both unsampled interior views and views beyond the pool's realized span (Tables~\ref{tab:libero_percam_merged} and~\ref{tab:angle_pool_20}).
Each evaluation camera is evaluated with three policy-training seeds and ten trials per seed. Reported mean$\pm$std is across the per-camera success rates within each split.

\begin{table}[h!]
  \begin{minipage}[t]{0.50\linewidth}
    \centering
    \captionof{table}{
      MetaWorld camera azimuth, elevation, and distance (20 cameras), grouped by cluster.
      ($^*$) marks the canonical view.
      Figure~\ref{fig:cam_ablation} shows the placements of these cameras.
    }
    \label{tab:metaworld_cameras}
    \small
    \setlength{\tabcolsep}{3pt}
    \begin{minipage}[t]{0.48\linewidth}
      \centering
      \textit{Cluster 1} ($\approx 0^\circ$) \\[3pt]
      \begin{tabular}{r r r}
        \toprule
        \textbf{Az.} & \textbf{El.} & \textbf{Dist.} \\
        \midrule
          8.0 & $-34.4$ & $1.11$ \\
         11.0 & $-49.0$ & $1.19$ \\
         17.0 & $-30.5$ & $1.37$ \\
         20.0 & $-24.3$ & $1.13$ \\
         28.0 & $-43.1$ & $1.11$ \\
         35.0 & $-51.3$ & $1.30$ \\
        324.0 & $-38.6$ & $1.49$ \\
        333.0 & $-44.9$ & $1.32$ \\
        339.0 & $-26.8$ & $1.35$ \\
        351.0 & $-25.5$ & $1.33$ \\
        \bottomrule
      \end{tabular}
    \end{minipage}
    \hfill
    \begin{minipage}[t]{0.48\linewidth}
      \centering
      \textit{Cluster 2} ($\approx 180^\circ$) \\[3pt]
      \begin{tabular}{r r r}
        \toprule
        \textbf{Az.} & \textbf{El.} & \textbf{Dist.} \\
        \midrule
        $136.0^{*}$ & $-25.0$ & $1.30$ \\
        144.0 & $-34.0$ & $1.32$ \\
        148.0 & $-51.2$ & $1.34$ \\
        152.0 & $-27.6$ & $1.10$ \\
        159.0 & $-27.8$ & $1.38$ \\
        180.0 & $-46.4$ & $1.16$ \\
        194.0 & $-21.7$ & $1.23$ \\
        195.0 & $-56.3$ & $1.14$ \\
        198.0 & $-26.1$ & $1.34$ \\
        219.0 & $-27.7$ & $1.39$ \\
        \bottomrule
      \end{tabular}
    \end{minipage}
  \end{minipage}
  \hfill
  \begin{minipage}[t]{0.24\linewidth}
    \centering
    \captionof{table}{Azimuth angles in the $\pm20^\circ$ pretraining pool (20 views).}
    \label{tab:angle_pool_20}
    \small
    \setlength{\tabcolsep}{4pt}
    \begin{tabular}{*{2}{r}}
      \toprule
      \multicolumn{2}{c}{\textbf{Az.\,(deg.)}} \\
      \midrule
      $-18.72$ & $-17.95$ \\
      $-15.45$ & $-13.55$ \\
      $-10.53$ & $-8.65$  \\
      $-6.22$  & $-5.83$  \\
      $-3.16$  & $-1.94$  \\
      $0.00$   & $3.01$   \\
      $4.05$   & $6.40$   \\
      $9.30$   & $11.09$  \\
      $12.44$  & $15.18$  \\
      $17.62$  & $18.01$  \\
      \bottomrule
    \end{tabular}
  \end{minipage}
  \hfill
  \begin{minipage}[t]{0.24\linewidth}
    \centering
    \captionof{table}{Azimuth angles in the $\pm40^\circ$ pretraining pool (20 views).}
    \label{tab:angle_pool_40}
    \small
    \setlength{\tabcolsep}{4pt}
    \begin{tabular}{*{2}{r}}
      \toprule
      \multicolumn{2}{c}{\textbf{Az.\,(deg.)}} \\
      \midrule
      $-37.44$ & $-35.90$ \\
      $-30.90$ & $-27.11$ \\
      $-21.05$ & $-17.29$ \\
      $-12.43$ & $-11.65$ \\
      $-6.31$  & $0.00$   \\
      $0.50$   & $4.12$   \\
      $8.87$   & $14.02$  \\
      $16.11$  & $20.80$  \\
      $26.60$  & $30.18$  \\
      $32.88$  & $38.36$  \\
      \bottomrule
    \end{tabular}
  \end{minipage}
\end{table}

\section{xArm Camera Configuration}
\label{app:xarm_cameras}

For the real-world xArm experiments, the encoder is pretrained from fixed in-distribution viewpoints and the policy is trained from demonstrations at the canonical viewpoint only. Evaluation includes ID placements and OOD placements that shift both azimuth and elevation relative to the pretraining cameras, probing generalization beyond the encoder pretraining pool (Figure~\ref{fig:xarm_per_camera} and Table~\ref{tab:xarm}).
All cameras are approximately $1$\,m from the workspace.
The setup uses a UFACTORY xArm 7 with an xArm Gripper and RealSense RGB cameras. VR-teleoperated demonstrations~\citep{iyer2024open} are recorded at 30\,Hz and resampled to 10\,Hz by cubic-spline interpolation. Table~\ref{tab:xarm} pools ten trials per camera over the two cameras in each split, using one training seed.

\section{xArm Task Descriptions and Result Analyses}
\label{app:xarm}

\begin{figure}[h!]
  \centering
  \footnotesize
  \textbf{Button press, \name (success)}\\
  \includegraphics[width=\linewidth]{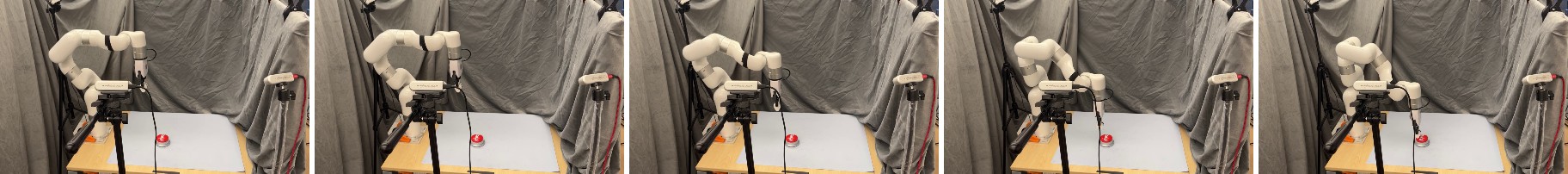}\\[3pt]
  \textbf{Button press, \name (failure)}\\
  \includegraphics[width=\linewidth]{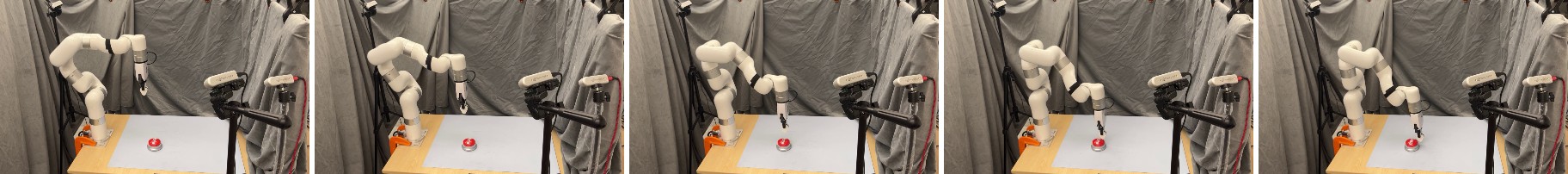}\\[3pt]
  \textbf{Pick and place, DynaMo (success)}\\
  \includegraphics[width=\linewidth]{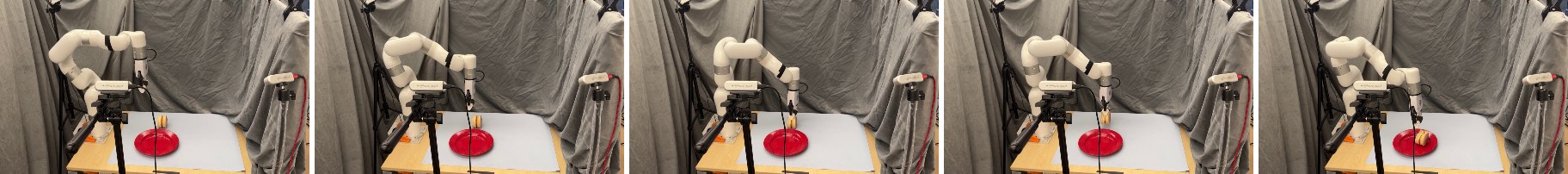}\\[3pt]
  \textbf{Pick and place, \name (failure)}\\
  \includegraphics[width=\linewidth]{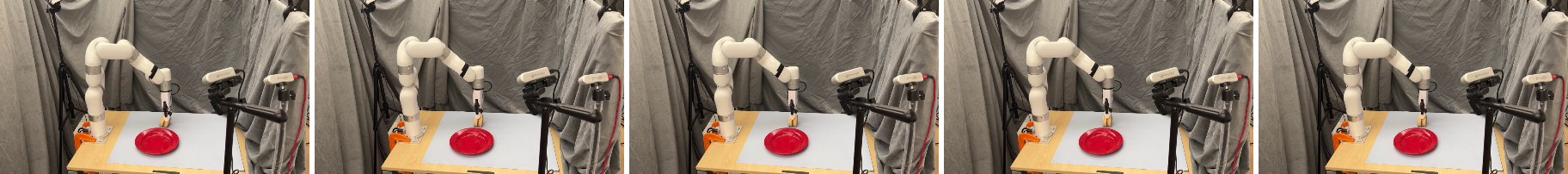}\\[3pt]
  \textbf{Drawer close, \name (success)}\\
  \includegraphics[width=\linewidth]{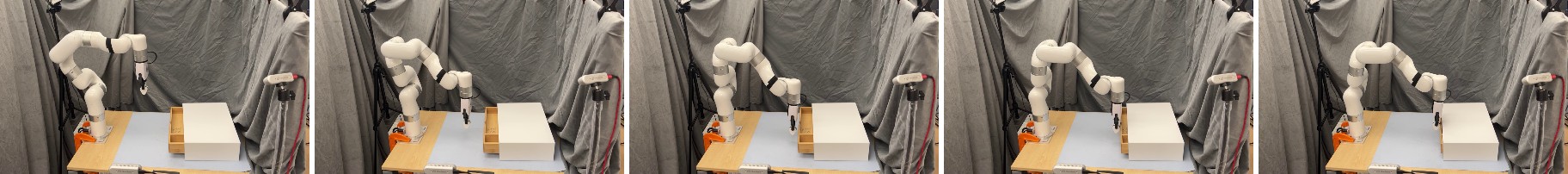}\\[3pt]
  \textbf{Drawer close, DynaMo (failure)}\\
  \includegraphics[width=\linewidth]{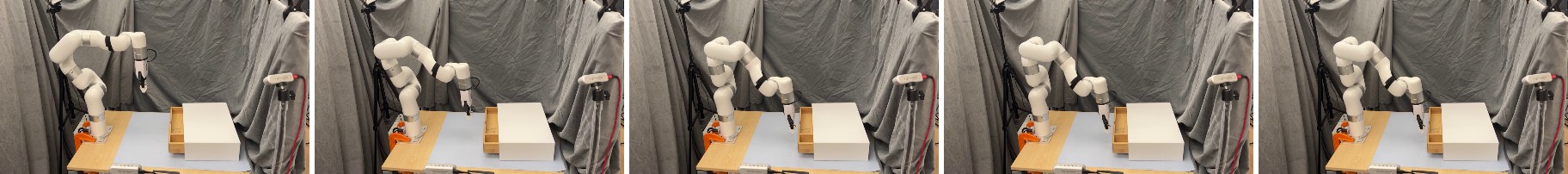}
  \caption{
    Representative xArm rollouts.
  }
  \label{fig:xarm_demos}
\end{figure}

We evaluate three real-world manipulation tasks of differing precision requirements and contact tolerance. Figure~\ref{fig:xarm_demos} shows representative rollouts for each task and method, with five frames sampled evenly from the first to the last frame of each episode.

\paragraph{Demonstrations and object placement.}
We collect 80 demonstrations for \textit{drawer close}, 80 for \textit{pick-and-place}, and 40 for \textit{button press}, using three calibrated cameras. Resampling matches the robot control frequency (only recordings from the two ID cameras of Figure~\ref{fig:xarm_per_camera} are used, and the third camera is excluded from training and evaluation). Episodes are typically $\approx\!13$\,s, $\approx\!16$\,s, and $\approx\!10$\,s long for the three tasks, respectively. The arm always starts from the same home pose ($<\!1$\,mm variation across demos). For each task, the target object is placed within an in-distribution zone of roughly $12 \times 14$\,cm (drawer handle), $10 \times 9$\,cm (toy to be grasped in pick-and-place), and $10 \times 12$\,cm (button) in the table plane. Real-robot rollouts in Table~\ref{tab:xarm} are run on a structured grid of $\approx\!5$ positions per task drawn from the edges of these envelopes, with the same positions reused across methods to control for placement noise.

\paragraph{Button press.}
The target is a toy button of $7.6$\,cm diameter. Actuation requires near-center contact because off-center contact can cause the button to slip rather than depress (Figure~\ref{fig:xarm_demos} contrasts a successful contact with such a failure). Every baseline's success falls sharply from ID to OOD cameras. \name also declines pooled ID to OOD (Table~\ref{tab:xarm}) but remains relatively stable across cameras (Figure~\ref{fig:xarm_per_camera}).

\paragraph{Pick-and-place.}
The task places a deformable toy souffl\'e pancake of $7.6$\,cm diameter onto a $25.4$\,cm plate. Deformability and slippage complicate grasping. \name has the highest pooled success and leads at OOD cameras (Table~\ref{tab:xarm}), although this is its lowest-success xArm task. Figure~\ref{fig:xarm_demos} shows a representative failure.

\paragraph{Drawer close.}
The task pushes a wooden box into an open drawer of dimensions $40.6 \times 25.4 \times 7.6$\,cm. The drawer front's large flat surface tolerates imprecise contact. \name leads at OOD cameras, while ReViWo is the strongest ID competitor (Table~\ref{tab:xarm}). Figure~\ref{fig:xarm_demos} shows an OOD rollout.

\section{Implementation Details}
\label{app:impl}

\subsection{Encoder Pretraining}

Table~\ref{tab:mw_enc_arch} lists the backbone architecture, optimizer, and pretraining dataset for all three benchmarks. Table~\ref{tab:mw_enc_loss} lists the loss coefficients for MetaWorld and LIBERO-Goal (xArm reuses MetaWorld's). The canonical oversample weight upweights pairs containing the canonical camera within $\mathcal{L}_\mathrm{canonical}$ only. Encoder pretraining runs on 4$\times$RTX~6000~Ada for MetaWorld and xArm, or 2$\times$RTX~6000~Ada for LIBERO-Goal.
On LIBERO-Goal, the view predictor outputs a unit-norm $[\sin\theta, \cos\theta]$ vector trained with squared-error loss, and the rotation projector receives each conditioning rotation as a flattened $2 \times 2$ matrix. $\mathcal{L}_\text{xview}$ and VICReg are active from epoch~1 on all three benchmarks. Table~\ref{tab:mw_enc_arch}'s Loss warmup row gives when $\mathcal{L}_\text{canonical}$ and $\mathcal{L}_\text{angle}$ turn on.

\begin{table}[h!]
  \centering
  \caption{Encoder architecture, optimizer, and pretraining dataset, by benchmark.}
  \label{tab:mw_enc_arch}\label{tab:mw_enc_opt}\label{tab:lib_enc_arch}\label{tab:lib_enc_opt}\label{tab:xarm_enc_arch}\label{tab:xarm_enc_opt}
  \small
  \setlength{\tabcolsep}{6pt}
  \begin{tabular}{lccc}
    \toprule
    & \textbf{MetaWorld} & \textbf{LIBERO-Goal} & \textbf{xArm} \\
    \midrule
    \multicolumn{4}{l}{\textit{Architecture}} \\
    Backbone                    & ResNet-18 & ResNet-18 & ResNet-18 \\
    Image size                  & $224 \times 224$ & $224 \times 224$ & $224 \times 224$ \\
    Encoder output dim ($d$)    & 512 & 512 & 512 \\
    Feature interface           & $7\times7$ spatial map & GAP (no spatial map) & $7\times7$ spatial map \\
    Rotation projector          & $6 \to 64 \to 64$ & $4 \to 64 \to 64$ & $6 \to 64 \to 64$ \\
    View SSL transformer (L/H/dim) & 4/4/128 & 6/6/120 & 4/4/128 \\
    \midrule
    \multicolumn{4}{l}{\textit{Optimizer}} \\
    Optimizer                   & AdamW & AdamW & AdamW \\
    Learning rate                & $2\times10^{-4}$ & $1\times10^{-4}$ & $2\times10^{-4}$ \\
    $(\beta_1,\beta_2)$         & $(0.9,0.999)$ & $(0.9,0.999)$ & $(0.9,0.999)$ \\
    Weight decay                & $0.0$ & $0.0$ & $0.0$ \\
    Gradient clip               & $0.1$ & $0.1$ & $0.1$ \\
    LR schedule                 & Constant & Constant & Constant \\
    Batch size                  & 256 & 128 & 256 \\
    Training epochs             & 500 & 60 ($\pm20^\circ$), 80 ($\pm40^\circ$) & 400 \\
    Checkpoint used              & Epoch 400 & Epoch 40 & Epoch 400 \\
    Loss warmup                 & 10 epochs & 5 epochs & 10 epochs \\
    Window size $T$             & 5 & 5 & 5 \\
    \midrule
    \multicolumn{4}{l}{\textit{Dataset}} \\
    Tasks $\times$ demos        & $17\times15=255$ traj. & $10\times50=500$ traj. & $3\times(40\text{--}80)=200$ traj. \\
    Camera pool                 & 20 fixed cameras & 20 cameras & 2 cameras \\
    Azimuth                     & two clusters ($\approx0^\circ,\approx180^\circ$) & $\pm20^\circ$, $\pm40^\circ$ & $160^\circ$, $300^\circ$ \\
    Elevation                   & $[-56.3^\circ,-21.7^\circ]$ & $30^\circ$ fixed & $50^\circ$, $35^\circ$ \\
    Canonical                   & $136^\circ$ & $\theta=0^\circ$ (frontal) & $300^\circ$ \\
    \bottomrule
  \end{tabular}
\end{table}

\begin{table}[h!]
  \centering
  \caption{Encoder loss coefficients, MetaWorld vs.\ LIBERO-Goal.}
  \label{tab:mw_enc_loss}\label{tab:lib_enc_loss}
  \small
  \setlength{\tabcolsep}{10pt}
  \begin{tabular}{lcc}
    \toprule
    \textbf{Coefficient} & \textbf{MetaWorld} & \textbf{LIBERO-Goal} \\
    \midrule
    $\alpha_\text{angle}$           & $0.5$ & $0.5$ \\
    $\alpha_\text{canonical}$       & $0.5$ & $1.0$ \\
    $\alpha_\text{xview}$           & $1.0$ & $1.0$ \\
    Canonical oversample weight     & $4.0$ & $1.0$ \\
    Variance reg.\ coef.\           & $1.0$ & $1.0$ \\
    Covariance reg.\ coef.\         & $0.04$ & $0.04$ \\
    VICReg scope                    & enc.\ $+$ canonical $+$ rot.\ latents & rotation latents $+$ enc.\ covariance \\
    \bottomrule
  \end{tabular}
\end{table}

\phantomsection\label{app:benchmark_adaptive}
\noindent\textbf{Benchmark-adaptive choices.} LIBERO-Goal's objective settings differ from MetaWorld's because all $500$ of its demonstrations share a single kitchen scene. In this low-diversity setting, VICReg's variance term on encoder and canonical features opposes canonical alignment by penalizing the batch-variance reduction driven by $\mathcal{L}_\mathrm{canonical}$, so we restrict variance terms to the rotation latents while keeping encoder covariance regularization. We also allow $\mathcal{L}_\mathrm{angle}$ to shape the encoder rather than detaching it (as on MetaWorld), making features more rotation-discriminative. Both benchmark-adaptive choices were selected using single-seed VQ-BeT policy rollouts at the canonical camera ($\theta=0^\circ$), which is also included in the headline evaluation in Table~\ref{tab:libero_main}. It is not a separate validation camera. In the full $10$-camera ablation, adding encoder and canonical VICReg drastically reduces success in both ID and OOD relative to \name's full result (Table~\ref{tab:libero_main}), while detaching the angle head has a much smaller cost in both settings. The canonical-loss weight and the removal of canonical-pair oversampling were set in advance and not tuned. Keeping every other LIBERO-Goal setting and only widening the angle predictor to output an $SO(3)$ rotation instead of an $SO(2)$ angle trails the $SO(2)$ variant by a smaller margin in both settings, but still beats every baseline in Table~\ref{tab:libero_main}.

\subsection{Policy Training}

MetaWorld's Easy and Medium tasks have fixed goal configurations, while Hard tasks have randomized goals and condition on a 3D proprioceptive target position. Tables~\ref{tab:mw_pol_arch} and~\ref{tab:mw_pol_opt} give the DiTFlow architecture, optimizer, dataset, and training epochs. Appendix~\ref{app:checkpoint} describes checkpoint selection. Mean demonstration length $T_\text{mean}$ is 79.6 (door-open), 86.1 (window-open), 78.4 (drawer-close), and 93.6 (assembly) steps.

\begin{table}[h!]
  \centering
\begin{minipage}[t]{0.40\linewidth}
  \centering
  \centering
  \captionof{table}{DiTFlow policy architecture (MetaWorld). $\text{obs\_dim}$ is \name's per-token width. Baselines enter at their own feature width (Table~\ref{tab:baseline_interface}).}
  \label{tab:mw_pol_arch}
    \footnotesize
    \setlength{\tabcolsep}{3pt}
    \begin{tabular}{lcc}
      \toprule
      \textbf{Component} & \textbf{Easy/Med} & \textbf{Hard} \\
      \midrule
      Training epochs                     & 600 & 1000 \\
      Transformer (L/H/dim) & 8/8/256 & 8/8/256 \\
      $\text{obs\_dim}$                   & 512 & 512 \\
      $\text{goal\_dim}$                  & 0   & 3   \\
      $\text{act\_dim}$                   & 4   & 4   \\
      Window size $T_\text{obs}$          & 2   & 2   \\
      Action chunk size                   & 4   & 4   \\
      Diffusion inference steps           & 10  & 30  \\
      \bottomrule
    \end{tabular}
\end{minipage}
  \hfill
\begin{minipage}[t]{0.58\linewidth}
  \centering
  \centering
  \captionof{table}{DiTFlow policy optimizer and dataset, MetaWorld vs.\ xArm.}
  \label{tab:mw_pol_opt}\label{tab:xarm_pol_opt}
    \centering
    \footnotesize
    \setlength{\tabcolsep}{3pt}
    \begin{tabular}{lcc}
      \toprule
      \textbf{Hyperparameter} & \textbf{MetaWorld} & \textbf{xArm} \\
      \midrule
      Optimizer               & AdamW & AdamW \\
      Learning rate           & $1 \times 10^{-4}$ & $2 \times 10^{-4}$ \\
      $(\beta_1, \beta_2)$    & $(0.9,\ 0.999)$ & $(0.9,\ 0.999)$ \\
      Weight decay            & $1 \times 10^{-3}$ & $1 \times 10^{-3}$ \\
      LR warmup steps         & 1000 & 250 \\
      Gradient clip           & $1.0$ & $1.0$ \\
      Batch size              & 64 & 256 \\
      Image augmentation      & Random crop, pad $= 8$ & Random crop, pad $= 16$ \\
      \midrule
      Demonstrations per task & 50 (canonical view) & 40--80 (Appendix~\ref{app:xarm}) \\
      Canonical               & $136^\circ$ & $300^\circ$ \\
      \bottomrule
    \end{tabular}
\end{minipage}
\end{table}

A single xArm encoder is pretrained jointly across tasks and shared by all task policies. Its settings and final checkpoint are given in Table~\ref{tab:mw_enc_arch}. Table~\ref{tab:lib_pol_arch} lists the LIBERO-Goal policy architecture, optimizer, and schedule.
\begin{table}[h!]
  \centering
  \caption{LIBERO-Goal VQ-BeT architecture (left) and optimizer and schedule (right). Widths are \name's. Baseline widths appear in Table~\ref{tab:baseline_interface}.}
  \label{tab:lib_pol_arch}
  \small
  \begin{minipage}[t]{0.46\linewidth}
    \centering
    \setlength{\tabcolsep}{4pt}
    \begin{tabular}{ll}
      \toprule
      \textbf{Component} & \textbf{Value} \\
      \midrule
      Transformer (L/H/dim)                    & 6 / 6 / 120 \\
      Obs.\ dim / goal dim                     & 512 / 512 \\
      Action dim                               & 7 \\
      Obs.\ window size                        & 10 \\
      Action chunk size                        & 1 \\
      VQ-VAE codebook/groups                   & 16 / 2 \\
      VQ-VAE fit steps                         & 884 \\
      \bottomrule
    \end{tabular}
  \end{minipage}
  \hfill
  \begin{minipage}[t]{0.50\linewidth}
    \centering
    \setlength{\tabcolsep}{10pt}
    \begin{tabular}{ll}
      \toprule
      \textbf{Hyperparameter} & \textbf{Value} \\
      \midrule
      Optimizer               & AdamW \\
      Learning rate           & $5.5 \times 10^{-5}$ \\
      $(\beta_1, \beta_2)$    & $(0.9,\ 0.999)$ \\
      Weight decay            & $2 \times 10^{-4}$ \\
      Image augmentation      & None (following DynaMo) \\
      Batch size              & 64 \\
      Training epochs         & 50 \\
      Train fraction          & 0.9 \\
      Eval frequency          & Every 10 epochs \\
      Env evals (train / final) & 100 / 100 \\
      \bottomrule
    \end{tabular}
  \end{minipage}
\end{table}

\subsection{Feature Interface of Each Method}
\label{app:baseline_interface}

\begin{wraptable}{l}{0.66\linewidth}
  \centering
  \caption{Feature interface, by method. $^\dagger$Trained MLP adapter (see text).}
  \label{tab:baseline_interface}
  \footnotesize
  \renewcommand{\arraystretch}{0.9}
  \setlength{\tabcolsep}{3pt}
  \begin{tabular}{lll}
    \toprule
    \textbf{Method} & \textbf{MetaWorld (DiTFlow)} & \textbf{LIBERO-Goal (VQ-BeT)} \\
    \midrule
    ResNet-18 (ImageNet) & GAP, $512$ & GAP, $512$ \\
    VC-1 (ViT-B/16)       & CLS token, $768$ & CLS token, $768$ \\
    DINOv2 (ViT-B/14)     & CLS token, $768$ & CLS token, $768$ \\
    V-JEPA2 (ViT-B/16) & mean patch tokens, $768$ & mean patch tokens, $768$ \\
    DynaMo (ResNet-18)    & GAP, $512$ & GAP, $512$ \\
    ReViWo (8-layer transformer) & $196{\times}64$ tokens & $12544$ flat $\to$ MLP $\to 512^\dagger$ \\
    VILA (5-block CNN)    & GAP, $512$ & GAP, $512$ \\
    \name\ (ResNet-18)    & $49{\times}512$ tokens, warped & GAP, $512$, warped \\
    \bottomrule
  \end{tabular}
\end{wraptable}

Table~\ref{tab:baseline_interface} lists each method's policy-facing feature and width, and backbone. Each feature enters through the policy's own input linear layer, which is trained with the rest of the policy. All baselines receive the same $224{\times}224$ inputs as \name's own encoder (Table~\ref{tab:mw_enc_arch}) except V-JEPA2, whose pretrained checkpoint requires $384{\times}384$. On MetaWorld, a flat feature forms one observation token per timestep, concatenated with the $11$-dimensional proprioceptive state. Spatial features use a spatial DiTFlow variant with a shared token projection, a learned 2D position embedding and a separate proprioceptive token. Only the input layer and, for spatial features, the embedding depend on feature shape. On LIBERO-Goal, observation and goal images pass through the same encoder and their features are concatenated before VQ-BeT's input layer.

On LIBERO-Goal, ReViWo uses a trainable two-layer MLP adapter between its frozen encoder and the policy for both observation and goal features. It is the only trainable module outside the policy across both benchmarks and is trained jointly with the policy while the encoder stays frozen. ReViWo's frozen encoder is substantially smaller than \name's frozen modules on both benchmarks, although including the LIBERO-Goal adapter makes it slightly larger. On MetaWorld, ReViWo's tokens enter the spatial policy directly.

\section{Checkpoint Selection}
\label{app:checkpoint}

Encoder checkpoints are fixed in advance for each benchmark and are not selected on downstream success (Table~\ref{tab:mw_enc_arch}'s Checkpoint used row), used for both \name and DynaMo.
As a convergence check on LIBERO, a 2-layer MLP probe (512 $\to$ 256 $\to$ output) predicting proprioceptive state from frozen features on a held-out split had plateaued by epoch 40 for both \name and DynaMo.
For the wider $\pm40^\circ$ encoders of Appendix~\ref{app:wider_range}, we use epoch 80 for \name and epoch 60 for DynaMo, by which point the probe had also plateaued.
ReViWo selects the checkpoint with the lowest training-batch loss, which occurred at the last check in all three runs. Its MetaWorld tokenizer trains for $200$ epochs on $8$ of the $20$ pretraining-pool views per sample, using the authors' released code without per-benchmark search. VILA's two-stage LAPO$\to$actor pipeline trains for up to $300$ epochs per stage. Its inverse-dynamics run ended early, so we use the last saved checkpoint, epoch $250$, after its training loss had plateaued well before that point. Both baselines use the common behavior-cloning checkpoint rule below.

Behavior-cloning policy checkpoints on MetaWorld and LIBERO-Goal are selected by one rule, applied identically to \name and to every baseline. The policy is rolled out periodically in simulation during training, and its checkpoint is saved whenever the mean rollout success is strictly higher than in every earlier round, including the round run at the end of training. Only the best and last checkpoints are kept. The headline MetaWorld and LIBERO-Goal results use the best. On MetaWorld, each round runs ten episodes, one per camera, every 100 epochs. These cameras use a different configuration from the evaluation protocol. They sit at the six ID azimuths and at $0^\circ$, $70^\circ$, $100^\circ$, and $170^\circ$, all at a distance of $1.30$\,m and elevations between $-21.1^\circ$ and $-27.8^\circ$. None of these ten poses matches an evaluation camera (Table~\ref{tab:cam_results_tasks_merged}) or a pretraining camera (Table~\ref{tab:metaworld_cameras}). Where the azimuths coincide, elevation differs by $3.1^\circ$ to $28.1^\circ$ and distance by up to $0.19$\,m. For example, the OOD cameras at $0^\circ$ and $170^\circ$ are evaluated at $-35^\circ$ and $1.25$\,m, whereas selection used cameras at $-26^\circ$ and $1.30$\,m. The azimuths $125^\circ$ and $310^\circ$ do not appear at all. With one episode per camera, this selection signal is weak.
On LIBERO-Goal, selection uses the same ten camera poses as evaluation (Table~\ref{tab:libero_percam_merged}, cadence and episode count in Table~\ref{tab:lib_pol_arch}), so it includes all five OOD cameras.
The LIBERO-Goal objective settings of Appendix~\ref{app:benchmark_adaptive} were compared using canonical-camera rollouts, separately from policy checkpoint selection.

\section{Effect of Wider Encoder Training Range}
\label{app:wider_range}

Training encoders on a wider azimuth pool did not consistently improve downstream success over the main pool, which we retain throughout the paper (Tables~\ref{tab:angle_pool_20} and~\ref{tab:angle_pool_40}).

\section{Encoder Quality Analysis}
\label{app:encoder_quality}

Table~\ref{tab:encoder_probe} reports encoder quality on the $\pm20^\circ$ pretraining pool. \name and DynaMo are evaluated at epoch 40. ReViWo and VILA use final checkpoints trained on our pool with the authors' released code and default hyperparameters, with only dataset-interface adaptations and no per-benchmark search. Probe $R^2$ is the coefficient of determination of a two-layer MLP predicting robot proprioception from frozen features. For \name's OOD probe, these are the self-calibrated warped features consumed by the policy. Effective rank is $\exp(H)$, where $H$ is the entropy of the normalized eigenvalue spectrum of the feature covariance, and is bounded by feature dimension. Average NN distance is the mean distance to the nearest neighbor in each method's feature space. Feature dimensions are $512$ for DynaMo, \name, and VILA, and $64$ for ReViWo's mean-pooled VQ tokens. ReViWo's policy-facing adapter maps the $12544$-D flattened tokens to $512$-D (Appendix~\ref{app:baseline_interface}).

\begin{table*}[t]
  \centering
  \caption{
    Encoder quality on the $\pm20^\circ$ pretraining pool. \textbf{ID}: probe trained and tested at the same in-pool viewpoint. \textbf{OOD}: the same probe evaluated on features from the $25^\circ$ OOD view.
  }
  \label{tab:encoder_probe}
  \small
  \setlength{\tabcolsep}{7pt}
  \begin{tabular}{l ccc ccc cc}
    \toprule
    & \multicolumn{3}{c}{\textbf{ID (same view), R$^2$}} & \multicolumn{3}{c}{\textbf{OOD ($25^\circ$ view), R$^2$}} & & \\
    \cmidrule(lr){2-4}\cmidrule(lr){5-7}
    \textbf{Method}
      & eef pos & eef quat & gripper
      & eef pos & eef quat & gripper
      & \textbf{Eff.\ rank} & \textbf{NN dist} \\
    \midrule
    DynaMo & 0.986 & 0.964 & 0.809 & $-0.59$ & $-5.30$ & $-14.4$ & $\approx$5 & 0.003 \\
    ReViWo & 0.981 & 0.969 & 0.779 & $-0.52$ & $-0.24$ & $-0.43$ & $\approx$5 & 0.073 \\
    VILA   & \textbf{0.995} & \textbf{0.987} & \textbf{0.912} & $0.75$ & $0.27$ & $-0.06$ & $\approx$7 & 0.040 \\
    \rowblue\textbf{\name} & 0.993 & 0.971 & 0.782 & $\mathbf{0.86}$ & $\mathbf{0.38}$ & $\mathbf{0.43}$ & $\approx$64 & 0.089 \\
    \bottomrule
  \end{tabular}
\end{table*}

Same-view end-effector-position probe performance is high for all four methods, so it does not distinguish their view invariance (Table~\ref{tab:encoder_probe}). On the OOD view, DynaMo and ReViWo have negative R$^2$ on all three targets, while VILA remains positive on position and orientation.
\name's raw encoder also fails there, as expected for an equivariant rather than invariant representation. Its warped features are the only ones positive on all three targets.

\begin{figure}
  \centering
  \includegraphics[width=\linewidth]{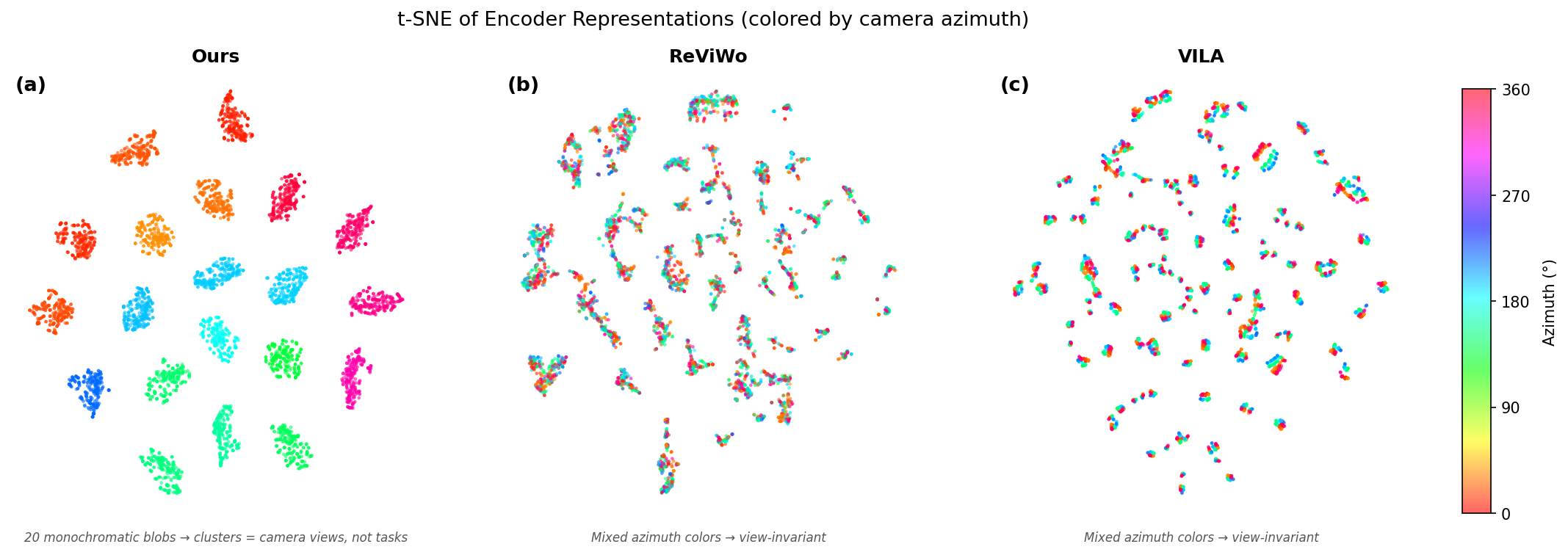}
  \caption{
    \textbf{t-SNE of encoder representations colored by camera azimuth} (5,100 points, 20 cameras, MetaWorld features). Unlike invariance, \name's equivariance keeps viewpoint available to the warp.
  }
  \label{fig:tsne_azimuth}
\end{figure}

\name's features form 20 distinct, monochromatic blobs organized by azimuth, confirming that the encoder is explicitly viewpoint-sensitive. ReViWo shows mixed-azimuth clusters, reflecting a view-invariant encoder that suppresses viewpoint information, while VILA's clusters are less mixed and its azimuth remains recoverable (Figure~\ref{fig:tsne_azimuth}).
The same embeddings, colored by task instead of azimuth, are consistent with task content and viewpoint being factored. The same task at different viewpoints falls in different azimuth clusters, while the same viewpoint groups tasks together.

DynaMo has the smallest average nearest-neighbor distance in Table~\ref{tab:encoder_probe}, so its features are locally concentrated in its own feature space.
Because nearest-neighbor distance depends on feature scale and dimension, we report it descriptively and do not use it to rank representation quality.

\begin{figure}
  \centering
  \includegraphics[width=\linewidth]{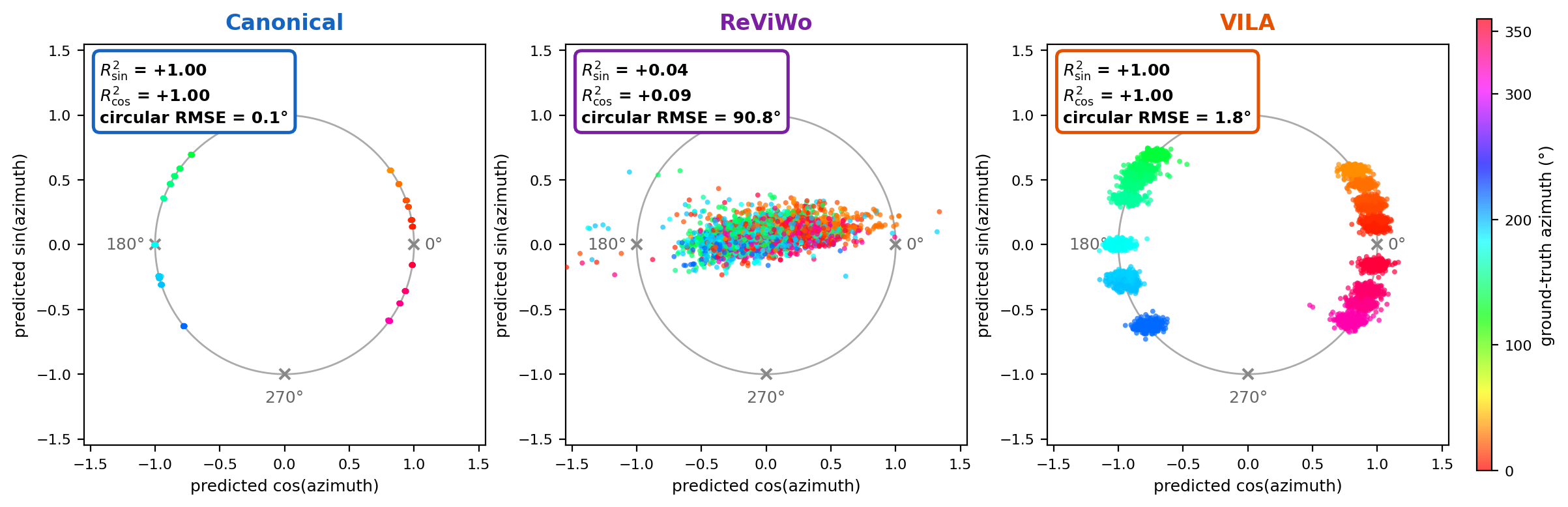}
  \caption{
    \textbf{Linear decodability of camera azimuth from frozen features.} \name (left), ReViWo (center), VILA (right).
  }
  \label{fig:azimuth_pred}
\end{figure}

\begin{figure}[h!]
  \centering
  \includegraphics[width=\linewidth]{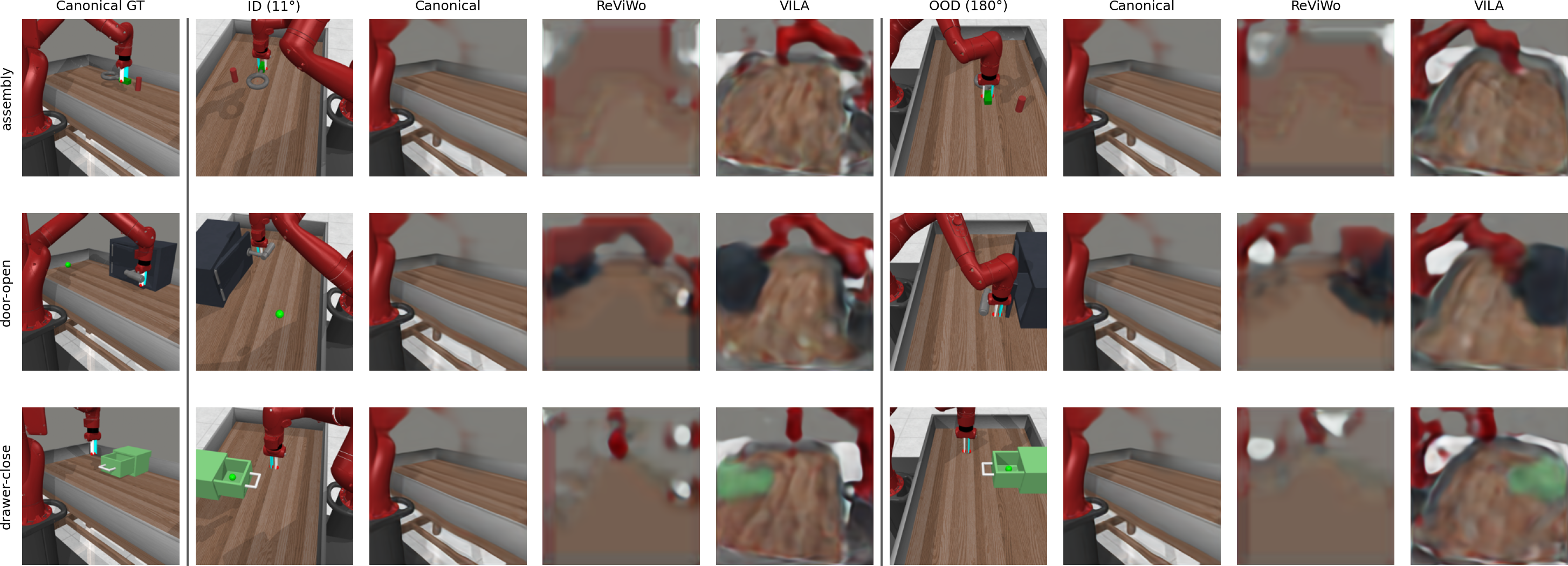}
  \caption{
    Decoder reconstructions from two in-pool input cameras ($11^\circ$ and $180^\circ$), across three of the four tasks (one per row, see Table~\ref{tab:mw_main} for the fourth). The canonical view is in the leftmost column.
  }
  \label{fig:decoder}
\end{figure}

\paragraph{Linear decodability of azimuth.}
We fit linear regressors predicting $\cos(\theta)$ and $\sin(\theta)$ of camera azimuth $\theta$ from frozen encoder features, then plot each sample at its predicted $(\cos,\sin)$ location colored by ground-truth azimuth.
A representation that linearly exposes camera azimuth would map observations to a rainbow-ordered unit circle.
We report circular RMSE, which accounts for $360^\circ$ wraparound.
\name and VILA retain azimuth, whereas ReViWo collapses to a central blob, consistent with a view-invariant encoder that explicitly suppresses azimuth (Figure~\ref{fig:azimuth_pred}).
VILA's policy-facing features also decode to the source camera rather than to the canonical view ($\Delta\mathrm{SSIM} < 0$ on all three benchmarks, Figure~\ref{fig:decoder} and the decoder probe below), so it retains viewpoint without mapping views to a shared frame.
The self-calibrating angle predictor relies on this decodability at inference.

\paragraph{Canonical warp anchors features while preserving scene content.}
On MetaWorld, we probe both stages of a single SO(3) \name model, comparing the raw encoder features against the same features after the canonical warp. Table~\ref{tab:objpose_probe} reports two representation-level measures on frozen features: cross-view feature alignment, the mean cosine similarity between the same physical state seen from different cameras, and the linear decodability of object position, a scene variable that is absent from the 11-dimensional proprioceptive state and so can only come from vision. The warp raises cross-view alignment, confirming that it maps different views of a state to nearly the same feature, while object position stays linearly decodable from the canonicalized features, with a small decrease from the raw encoder reflecting the warp discarding view-specific detail (Table~\ref{tab:objpose_probe}).

\begin{wraptable}{l}{0.58\linewidth}
  \centering
  \captionof{table}{
    Frozen-feature probes before and after the canonical warp on MetaWorld.
  }
  \label{tab:objpose_probe}
  \small
  \scriptsize
  \setlength{\tabcolsep}{2pt}
  \begin{tabular}{lcccc}
    \toprule
    \textbf{Features} & \shortstack{\textbf{Cross-view}\\\textbf{alignment}} & \shortstack{\textbf{Object-pos}\\$R^2$} & \shortstack{\textbf{Sim. to real}\\\textbf{canonical}} & \shortstack{\textbf{Canonical-cam.}\\\textbf{hit rate}} \\
    \midrule
    Encoder (equivariant) & $0.80$ & $0.91$ & $0.740$ & $0.5\%$ \\
    Canonical (after warp) & $0.95$ & $0.81$ & $0.941$ & $91.9\%$ \\
    \bottomrule
  \end{tabular}
\end{wraptable}

Cross-view alignment averages over held-out camera-pair frames across tasks. A stricter comparison with the real canonical-view feature of the same state shows that the warp closes most of the gap (Table~\ref{tab:objpose_probe}). The gap closed varies across source cameras, but does not track angular distance from the canonical camera or correspond to the ID/OOD split. The $8^\circ$ camera is the sole exception, with a small negative alignment shift, while every other camera closes a substantial gap.
On LIBERO-Goal, the same probe shows gap closing in every task under a milder viewpoint perturbation. The absolute movement is smaller than on MetaWorld, consistent with the no-warp control already being closer to the canonical feature. Comparing the gap closed makes the two benchmarks comparable on this measure.

\paragraph{What anchors the canonical representation, and how does this relate to view synthesis?}
The canonical-consistency objective (Eq.~\ref{eq:l_can}) aligns two predictions with each other, not against a recorded canonical-view feature, so by itself it does not rule out convergence to a shared point unrelated to the actual canonical camera. $\mathcal{L}_\mathrm{xview}$ provides the anchor. Whenever a sampled pair includes the canonical camera, cross-view supervision pins the corresponding prediction to that camera's recorded feature, biasing the agreement point toward the true canonical distribution rather than an arbitrary attractor. On MetaWorld such pairs are also upweighted (Table~\ref{tab:mw_enc_loss}). This is still feature-space cross-view prediction, and so is mechanically related to view synthesis. It differs in four ways. The target is a frozen feature, not pixels or a rendered image. The policy consumes the predicted canonical feature directly, with no reconstruction step. The consistency objective is symmetric, unlike a one-way reconstruction loss. The representation is validated for control and task-state retention (Table~\ref{tab:state_retention}) instead of image fidelity. We therefore view \name as latent canonicalization for control, not as an image-synthesis pipeline.

\paragraph{Canonical prediction specifically identifies the canonical camera.}
To test whether the warp identifies the canonical camera, we compare each warped feature with encoder features from the pretraining-pool cameras at the same held-out state, excluding the source camera from the candidates. The warp improves canonical-camera identification (Table~\ref{tab:objpose_probe}), and a second independently trained encoder reproduces this pattern in hit rate, mean rank, and margin (Appendix~\ref{app:rotation_input_ladder}).
Identification is not uniform. The $8^\circ$ source camera noted above fails almost completely, with a negative margin, while every other camera has a high hit rate. Door-open is also consistently weaker than the other tasks. A state-mismatch control compared the warped feature with the real canonical feature from a different randomly sampled held-out state and found indistinguishable cosine similarity from the matched-state comparison. We therefore treat it as inconclusive, not as evidence that the warp matches state identity.

\paragraph{Anchoring helps most between widely separated views.}
The measurement above uses the canonical camera as one endpoint.
We also evaluate Eq.~\ref{eq:l_feat} in its general form, predicting one arbitrary view's features from another via $h_\psi(\mathbf{z}_{v_1}, \mathbf{R}_1^{\top}\mathbf{R}_2)$, on $25{,}684$ directed LIBERO-Goal pairs.
Pooled over all pairs, the warp raises mean cosine similarity only slightly because most sampled pairs are near-adjacent and their unwarped features are already close to ceiling.
The gap grows monotonically with angular separation and is several times larger in the most separated bucket than in the pooled result.

\paragraph{Canonicalized features still encode the source viewpoint.}
Anchoring is not invariance. An MLP probe recovers source-camera rotation from canonicalized features on both LIBERO-Goal and MetaWorld. A linear probe finds that residual viewpoint information is less linearly accessible on MetaWorld than on LIBERO-Goal. The warp's objective is agreement between views, not removal of information. \name remains successful across LIBERO-Goal cameras (Table~\ref{tab:libero_percam_merged}), though this does not establish that residual viewpoint has no effect on control. ReViWo makes the converse point. Its encoder exposes little azimuth linearly (Figure~\ref{fig:azimuth_pred}), yet it is still the strongest baseline overall and trails \name on MetaWorld OOD success (Table~\ref{tab:vision_decomp}), so discarding viewpoint does not by itself buy robustness to it.

\paragraph{Canonicalization preserves the state information a policy needs.}
\begin{wraptable}[18]{l}{0.63\linewidth}
  \centering
  \captionof{table}{
    Task-relevant information retained through the canonical warp on LIBERO-Goal.
    \textbf{Retained}: variance-weighted ratio of post-warp to pre-warp probe $R^2$.
    Chance is $\approx 0$ for every target.
  }
  \label{tab:state_retention}
  \small
  \begin{tabular}{l ccc}
    \toprule
    \textbf{Target} & \textbf{Raw $R^2$} & \textbf{Warped $R^2$} & \textbf{Retained} \\
    \midrule
    End-effector position       & $0.985$ & $0.980$ & $99.5\%$ \\
    End-effector orientation    & $0.936$ & $0.932$ & $99.5\%$ \\
    Gripper aperture            & $0.573$ & $0.557$ & $97.1\%$ \\
    Object state                & $0.435$ & $0.334$ & $93.1\%$ \\
    Object position rel.\ to end-effector & $0.952$ & $0.943$ & $99.2\%$ \\
    Distance to nearest object  & $0.939$ & $0.924$ & $98.3\%$ \\
    \bottomrule
  \end{tabular}
\end{wraptable}

\name freezes the encoder and trains the policy separately, so the encoder never sees the task.
We test whether canonicalization discards content needed for control by probing six state targets from the frozen LIBERO-Goal features, before and after the warp (Table~\ref{tab:state_retention}): end-effector position and orientation, gripper aperture, object state, each object's position relative to the end-effector, and distance to the nearest object.
The last two are contact geometry, which decides whether a grasp is possible at all, and we probe relative position as its own target because accurate absolute positions can hide relative error.

Retention stays far above chance for every target, with contact geometry among the best preserved (Table~\ref{tab:state_retention}). For object state, the plain ratio of the two $R^2$ columns understates variance-weighted retention because it weights near-constant dimensions as heavily as informative ones.
Freezing the encoder is also standard for this class of method, including DynaMo, so the two-stage design is not a concession specific to \name.

\paragraph{What the canonicalized feature looks like.}
To see what the canonical warp does, we train a small decoder on each frozen encoder's policy-facing feature and compare viewpoints using $\Delta\mathrm{SSIM}$: the similarity of a reconstruction to the canonical-view ground truth minus its similarity to the source-camera ground truth, so a positive value means the representation decodes to the canonical view rather than to the camera it came from (Figure~\ref{fig:decoder}). Each method decodes its own policy-facing representation, so reconstruction quality is not comparable across methods. We compare only which viewpoint each reconstruction resembles. \name's reconstructions resemble the canonical view from both input cameras, while the baselines track the source camera.

\begin{figure}[h!]
  \centering
  \includegraphics[width=\linewidth]{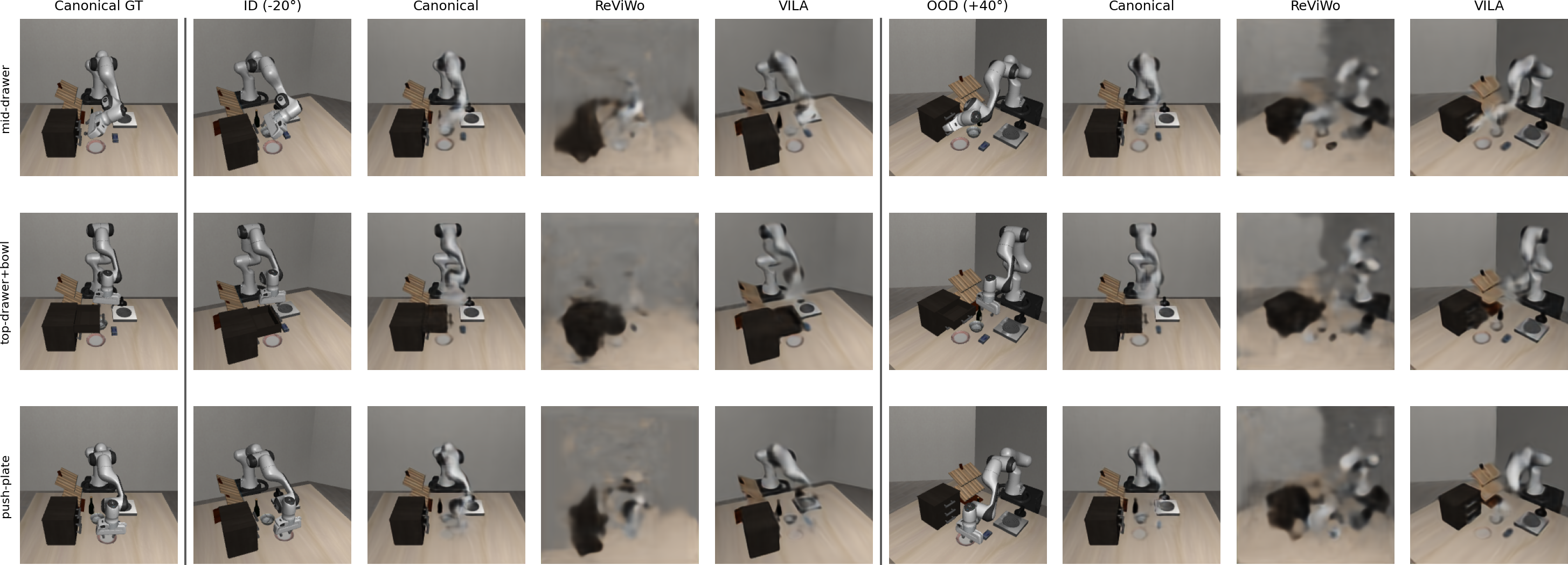}
  \caption{
    LIBERO-Goal decoder probe for near-pool ($-20^\circ$) and OOD ($+40^\circ$) input cameras, one task per row. The canonical view is in the leftmost column.
  }
  \label{fig:libero_decoder}
\end{figure}

\begin{figure}[h!]
  \centering
  \includegraphics[width=\linewidth]{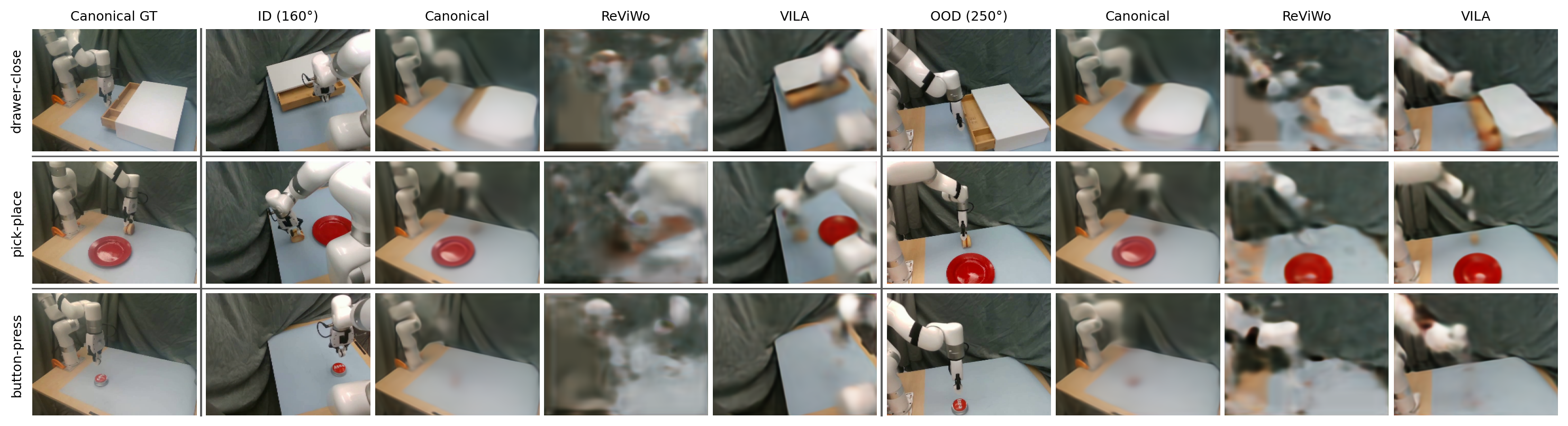}
  \caption{
    Real-robot replication of the decoder probe on xArm, ID ($160^\circ$) and OOD ($250^\circ$) input cameras, one task per row. The canonical view is in the leftmost column.
  }
  \label{fig:decoder_xarm}
\end{figure}

On MetaWorld, averaged over four tasks, \name is the only method with positive $\Delta\mathrm{SSIM}$ for both in-distribution and out-of-distribution cameras ($+0.350$ and $+0.295$), compared with ReViWo ($-0.057$ and $-0.077$) and VILA ($-0.322$ and $-0.271$).
\name's reconstructions from the two camera sets also resemble each other more than their source frames. Its $\Delta\mathrm{SSIM}$ changes negligibly with $L_1$, $L_2$ or perceptual reconstruction loss.

On LIBERO-Goal, averaged over three tasks, \name is again positive for both near-pool and far out-of-distribution cameras ($+0.260$ and $+0.313$). ReViWo is positive near-pool but negative far out-of-distribution ($+0.010$ and $-0.136$), while VILA is negative for both ($-0.229$ and $-0.267$). The reconstructions show the same pattern (Figure~\ref{fig:libero_decoder}).

On the real xArm, averaged over three tasks, \name alone is positive for both in-distribution and out-of-distribution cameras, while ReViWo and VILA are negative for both (Figure~\ref{fig:decoder_xarm}).

We claim from this figure only which viewpoint a representation decodes to, and nothing about reconstruction fidelity or object-level content.
\name is trained entirely in the latent feature domain. Its self-supervised objective predicts camera rotation from frozen features and never optimizes pixel reconstruction, whereas ReViWo's pretraining carries an explicit decoder reconstruction loss. \name's representation was therefore never trained to preserve task-specific appearance detail, and the post-hoc decoder can only surface what the frozen feature already encodes.

\paragraph{Rotation-prediction accuracy.}
Rotation error is small at in-distribution cameras on both benchmarks. On LIBERO-Goal, error grows smoothly with distance from the pretraining pool, with no abrupt failure at any tested angle. On MetaWorld, most OOD cameras show moderate degradation. The $170^\circ$ camera is a reproducible exception, with near-maximal geodesic error. An independently trained checkpoint shows the same pattern.
Control success does not track these diagnostics. At the $170^\circ$ MetaWorld camera, \name's average success across the four tasks stays near the blind OOD reference (Table~\ref{tab:cam_results_tasks_merged}, Appendix~\ref{app:mw_per_camera}) despite this near-maximal error. At the $8^\circ$ camera, the warp's feature-alignment probe fails (Appendix~\ref{app:encoder_quality}), while success (Table~\ref{tab:cam_results_tasks_merged}) still sits at the ID mean. View-independent conditioning, with no rotation signal at all, still recovers a partial and highly variable share of the warp's MetaWorld benefit (Table~\ref{tab:rotation_input_ladder}, Appendix~\ref{app:rotation_input_ladder}). Control success, then, is not a reliable stand-in for either rotation-estimation accuracy or alignment quality.

On LIBERO-Goal, substituting the identity rotation at rollout time, without retraining the policy, causes a clear drop in success, concentrated at the largest azimuth offsets (Appendix~\ref{app:libero_warp_intervention}). Rotation accuracy matters more here. The matched retrained ladder (Table~\ref{tab:libero_rotation_ladder}) shows that view-independent variants recover little of the warp's benefit even after retraining.

\section{Ablation Studies}
\label{app:camera_ablations}

This appendix extends the self-supervised objective ablation of Section~\ref{sec:ablations} (Table~\ref{tab:ablation_components}) along six further axes: a budget-matched view-invariant objective, the causal role of the warp's rotation input with the encoder held fixed, the rotation representation used during encoder pretraining, the choice of canonical camera, the number and placement of pretraining cameras, and the encoder's feature interface. Unless noted otherwise, all variants use the same 6~ID~+~4~OOD MetaWorld camera protocol as Table~\ref{tab:mw_main} and the DiTFlow policy, and single-seed cells are noted explicitly.

\subsection{A Budget-Matched View-Invariant Objective}
\label{app:matched_invariance}

The baselines in Section~\ref{sec:baselines} differ from \name in architecture, pretraining data and capacity as well as in objective, so they cannot isolate the contribution of equivariant canonicalization on their own.
We therefore train a direct-invariance control that differs from \name in the objective alone: the same ResNet-18 encoder, the same multi-view pretraining pool, the same feature dimensionality, and the same downstream policy, training recipe and compute budget, but with the rotation-conditioned warp replaced by a view-agnostic one, so that the encoder is pushed to make different views of a state predictable from each other without any viewpoint information (Table~\ref{tab:matched_invariance}). Evaluation uses the same 10-camera protocol as Table~\ref{tab:mw_main}, 300 trials per task. The control has one encoder and one policy per task.
Concretely, the angle and canonical losses are removed and the view forward module receives a constant zero token $c$ in place of the rotation latent, predicting each view's features from the other:
\begin{equation}
  \mathcal{L}_\mathrm{direct}
  =
  \frac{1}{2N}
  \sum_{i=1}^{N}
  \Bigl[
    \mathcal{L}_\mathrm{feat}\!\left(h_{\psi}(\mathbf{z}_{v_1,i}, c),\, \mathbf{z}_{v_2,i}\right)
    +
    \mathcal{L}_\mathrm{feat}\!\left(h_{\psi}(\mathbf{z}_{v_2,i}, c),\, \mathbf{z}_{v_1,i}\right)
  \Bigr],
  \label{eq:l_direct}
\end{equation}
with stop-gradient on the targets as in Eq.~\ref{eq:l_feat}. The objective adds VICReg variance and covariance terms on encoder features using \name's coefficients (Table~\ref{tab:mw_enc_loss}).

\begin{table}[h!]
  \begin{minipage}[t]{0.47\linewidth}
    \centering
    \captionof{table}{
      Budget-matched view-invariant control on MetaWorld.
    }
    \label{tab:matched_invariance}
    \small
    \begin{tabular}{l ccc}
      \toprule
      \textbf{Pretraining objective} & \textbf{ID} & \textbf{OOD} & \textbf{Mean} \\
      \midrule
      Direct invariance & $0.30$ & $0.31$ & $0.30$ \\
      \rowblue\textbf{\name} & $\mathbf{0.62}$ & $\mathbf{0.64}$ & $\mathbf{0.63}$ \\
      \bottomrule
    \end{tabular}
  \end{minipage}
  \hfill
  \begin{minipage}[t]{0.47\linewidth}
    \centering
    \captionof{table}{Objective ablations with no effect on MetaWorld success, same protocol as Table~\ref{tab:ablation_components}.}
    \label{tab:null_objective_terms}
    \small
    \begin{tabular}{l cc}
      \toprule
      \textbf{Variant} & \textbf{ID} & \textbf{OOD} \\
      \midrule
      \rowblue\name\ (reference) & $0.62$ & $0.64$ \\
      \midrule
      cross-view target stop-gradient off & $0.63$ & $0.63$ \\
      VICReg off                          & $0.60$ & $0.62$ \\
      \bottomrule
    \end{tabular}
  \end{minipage}
\end{table}

The control, a single-seed run against \name's 3-seed reference with only the pretraining objective differing, reaches roughly half \name's success in both conditions (Table~\ref{tab:matched_invariance}).

The result is only meaningful if the control is a working model rather than a failed training run, so we check its representation directly.
Camera rotation is highly decodable at the raw encoder stage for both methods and remains decodable from the control's trained output.
The matched objective thus never achieved the invariance it optimizes for, even though it trained successfully by every other measure.
We therefore read this as evidence that the matched objective is not a viable route to viewpoint robustness at this budget, not as evidence that invariant representations must fail in general.

\subsection{Null Objective Terms on MetaWorld}
\label{app:null_objective_terms}

We report these single-seed objective ablations here rather than in Table~\ref{tab:ablation_components} because MetaWorld success retains a substantial proprioceptive component (Appendix~\ref{app:vision_contribution}), so no change in success need not mean no effect on the representation (Table~\ref{tab:null_objective_terms}).

\noindent\textbf{Neither term moves MetaWorld success.}
Disabling the cross-view stop-gradient leaves success unchanged, and disabling VICReg alone costs a small amount (Table~\ref{tab:null_objective_terms}). On LIBERO-Goal, by contrast, applying VICReg's variance term to the encoder and canonical features is actively harmful, so the variance term is restricted to the rotation latents there, while the covariance term still regularizes the encoder (Appendix~\ref{app:benchmark_adaptive}).

\subsection{Rotation-Input Ablation}
\label{app:rotation_input_ladder}

\begin{wraptable}{l}{0.68\linewidth}
  \centering
  \captionof{table}{
    Rotation-input ablation on MetaWorld. Success is mean$\pm$std.
  }
  \label{tab:rotation_input_ladder}
  \small
  \setlength{\tabcolsep}{6pt}
  \begin{tabular}{l ccc c}
    \toprule
    \textbf{Rotation input} & \textbf{ID} & \textbf{OOD} & \textbf{Mean} & \textbf{$\Delta$ vs.\ \name} \\
    \midrule
    \name\ (predicted)  & $0.62{\pm}0.03$ & $0.64{\pm}0.04$ & $0.63{\pm}0.04$ & ref. \\
    No warp             & $0.43{\pm}0.05$ & $0.46{\pm}0.02$ & $0.44{\pm}0.03$ & $-0.18{\pm}0.02$ \\
    Identity            & $0.44{\pm}0.05$ & $0.49{\pm}0.02$ & $0.46{\pm}0.04$ & $-0.16{\pm}0.03$ \\
    Random              & $0.52{\pm}0.06$ & $0.53{\pm}0.06$ & $0.53{\pm}0.06$ & $-0.10{\pm}0.04$ \\
    Ground truth        & $\mathbf{0.67{\pm}0.05}$ & $\mathbf{0.66{\pm}0.05}$ & $\mathbf{0.67{\pm}0.05}$ & $+0.04{\pm}0.04$ \\
    \bottomrule
  \end{tabular}
\end{wraptable}

Using three matched seeds, we isolate the causal role of the rotation fed to the canonical warp while holding a single SO(3)-pretrained \name encoder fixed. This encoder's own predicted-rotation performance reproduces the headline MetaWorld success rates (Table~\ref{tab:mw_main}) within seed noise, so it is a faithful proxy for the full method.
The encoder, view predictor, and view forward module stay frozen at their pretrained \name weights for every row. We change only the rotation passed into the warp, at behavior-cloning training and rollout, and retrain the policy on it, so differences in Table~\ref{tab:rotation_input_ladder} are attributable to the warp's conditioning signal alone.

\noindent\textbf{Canonicalization is necessary.}
Removing the warp entirely and passing raw, un-warped features to the policy reduces overall success relative to the predicted-rotation warp (Table~\ref{tab:rotation_input_ladder}), indicating that the warp contributes to overall success beyond visual features alone.

\noindent\textbf{View-independent conditioning partially recovers the warp's benefit.}
Identity conditioning and a fixed random rotation held across all views recover different, nonuniform shares of the no-warp cost (Table~\ref{tab:rotation_input_ladder}). Their separation is comparable to the roughly $0.05$ run-to-run scale estimated below, so these data support only a range of about one tenth to one half for the view-independent share.

\noindent\textbf{Ground-truth row calibrates the run-to-run floor.}
Supplying the true camera-to-canonical rotation outperforms the predicted rotation by a small margin, both ID and OOD (Table~\ref{tab:rotation_input_ladder}). At the ID cameras, the predictions are near-exact (Appendix~\ref{app:encoder_quality}), so the ID gap provides a practical estimate of run-to-run variation in policy training, roughly a $0.05$ absolute noise floor. At the OOD cameras, where prediction errors range from $7.9^\circ$ to $174.0^\circ$, the exact rotation adds only the smaller OOD margin. We treat differences of about $0.05$ or less elsewhere in this appendix as unresolved at this noise scale.

\newpage
\subsection{LIBERO-Goal Rotation-Input Ablations}
\label{app:libero_warp_intervention}

\begin{wraptable}{l}{0.45\linewidth}
  \centering
  \captionof{table}{Retrained rotation-input ladder on LIBERO-Goal, mean$\pm$std across the five cameras in each split.}
  \label{tab:libero_rotation_ladder}
  \small
  \setlength{\tabcolsep}{6pt}
  \begin{tabular}{l cc}
    \toprule
    \textbf{Variant} & \textbf{ID} & \textbf{OOD} \\
    \midrule
    \rowblue\textbf{\name} & $\mathbf{0.87{\pm}0.08}$ & $\mathbf{0.78{\pm}0.07}$ \\
    No warp & $0.61{\pm}0.05$ & $0.57{\pm}0.06$ \\
    Identity conditioning & $0.65{\pm}0.04$ & $0.62{\pm}0.05$ \\
    Fixed random rotation & $0.62{\pm}0.06$ & $0.58{\pm}0.05$ \\
    \bottomrule
  \end{tabular}
\end{wraptable}

On vision-only LIBERO-Goal, view-dependent conditioning improves success over no warp, while the view-independent variants stay closer to no warp, with identity conditioning recovering noticeably more of the gap than a fixed random rotation (Table~\ref{tab:libero_rotation_ladder}).

On MetaWorld, Appendix~\ref{app:rotation_input_ladder} isolates the warp by retraining the behavior-cloning policy under each substituted rotation. Table~\ref{tab:libero_rotation_ladder} repeats that design on LIBERO-Goal. We also measure deployment-time dependence on canonicalization by replacing the predicted warp rotation with the identity at rollout for \name's LIBERO-Goal policy from Table~\ref{tab:libero_main}. The behavior-cloning policy, trained with the predicted warp, is left unchanged, so unlike in the retrained ladder it cannot adapt to the substituted rotation. The predicted-rotation row of Table~\ref{tab:libero_rotation_ladder} uses \name's policy from Table~\ref{tab:libero_main}. The other rows retrain VQ-BeT with the substituted rotation while holding the encoder fixed, using three seeds and ten trials per camera per seed on the same ten cameras as Table~\ref{tab:libero_main}.

\begin{wraptable}{l}{0.60\linewidth}
  \centering
  \captionof{table}{
    Deployment-time warp intervention on LIBERO-Goal: success rate by camera and overall mean.
  }
  \label{tab:libero_warp_intervention}
  \footnotesize
  \setlength{\tabcolsep}{3pt}
  \begin{tabular}{l cccccccccc c}
    \toprule
    \textbf{Warp rot.} & $-20$ & $-15$ & $-10$ & $-6$ & $0$ & $4$ & $10$ & $15$ & $20$ & $25$ & \textbf{Mean} \\
    \midrule
    Predicted & $0.80$ & $0.80$ & $0.90$ & $0.93$ & $0.73$ & $0.80$ & $0.93$ & $0.90$ & $0.73$ & $0.57$ & $0.81$ \\
    Identity  & $0.47$ & $0.67$ & $0.80$ & $0.87$ & $0.93$ & $0.83$ & $0.77$ & $0.70$ & $0.37$ & $0.30$ & $0.67$ \\
    \bottomrule
  \end{tabular}
\end{wraptable}

Across the ten evaluation cameras, with 30 trials each, the predicted-rotation condition's overall mean (Table~\ref{tab:libero_warp_intervention}) is within the trial-sampling noise of 30 rollouts per camera of \name's ten-camera mean in Table~\ref{tab:libero_percam_merged}.
Replacing the predicted rotation with the identity costs $17\%$ overall.
At the canonical view, where identity is the correct warp, it scores higher than the predicted-rotation condition in this finite 30-trial sample (Table~\ref{tab:libero_warp_intervention}'s $0^\circ$ column). Away from the canonical view the identity intervention degrades sharply, especially at the largest azimuth offsets ($20^\circ$ and $25^\circ$ columns).
The deployed policy's dependence on the predicted warp is therefore concentrated at off-canonical views, especially the largest azimuth offsets.

\subsection{The Warp Canonicalizes a Single View Accurately but Does Not Compose}
\label{app:composition}

We freeze the $SO(3)$ \name encoder and its view forward module $h_\psi$ and, using the ground-truth relative rotations among the $20$ pretraining-pool cameras, measure over roughly $400$ (state, camera-triple) samples how faithfully a single warp maps one view onto another and whether two warps compose into one, as a true group action would.

\noindent\textbf{Single warp is an accurate geometric canonicalization.} Conditioned on the relative rotation, $h_\psi$ maps one view's features closely to another view's encoder features, far above the no-warp floor. A direct warp to a third view is equally accurate.

\noindent\textbf{Two warps do not compose.} Chaining two warps reaches the third view far less accurately than a direct warp, with similarity falling close to the no-warp floor. The chained result's agreement with the direct warp is indistinguishable from an unrelated-rotation control. Thus $h_\psi$ is not a strict $SO(3)$ group action. It is a learned operator trained only on single-hop encoder-feature inputs. Feeding it its own output degrades alignment in this test. This may reflect compounding latent-space errors, with no reconstruction anchor to correct them.

\noindent\textbf{Scope of the $SO(3)$ claim.} \name models viewpoint change as an $SO(3)$ rotation and its warp accurately canonicalizes any single view under that rotation, which is the only warp the method applies at inference. We therefore claim the $SO(3)$ parameterization and single-view canonicalization, not the stronger property of a rotation group acting compositionally on the latent. A reconstruction-anchored objective is a plausible route to closing the compositional gap and is left to future work.

\subsection{Rotation Representation}
\label{app:rotation_repr}

Appendix~\ref{app:rotation_input_ladder} varies the rotation supplied to the warp while holding a fixed, SO(3)-pretrained encoder. Here we instead vary the rotation representation the encoder is pretrained to predict: SO(2) (azimuth only) and an SO(3) 7D variant that adds an explicit scale term to the 6D representation used throughout the paper. Table~\ref{tab:rotation_repr} reports single-seed results under the same evaluation protocol as Table~\ref{tab:mw_main}, with \name's own 3-seed result shown in bold for reference.

\begin{table}[h!]
  \begin{minipage}[t]{0.47\linewidth}
    \centering
    \captionof{table}{
      Rotation representation used during encoder pretraining, on MetaWorld (DiTFlow policy). \name's default is the 6D representation.
    }
    \label{tab:rotation_repr}
    \small
    \begin{tabular}{l ccc}
      \toprule
      \textbf{Representation} & \textbf{ID} & \textbf{OOD} & \textbf{Mean} \\
      \midrule
      \textbf{\name\ (SO(3), 6D)} & $\mathbf{0.62}$ & $\mathbf{0.64}$ & $\mathbf{0.63}$ \\
      \midrule
      SO(2) (azimuth only)  & $0.62$ & $0.55$ & $0.59$ \\
      SO(3), 7D             & $0.62$ & $0.61$ & $0.62$ \\
      \bottomrule
    \end{tabular}
  \end{minipage}
  \hfill
  \begin{minipage}[t]{0.47\linewidth}
    \centering
    \captionof{table}{
      Canonical-frame choice on MetaWorld (DiTFlow policy). \name's default is the $136^\circ$ frame.
    }
    \label{tab:frame_choice}
    \small
    \begin{tabular}{l ccc}
      \toprule
      \textbf{Canonical view} & \textbf{ID} & \textbf{OOD} & \textbf{Mean} \\
      \midrule
      \textbf{\name\ ($136^\circ$)}             & $\mathbf{0.62}$ & $\mathbf{0.64}$ & $\mathbf{0.63}$ \\
      \midrule
      $324^\circ$                               & $0.62$ & $0.62$ & $0.62$ \\
      $219^\circ$                               & $0.61$ & $0.55$ & $0.59$ \\
      $35^\circ$ (steep, $-51^\circ$ elevation) & $0.54$ & $0.52$ & $0.53$ \\
      \bottomrule
    \end{tabular}
  \end{minipage}
\end{table}

\noindent\textbf{SO(2) shows a larger ID-to-OOD gap here.}
The single-seed SO(2) variant matches \name's 3-seed ID result and declines OOD. The 7D representation performs comparably overall (Table~\ref{tab:rotation_repr}). The comparison does not identify the cause of the SO(2) deficit. An elevation shift does not explain it. OOD elevation lies within the ID range, where SO(2) matches \name, and OOD cameras vary only in azimuth (Table~\ref{tab:cam_results_tasks_merged}). Both comparisons are directional because the variants use one seed and the reference uses three.

\noindent\textbf{7D scale offers no advantage across camera distances.}
The standard evaluation holds camera distance nearly fixed, so the 7D representation's extra scale degree of freedom is rarely exercised. To probe it directly, we re-evaluate the fixed 6D and 7D policies at distances varying within the pretraining range and beyond it, changing only the evaluation distance. Varying distance changes overall success only slightly for either representation, and the 7D warp reduces this change no more than 6D does. At extrapolated distances, the two remain within single-seed noise of each other. These runs are evaluation-only and single-seed, so we read the within-representation change across distances rather than absolute success levels. Evaluation configurations are released in \texttt{metaworld\_bench/eval\_configs\_ablation/}.

\subsection{Canonical-Frame Choice}
\label{app:frame_choice}

The canonical frame is a per-dataset target view against which the view predictor is trained. Any pretraining-pool camera can serve as that target. Table~\ref{tab:frame_choice} (shown above alongside Table~\ref{tab:rotation_repr}) varies the MetaWorld choice among three alternative azimuths (single seed each), holding everything else fixed. The LIBERO-Goal and xArm targets are $0^\circ$ and $300^\circ$, respectively. MetaWorld's is identified in Table~\ref{tab:metaworld_cameras}.

\noindent\textbf{Steep canonical view performs worst here.}
The moderate-elevation alternatives perform closer to the default than the steep view (Table~\ref{tab:frame_choice}). One possible explanation is that a target near the edge of the pretraining elevation range is harder to reconstruct. Choosing a view nearer the center of that range may therefore be a useful default, but these alternatives are single-seed and do not isolate azimuth from elevation.

\paragraph{Components of out-of-distribution robustness.}
The representation and canonical-frame comparisons associate OOD performance with the SO(3) representation and frame choice, but are single-seed and directional (Tables~\ref{tab:rotation_repr} and~\ref{tab:frame_choice}). Removing the canonical branch also produces a small ID-to-OOD difference (Table~\ref{tab:ablation_components}), below the run-to-run noise scale discussed in Appendix~\ref{app:rotation_input_ladder}, so we do not interpret it. 

\subsection{Approaches to Viewpoint Robustness}
\label{app:family_comparison}

\begin{table}[h!]
  \centering
  \caption{
    Approaches to camera-viewpoint robustness, by what each one requires and what that buys.
  }
  \label{tab:family_comparison}
  \small
  \setlength{\tabcolsep}{4pt}
  \begin{tabular}{@{}>{\raggedright\arraybackslash}p{0.23\linewidth} >{\raggedright\arraybackslash}p{0.20\linewidth} >{\raggedright\arraybackslash}p{0.25\linewidth} >{\raggedright\arraybackslash}p{0.25\linewidth}@{}}
    \toprule
    \textbf{Family} & \textbf{Requires} & \textbf{Strength} & \textbf{Limitation} \\
    \midrule
    Novel-view synthesis~\citep{tian2024view,chen2024roviaug,ding2025imagination}
      & Rendering or generative pipeline
      & Broad viewpoint coverage
      & Cost and fidelity of the pipeline \\
    \addlinespace
    Equivariant architectures~\citep{wang2024equidiff,tie2025etseed,hu2025isp,zhang2025canonicalpolicy}
      & 3D point clouds, or symmetry hard-coded into the network (steerable convolutions, spherical projections)
      & Exact geometric symmetry
      & Constrains the policy architecture \\
    \addlinespace
    View-invariant pretraining~\citep{pang2025reviwo,jeong2026vila,seo2023multiview}
      & Multi-view RGB only, no camera parameters
      & Cheapest data, task-centric features
      & No shared frame: viewpoint is discarded or left unmodeled in the features \\
    \addlinespace
    \rowblue \name (ours)
      & Multi-view RGB and the camera angle
      & Latent equivariance from RGB, policy unchanged, calibration-free at test time
      & Rotation only. Translation and intrinsics are absorbed, not canonicalized \\
    \bottomrule
  \end{tabular}
\end{table}

We do not run experimental comparisons against the novel-view-synthesis or equivariant-architecture families in Table~\ref{tab:family_comparison}. They assume a rendering pipeline, or 3D point-cloud input and an architecture-level symmetry constraint, so they are not drop-in alternatives to a feature-space, RGB-only pretraining method, and a head-to-head run would compare assumptions instead of isolating the contribution evaluated here.

\subsection{Camera Placement and Count}
We ablate the number and placement of cameras used for encoder pretraining on the MetaWorld benchmark. All variants use 3 policy seeds per task and are evaluated under a mixed-view protocol with 30 trials per camera (3 seeds $\times$ 10 trials at each of the 10 rollout cameras from the evaluation pool, 6~ID + 4~OOD), and all use the canonical-warp inference pipeline with evaluation warped to the canonical view. Camera indices refer to the 20-camera pretraining pool defined in Table~\ref{tab:metaworld_cameras}. For readability we label each variant by the azimuth angles of its cameras.

\label{app:camera_count}

\begin{figure}[h!]
  \centering
  \includegraphics[width=\linewidth]{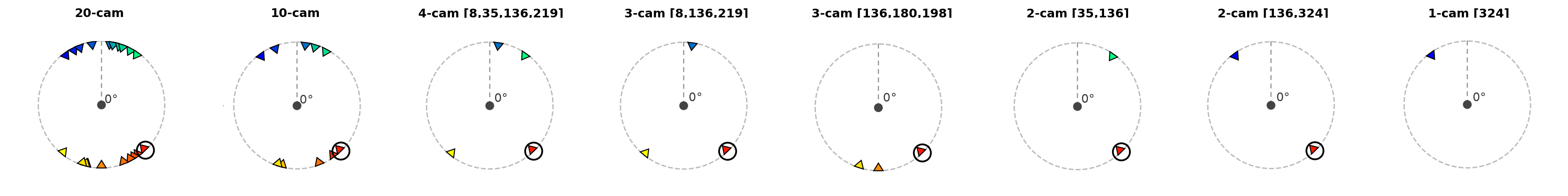}
  \caption{
    Camera placements for the count and placement ablations.
    Each panel shows the selected cameras (inward-pointing triangles, canonical camera circled) on the viewing circle around the robot (center, gray dot), titled by their azimuth angles. Dense configurations are labelled by camera count. The dashed radial line marks $0^\circ$ azimuth.
  }
  \label{fig:cam_ablation}
\end{figure}

Figure~\ref{fig:cam_ablation} visualizes the camera placements for each variant, and Table~\ref{tab:cam_count} reports per-task success rates (DiTFlow policy, 3 seeds, mixed-view evaluation with 30 trials per camera, variants labelled by the azimuth angles of the pretraining cameras). The 20-camera row uses training runs separate from Table~\ref{tab:mw_main}, so its per-task values differ within seed noise from the values pooled over that table's six ID and four OOD cameras.

\begin{wraptable}{r}{0.59\linewidth}
  \centering
  \captionof{table}{
    Camera count and placement ablation on MetaWorld.
  }
  \label{tab:cam_count}
  \footnotesize
  \setlength{\tabcolsep}{3pt}
  \begin{tabular}{l cccc c}
    \toprule
    \textbf{Variant} & \textbf{Assembly} & \textbf{Door} & \textbf{Drawer} & \textbf{Window} & \textbf{Mean} \\
    \midrule
    20-cam (full pool)           & $0.38{\pm}0.05$ & $0.62{\pm}0.07$ & $0.89{\pm}0.05$ & $0.53{\pm}0.04$ & $0.579$ \\
    10-cam (even)                & $0.36{\pm}0.07$ & $0.52{\pm}0.08$ & $0.85{\pm}0.06$ & $0.43{\pm}0.08$ & $0.537$ \\
    4-cam [8,35,136,219]         & $0.28{\pm}0.09$ & $0.53{\pm}0.08$ & $0.95{\pm}0.05$ & $0.31{\pm}0.09$ & $0.517$ \\
    3-cam [8,136,219]            & $0.21{\pm}0.09$ & $0.44{\pm}0.08$ & $0.90{\pm}0.05$ & $0.37{\pm}0.05$ & $0.465$ \\
    3-cam [136,180,198]          & $0.07{\pm}0.04$ & $0.40{\pm}0.07$ & $0.81{\pm}0.06$ & $0.29{\pm}0.06$ & $0.404$ \\
    2-cam adj [35,136]           & $0.06{\pm}0.04$ & $0.54{\pm}0.05$ & $0.92{\pm}0.03$ & $0.26{\pm}0.06$ & $0.467$ \\
    2-cam opp [136,324]          & $0.16{\pm}0.09$ & $0.61{\pm}0.07$ & $0.94{\pm}0.03$ & $0.34{\pm}0.07$ & $0.517$ \\
    1-cam [324]                  & $0.07{\pm}0.04$ & $0.22{\pm}0.06$ & $0.89{\pm}0.06$ & $0.34{\pm}0.05$ & $0.412$ \\
    \bottomrule
  \end{tabular}
\end{wraptable}

\newpage
\noindent\textbf{Placement matters more than count.}
A well-separated pair retains most of the full pool's mean success (Table~\ref{tab:cam_count}), with the remaining gap concentrated on assembly and window-open, matches the four-camera configuration, and outperforms the tested adjacent pair and clustered three-camera configuration, a pattern that may reflect the broader rotation-space coverage of diverse, widely-separated viewpoints (Figure~\ref{fig:cam_ablation}, Table~\ref{tab:cam_count}).

A single camera is insufficient in this sweep because at least one non-trivial camera pair is required to train the view transformation that the canonical warp relies on. A cluster of cameras without angular diversity offers no advantage over a single one.

Sensitivity also varies by task. Door-open and assembly vary most across configurations, while drawer-close remains comparatively high.

\subsection{Why Camera Count Has Limited Effect}
\label{app:camera_count_analysis}

Two considerations may explain the limited effect of camera count on success.

\noindent\textbf{Canonical warp equalizes encoder diversity at inference.}
The policy never consumes raw encoder features. At inference it always applies the canonical warp, mapping features from any camera to their canonical-view equivalent before the policy acts. The canonical consistency loss trains exactly this mapping, and a single non-trivial camera pair already supplies the signal needed to learn it. Additional cameras yield diminishing returns. The 1-camera collapse is the converse of this. With only the angle loss active, the view forward module receives no useful gradient, the canonical warp breaks at inference, and success rate drops sharply.

\noindent\textbf{SO(3) inductive bias may support OOD interpolation.}
The 6D continuous rotation representation~\citep{zhou2019continuity}, combined with the geodesic angle loss, encodes the continuous structure of SO(3) into the network. The rotation projector maps rotations continuously into the latent space, and the view forward module, conditioned on this latent, inherits the same smoothness. We therefore expect OOD camera viewpoints to be handled by interpolation on the rotation manifold rather than by lookup, which would let two well-placed training cameras cover the evaluation azimuths. We have not tested a discrete rotation code against this.

\subsection{Encoder Feature Interface}
\label{app:arch_interface}

With the encoder pretraining objective fixed, Table~\ref{tab:arch_interface} compares spatial and pooled policy interfaces. Each alternative uses one seed. The reference uses three.

\begin{table}[h!]
  \begin{minipage}[t]{0.44\linewidth}
    \centering
    \captionof{table}{
      Encoder feature interfaces on MetaWorld.
    }
    \label{tab:arch_interface}
    \footnotesize
    \setlength{\tabcolsep}{3pt}
    \begin{tabular}{l ccc}
      \toprule
      \textbf{Interface} & \textbf{ID} & \textbf{OOD} & \textbf{Mean} \\
      \midrule
      \textbf{\name\ (layer-4, $7{\times}7$ spatial)} & $\mathbf{0.62}$ & $\mathbf{0.64}$ & $\mathbf{0.63}$ \\
      \midrule
      Layer-3, $14{\times}14$            & $0.53$ & $0.55$ & $0.54$ \\
      Layer-3+4 fusion, $14{\times}14$   & $0.59$ & $0.56$ & $0.58$ \\
      Layer-4, pooled ($7{\times}7$ collapsed) & $0.60$ & $0.61$ & $0.60$ \\
      \bottomrule
    \end{tabular}
  \end{minipage}
  \hfill
  \begin{minipage}[t]{0.52\linewidth}
    \centering
    \captionof{table}{
      Vision contribution on MetaWorld.
    }
    \label{tab:vision_decomp}
    \small
    \begin{tabular}{l cc}
      \toprule
      \textbf{Policy input} & \textbf{ID} & \textbf{OOD} \\
      \midrule
      Proprioception only (blind reference)     & $0.56$ & $0.57$ \\
      $+$ DynaMo features                        & $0.18$ & $0.18$ \\
      $+$ ReViWo features                        & $0.54$ & $0.35$ \\
      $+$ VILA features                          & $0.23$ & $0.09$ \\
      $+$ \name features (no warp)               & $0.43$ & $0.46$ \\
      \rowblue\textbf{$+$ \name features}        & $\mathbf{0.62}$ & $\mathbf{0.64}$ \\
      \bottomrule
    \end{tabular}
  \end{minipage}
\end{table}

\noindent\textbf{Spatial interface is a reasonable default.}
The earlier spatial map costs the most on the hardest task, fusion recovers roughly half that gap, and pooling the final map costs less (Table~\ref{tab:arch_interface}). We retain the spatial layer-4 map for this SO(3) instantiation, whose view predictor and forward module operate on a spatial grid for which a pooled vector is insufficient during pretraining. LIBERO-Goal's SO(2) instantiation does not require this spatial correspondence and uses a pooled vector instead (Appendix~\ref{app:benchmark_adaptive}).

\subsection{Vision Contribution}
\label{app:vision_contribution}

Section~\ref{sec:main_results_mw} notes that \name exceeds a proprioception-only policy on MetaWorld. Table~\ref{tab:vision_decomp} (shown above alongside Table~\ref{tab:arch_interface}) compares each method's frozen features, added to the same proprioceptive DiTFlow policy, against the blind (vision-blanked) reference, and also passes \name's features without the canonical warp. The blind and \name rows are 3-seed means. Baseline rows are the headline three-seed Table~\ref{tab:mw_main} values.

\noindent\textbf{MetaWorld success is largely solvable from proprioception.}
The blind policy is strong, and \name adds a modest improvement (Table~\ref{tab:vision_decomp}). A separate diagnostic blanks proprioception for \name and shows vision alone is weak ($0.18$ aggregate success over four tasks). Vision still matters. Baseline features and \name without its warp fall below the blind reference OOD, while \name with the warp does not (Table~\ref{tab:vision_decomp}). Absolute success is therefore a weak instrument for visual-representation quality here. Appendix~\ref{app:encoder_quality} probes that more directly.

\section{Camera Intrinsics}
\label{app:intrinsics}

\name canonicalizes rotation and assumes shared intrinsics between pretraining and deployment. We test departures from that assumption by varying field of view under a perspective projection model, then evaluating raw frames and frames rectified to the training field of view (Table~\ref{tab:fov}). This matches our third-person conventional-optics setup and excludes fisheye distortion. The sweep adds \textit{button-press} to the four tasks in Table~\ref{tab:mw_main}, with 120 episodes per task per cell.

\begin{table}[h!]
  \centering
  \caption{
    Field-of-view sweep on MetaWorld: pooled five-task success averaged over ID and OOD cameras. \textbf{rect}: resampled to $45^\circ$. \textbf{raw}: unmodified.
  }
  \label{tab:fov}
  \small
  \setlength{\tabcolsep}{4pt}
  \begin{tabular}{l *{5}{cc}}
    \toprule
    & \multicolumn{2}{c}{\includegraphics[width=0.13\linewidth,keepaspectratio]{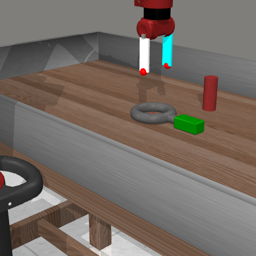}}
    & \multicolumn{2}{c}{\includegraphics[width=0.13\linewidth,keepaspectratio]{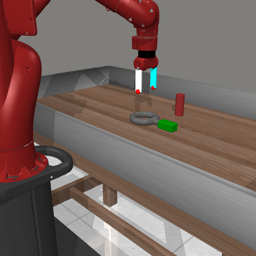}}
    & \multicolumn{2}{c}{\includegraphics[width=0.13\linewidth,keepaspectratio]{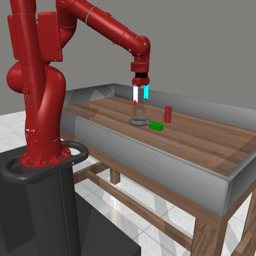}}
    & \multicolumn{2}{c}{\includegraphics[width=0.13\linewidth,keepaspectratio]{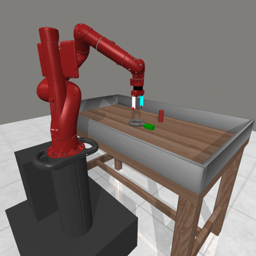}}
    & \multicolumn{2}{c}{\includegraphics[width=0.13\linewidth,keepaspectratio]{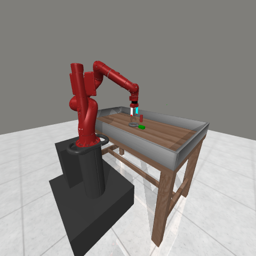}} \\[2pt]
    & \multicolumn{2}{c}{$30^\circ$} & \multicolumn{2}{c}{$45^\circ$} & \multicolumn{2}{c}{$60^\circ$} & \multicolumn{2}{c}{$75^\circ$} & \multicolumn{2}{c}{$100^\circ$} \\
    \textbf{Method} & rect & raw & rect & raw & rect & raw & rect & raw & rect & raw \\
    \midrule
    ReViWo & $0.218$ & $0.306$ & $0.426$ & $0.416$ & $0.410$ & $0.270$ & $0.404$ & $0.138$ & $0.411$ & $0.114$ \\
    VILA   & $0.200$ & $0.065$ & $0.259$ & $0.265$ & $0.249$ & $0.142$ & $0.253$ & $0.081$ & $0.237$ & $0.052$ \\
    \rowblue\textbf{\name} & $\mathbf{0.533}$ & $\mathbf{0.487}$ & $\mathbf{0.546}$ & $\mathbf{0.545}$ & $\mathbf{0.526}$ & $\mathbf{0.553}$ & $\mathbf{0.545}$ & $\mathbf{0.501}$ & $\mathbf{0.542}$ & $\mathbf{0.457}$ \\
    \bottomrule
  \end{tabular}
\end{table}

Averaged over the fields of view wider than training and over both camera sets, rectification benefits the baselines substantially more than \name (Table~\ref{tab:fov}). \name's benefit changes sign across fields of view and is not distinguishable from zero. Without rectification, \name retains most of its native-field-of-view score across these wider fields, while both baselines lose most of theirs. At the training field of view, rectification reproduces the raw scores closely for every method and behaves approximately as an identity operation. Relative to each method's native-field score, the contrast between OOD and ID penalties has no consistent sign. This is a property of the setup rather than an advantage of \name, since the baselines show it too.

\paragraph{What these numbers do not show.}
At the widest ID field of view, \name's unrectified score exceeds the best rectified baseline by less than one standard error, consistent with parity rather than a clear win, but the corresponding OOD difference exceeds that noise scale. The OOD cameras shift azimuth by $8^\circ$ to $34^\circ$ while copying ID elevation, distance, and aim point, so its small penalties are not a measure of viewpoint robustness and should not be compared with Section~\ref{sec:ablations}'s harder split. At narrow fields of view, rectification zero-pads unobserved periphery. Its effect is method-dependent and \name's sign varies across camera sets, so we claim nothing about the narrow side beyond that. These evaluations are single-seed.

\section{Camera Translation}
\label{app:translation}

Section~\ref{sec:ablations} compares success under shifted camera aim points (Tables~\ref{tab:interp_extrap} and~\ref{tab:harder_percam_merged}). \name retains more success under the reported shift than ReViWo, while the other baselines are near floor in both conditions.

\name models viewpoint as a rotation, so physical camera translation falls outside what the warp represents.
For lookat-centered tabletop cameras at roughly meter scale, aim-point shifts of $0.1$ to $0.4$\,m move image content by tens of pixels but leave a residual of only about $1$-$5\%$ of that shift once a global homography is fitted.
A low homography residual shows only that the scene is close to planar, since camera translation induces a homography exactly for a planar scene. It does not show that the image change is rotation-like or that a rotation-conditioned warp can absorb it.
The observed tolerance is therefore empirical and limited to the tested setting.
Close-range or wrist-mounted cameras and scenes with strong relief can produce more parallax and are not covered.

The same scale caveat applies as for the field of view (Appendix~\ref{app:intrinsics}). Both numbers sit below the blind proprioceptive reference (Appendix~\ref{app:vision_contribution}), which no camera perturbation can move, so the contrast is between degrees of interference rather than between absolute robustness levels.
The view forward module has no explicit translation or depth mechanism, and we do not attribute the translation tolerance to any particular component.

We tested explicit translation conditioning with a $9$D encoder trained on a translation-diverse dataset against a matched $6$D control. The single-seed scores were within $1\%$ of each other, and the warp was insensitive to the translation channel even with ground-truth translation. We interpret the $9$D channel as a self-consistent pose parameterization rather than metric camera translation.
We therefore treat explicit $SE(3)$ modeling as outside the regime tested here, and as future work for strong-parallax settings.

These results and the intrinsics sweep (Appendix~\ref{app:intrinsics}) are consistent with \name's design, in which the encoder keeps camera pose available and the warp uses it to place features in a shared frame, instead of trying to make the representation invariant to viewpoint.
They do not diagnose why the baselines fail.
These evaluations use Table~\ref{tab:mw_main}'s three frozen policy seeds per task, with 10 trials per camera per seed.

\section{MetaWorld: Additional Evaluations}
\label{app:mw-evals}

\subsection{Is the Out-of-Distribution Split Easier?}
\label{app:matched_diversity}

The main protocol's ID cameras vary elevation and distance as well as azimuth, while OOD cameras hold elevation and distance fixed. To test whether this difference makes the OOD set easier, we construct a matched-diversity set of six OOD azimuths $\{0^\circ, 45^\circ, 125^\circ, 170^\circ, 235^\circ, 310^\circ\}$ that inherit the ID cameras' exact elevations and distances. Results are pooled over four tasks, with 30 trials per camera (720 episodes per method) and a single seed (one encoder and one policy per task) (Table~\ref{tab:matched_diversity}).

\begin{table}[h!]
  \begin{minipage}[t]{0.42\linewidth}
    \centering
    \captionof{table}{
      Matched-diversity OOD success on MetaWorld.
    }
    \label{tab:matched_diversity}
    \small
    \begin{tabular}{l c}
      \toprule
      \textbf{Method} & \textbf{OOD} \\
      \midrule
      \multicolumn{2}{l}{\small\textit{Pretrained}} \\
      ResNet (ImageNet)                  & $0.133$ \\
      VC-1~\citep{majumdar2023vc1}       & $0.089$ \\
      DINOv2~\citep{oquab2024dinov2}     & $0.190$ \\
      V-JEPA2~\citep{assran2025vjepa2}   & $0.154$ \\
      \midrule
      \multicolumn{2}{l}{\small\textit{In-Domain SSL}} \\
      DynaMo~\citep{cui2024dynamo}       & $0.140$ \\
      \midrule
      \multicolumn{2}{l}{\small\textit{Multi-View / View-Invariant}} \\
      ReViWo~\citep{pang2025reviwo}      & $0.375$ \\
      VILA~\citep{jeong2026vila}         & $0.083$ \\
      \midrule
      \rowblue\textbf{\name} & $\mathbf{0.618}$ \\
      \bottomrule
    \end{tabular}
  \end{minipage}
  \hfill
  \begin{minipage}[t]{0.53\linewidth}
    \centering
    \captionof{table}{Harder-camera success on MetaWorld.}
    \label{tab:interp_extrap}
    \footnotesize
    \begin{tabular}{l cc}
      \toprule
      \textbf{Method} & \textbf{Centered} & \textbf{Shifted} \\
      \midrule
      \multicolumn{3}{l}{\scriptsize\textit{Pretrained}} \\
      ResNet (ImageNet)                  & $0.114$ & $0.097$ \\
      VC-1~\citep{majumdar2023vc1}       & $0.043$ & $0.090$ \\
      DINOv2~\citep{oquab2024dinov2}     & $0.126$ & $0.099$ \\
      V-JEPA2~\citep{assran2025vjepa2}   & $0.151$ & $0.043$ \\
      \midrule
      \multicolumn{3}{l}{\scriptsize\textit{In-Domain SSL}} \\
      DynaMo~\citep{cui2024dynamo}       & $0.100$ & $0.115$ \\
      \midrule
      \multicolumn{3}{l}{\scriptsize\textit{Multi-View / View-Invariant}} \\
      ReViWo~\citep{pang2025reviwo}      & $0.268$ & $0.063$ \\
      VILA~\citep{jeong2026vila}         & $0.074$ & $0.056$ \\
      \midrule
      \rowblue\textbf{\name} & $\mathbf{0.543}$ & $\mathbf{0.507}$ \\
      \bottomrule
    \end{tabular}
  \end{minipage}
\end{table}

\name's single-seed matched-diversity OOD score (Table~\ref{tab:matched_diversity}) closely matches its own three-seed main-protocol ID mean (Table~\ref{tab:mw_main}), suggesting that camera count and pose diversity may contribute to the apparent OOD advantage. The comparison is not seed-matched. \name remains well ahead of every baseline on the matched set (Table~\ref{tab:matched_diversity}). A harder split varies elevation and distance more widely (Table~\ref{tab:harder_percam_merged}). Results pool four tasks and 720 episodes per method per condition across Table~\ref{tab:mw_main}'s three frozen policy seeds per task, with 10 trials per camera per seed. This camera set differs from the main protocol in Table~\ref{tab:mw_main}, so the results are not directly comparable.

\begin{table}[t]
\centering
\caption{Per-camera success rates on MetaWorld (DiTFlow). Cells: mean$\pm$Bernoulli SE.}
\label{tab:cam_results_tasks_merged}
\scriptsize
\renewcommand{\arraystretch}{0.9}
\setlength{\tabcolsep}{5pt}
\begin{tabular}{@{}l *{6}{c} *{4}{c}@{}}
\toprule
& \multicolumn{6}{c}{\textbf{In-Distribution}} & \multicolumn{4}{c}{\textbf{Out-of-Distribution}} \\
\cmidrule(lr){2-7} \cmidrule(lr){8-11}
& \includegraphics[width=0.066\linewidth,keepaspectratio]{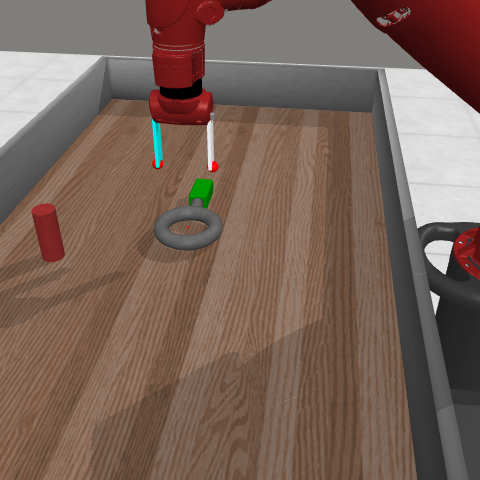}
& \includegraphics[width=0.066\linewidth,keepaspectratio]{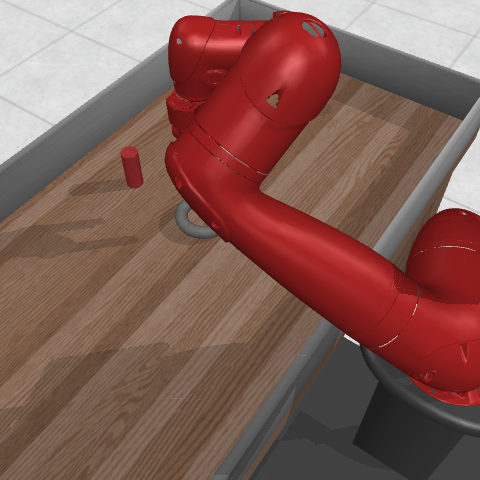}
& \includegraphics[width=0.066\linewidth,keepaspectratio]{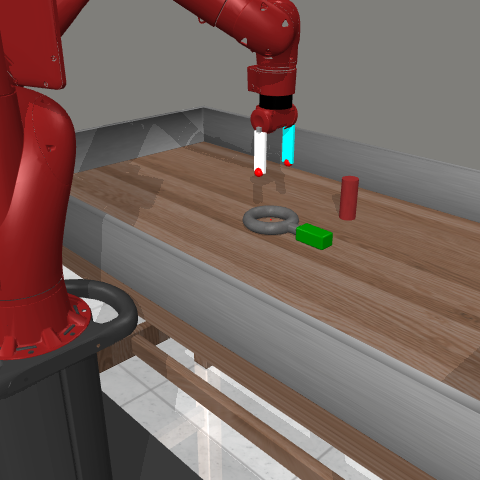}
& \includegraphics[width=0.066\linewidth,keepaspectratio]{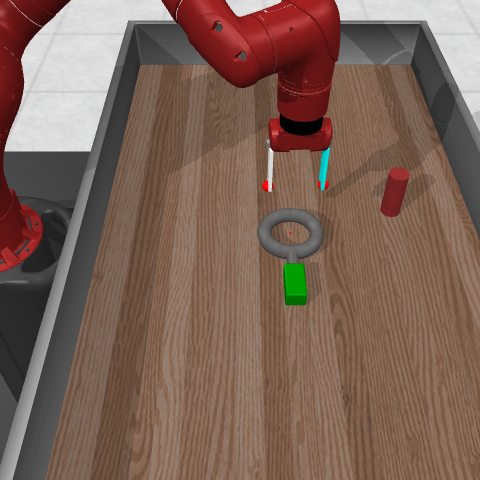}
& \includegraphics[width=0.066\linewidth,keepaspectratio]{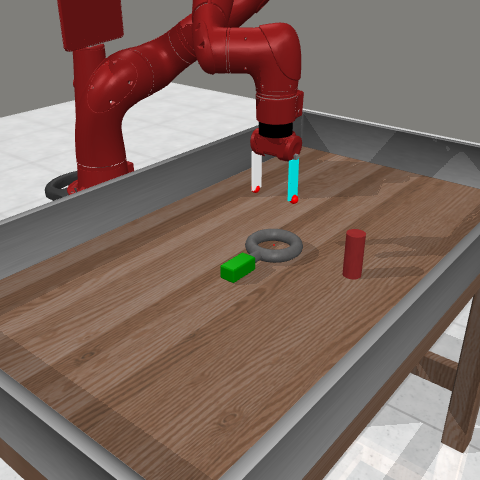}
& \includegraphics[width=0.066\linewidth,keepaspectratio]{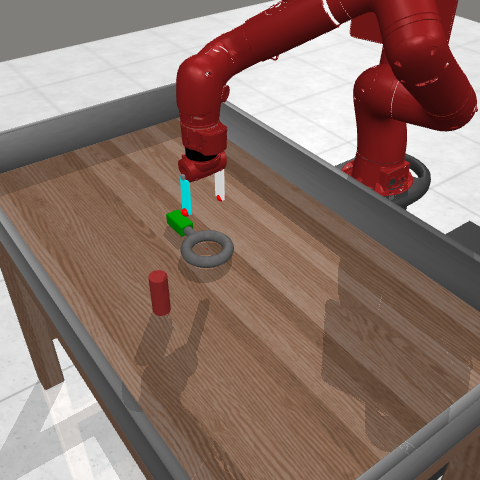}
& \includegraphics[width=0.066\linewidth,keepaspectratio]{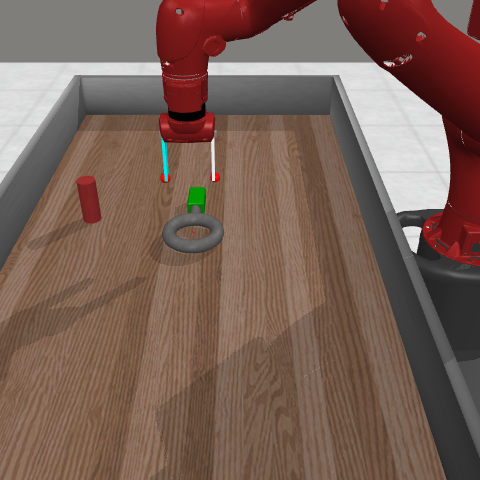}
& \includegraphics[width=0.066\linewidth,keepaspectratio]{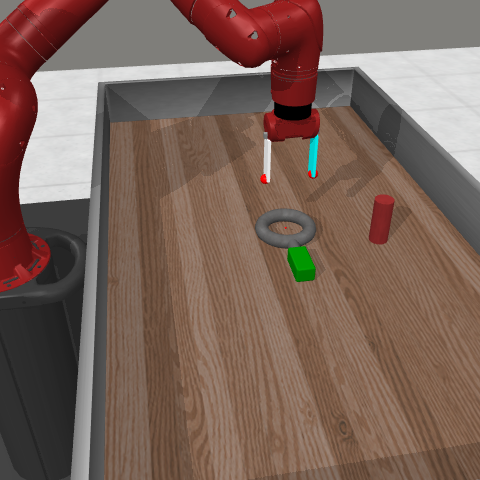}
& \includegraphics[width=0.066\linewidth,keepaspectratio]{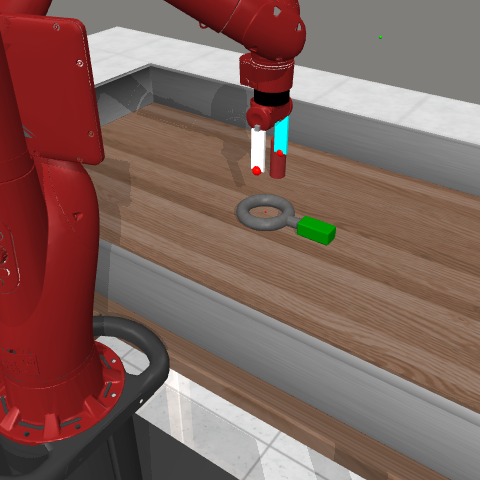}
& \includegraphics[width=0.066\linewidth,keepaspectratio]{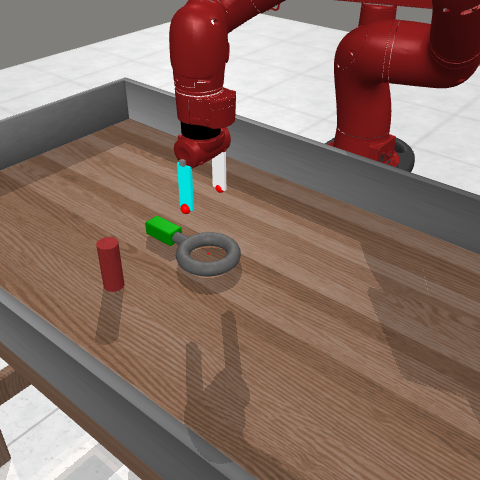} \\[2pt]
\diagbox{\textbf{Method}}{\textbf{Az.}}
  & $8^\circ$ & $35^\circ$ & $136^\circ$ & $180^\circ$ & $219^\circ$ & $324^\circ$ & $0^\circ$ & $170^\circ$ & $125^\circ$ & $310^\circ$ \\
Elevation ($^\circ$) & $-34.4$ & $-51.3$ & $-25.0$ & $-46.4$ & $-27.7$ & $-38.6$ & $-35.0$ & $-35.0$ & $-35.0$ & $-35.0$ \\
Distance (m) & $1.11$ & $1.30$ & $1.30$ & $1.16$ & $1.39$ & $1.49$ & $1.25$ & $1.25$ & $1.25$ & $1.25$ \\
\midrule
\multicolumn{11}{l}{\textit{Assembly}} \\
ResNet &$0.00{\pm}0.00$ &$0.00{\pm}0.00$ &$0.33{\pm}0.09$ &$0.00{\pm}0.00$ &$0.00{\pm}0.00$ &$0.00{\pm}0.00$ &$0.00{\pm}0.00$ &$0.00{\pm}0.00$ &$0.03{\pm}0.03$ &$0.00{\pm}0.00$ \\
VC-1 &$0.00{\pm}0.00$ &$0.00{\pm}0.00$ &$0.10{\pm}0.05$ &$0.00{\pm}0.00$ &$0.00{\pm}0.00$ &$0.00{\pm}0.00$ &$0.00{\pm}0.00$ &$0.00{\pm}0.00$ &$0.07{\pm}0.05$ &$0.00{\pm}0.00$ \\
DINOv2 &$0.00{\pm}0.00$ &$0.00{\pm}0.00$ &$0.40{\pm}0.09$ &$0.00{\pm}0.00$ &$0.00{\pm}0.00$ &$0.00{\pm}0.00$ &$0.00{\pm}0.00$ &$0.00{\pm}0.00$ &$0.10{\pm}0.05$ &$0.00{\pm}0.00$ \\
V-JEPA2 &$0.00{\pm}0.00$ &$0.00{\pm}0.00$ &$0.17{\pm}0.07$ &$0.00{\pm}0.00$ &$0.00{\pm}0.00$ &$0.00{\pm}0.00$ &$0.00{\pm}0.00$ &$0.00{\pm}0.00$ &$0.00{\pm}0.00$ &$0.00{\pm}0.00$ \\
DynaMo &$0.00{\pm}0.00$ &$0.00{\pm}0.00$ &$0.17{\pm}0.07$ &$0.00{\pm}0.00$ &$0.00{\pm}0.00$ &$0.00{\pm}0.00$ &$0.00{\pm}0.00$ &$0.00{\pm}0.00$ &$0.00{\pm}0.00$ &$0.00{\pm}0.00$ \\
ReViWo &$0.27{\pm}0.08$ &$\mathbf{0.37{\pm}0.09}$ &$0.40{\pm}0.09$ &$0.27{\pm}0.08$ &$0.37{\pm}0.09$ &$0.20{\pm}0.07$ &$0.03{\pm}0.03$ &$0.37{\pm}0.09$ &$0.00{\pm}0.00$ &$0.00{\pm}0.00$ \\
VILA &$0.07{\pm}0.05$ &$0.00{\pm}0.00$ &$0.13{\pm}0.06$ &$0.00{\pm}0.00$ &$0.00{\pm}0.00$ &$0.00{\pm}0.00$ &$0.00{\pm}0.00$ &$0.00{\pm}0.00$ &$0.00{\pm}0.00$ &$0.00{\pm}0.00$ \\
\rowblue\name &$\mathbf{0.40{\pm}0.09}$ &$\mathbf{0.37{\pm}0.09}$ &$\mathbf{0.57{\pm}0.09}$ &$\mathbf{0.40{\pm}0.09}$ &$\mathbf{0.43{\pm}0.09}$ &$\mathbf{0.37{\pm}0.09}$ &$\mathbf{0.50{\pm}0.09}$ &$\mathbf{0.47{\pm}0.09}$ &$\mathbf{0.33{\pm}0.09}$ &$\mathbf{0.47{\pm}0.09}$ \\
\midrule
\multicolumn{11}{l}{\textit{Door Open}} \\
ResNet &$0.00{\pm}0.00$ &$0.00{\pm}0.00$ &$\mathbf{0.97{\pm}0.03}$ &$0.00{\pm}0.00$ &$0.00{\pm}0.00$ &$0.00{\pm}0.00$ &$0.00{\pm}0.00$ &$0.00{\pm}0.00$ &$0.00{\pm}0.00$ &$0.00{\pm}0.00$ \\
VC-1 &$0.03{\pm}0.03$ &$0.00{\pm}0.00$ &$0.83{\pm}0.07$ &$0.00{\pm}0.00$ &$0.00{\pm}0.00$ &$0.00{\pm}0.00$ &$0.00{\pm}0.00$ &$0.00{\pm}0.00$ &$\mathbf{0.83{\pm}0.07}$ &$0.00{\pm}0.00$ \\
DINOv2 &$0.00{\pm}0.00$ &$0.00{\pm}0.00$ &$0.77{\pm}0.08$ &$0.00{\pm}0.00$ &$0.00{\pm}0.00$ &$0.00{\pm}0.00$ &$0.00{\pm}0.00$ &$0.00{\pm}0.00$ &$0.00{\pm}0.00$ &$0.00{\pm}0.00$ \\
V-JEPA2 &$0.00{\pm}0.00$ &$0.00{\pm}0.00$ &$0.60{\pm}0.09$ &$0.00{\pm}0.00$ &$0.00{\pm}0.00$ &$0.00{\pm}0.00$ &$0.00{\pm}0.00$ &$0.00{\pm}0.00$ &$0.00{\pm}0.00$ &$0.00{\pm}0.00$ \\
DynaMo &$0.00{\pm}0.00$ &$0.00{\pm}0.00$ &$0.60{\pm}0.09$ &$0.00{\pm}0.00$ &$0.00{\pm}0.00$ &$0.00{\pm}0.00$ &$0.00{\pm}0.00$ &$0.00{\pm}0.00$ &$0.00{\pm}0.00$ &$0.00{\pm}0.00$ \\
ReViWo &$0.50{\pm}0.09$ &$0.17{\pm}0.07$ &$0.47{\pm}0.09$ &$0.37{\pm}0.09$ &$0.47{\pm}0.09$ &$\mathbf{0.57{\pm}0.09}$ &$0.33{\pm}0.09$ &$0.27{\pm}0.08$ &$0.00{\pm}0.00$ &$0.00{\pm}0.00$ \\
VILA &$\mathbf{0.83{\pm}0.07}$ &$0.00{\pm}0.00$ &$\mathbf{0.97{\pm}0.03}$ &$0.53{\pm}0.09$ &$0.00{\pm}0.00$ &$0.43{\pm}0.09$ &$0.13{\pm}0.06$ &$0.27{\pm}0.08$ &$0.47{\pm}0.09$ &$0.00{\pm}0.00$ \\
\rowblue\name &$0.77{\pm}0.08$ &$\mathbf{0.67{\pm}0.09}$ &$0.67{\pm}0.09$ &$\mathbf{0.63{\pm}0.09}$ &$\mathbf{0.67{\pm}0.09}$ &$0.37{\pm}0.09$ &$\mathbf{0.67{\pm}0.09}$ &$\mathbf{0.50{\pm}0.09}$ &$0.60{\pm}0.09$ &$\mathbf{0.83{\pm}0.07}$ \\
\midrule
\multicolumn{11}{l}{\textit{Drawer Close}} \\
ResNet &$0.60{\pm}0.09$ &$\mathbf{1.00{\pm}0.00}$ &$\mathbf{1.00{\pm}0.00}$ &$\mathbf{1.00{\pm}0.00}$ &$0.03{\pm}0.03$ &$0.00{\pm}0.00$ &$0.80{\pm}0.07$ &$0.30{\pm}0.08$ &$0.00{\pm}0.00$ &$\mathbf{1.00{\pm}0.00}$ \\
VC-1 &$0.83{\pm}0.07$ &$0.00{\pm}0.00$ &$0.97{\pm}0.03$ &$0.97{\pm}0.03$ &$0.00{\pm}0.00$ &$0.00{\pm}0.00$ &$0.40{\pm}0.09$ &$0.00{\pm}0.00$ &$\mathbf{1.00{\pm}0.00}$ &$0.77{\pm}0.08$ \\
DINOv2 &$0.00{\pm}0.00$ &$0.43{\pm}0.09$ &$\mathbf{1.00{\pm}0.00}$ &$0.43{\pm}0.09$ &$\mathbf{0.90{\pm}0.05}$ &$0.07{\pm}0.05$ &$\mathbf{1.00{\pm}0.00}$ &$\mathbf{1.00{\pm}0.00}$ &$0.87{\pm}0.06$ &$0.03{\pm}0.03$ \\
V-JEPA2 &$0.90{\pm}0.05$ &$0.97{\pm}0.03$ &$\mathbf{1.00{\pm}0.00}$ &$0.90{\pm}0.05$ &$0.53{\pm}0.09$ &$0.73{\pm}0.08$ &$0.87{\pm}0.06$ &$0.93{\pm}0.05$ &$\mathbf{1.00{\pm}0.00}$ &$0.50{\pm}0.09$ \\
DynaMo &$0.90{\pm}0.05$ &$0.00{\pm}0.00$ &$\mathbf{1.00{\pm}0.00}$ &$0.00{\pm}0.00$ &$0.00{\pm}0.00$ &$\mathbf{0.97{\pm}0.03}$ &$0.30{\pm}0.08$ &$0.33{\pm}0.09$ &$\mathbf{1.00{\pm}0.00}$ &$\mathbf{1.00{\pm}0.00}$ \\
ReViWo &$\mathbf{0.93{\pm}0.05}$ &$0.83{\pm}0.07$ &$0.97{\pm}0.03$ &$0.93{\pm}0.05$ &$0.87{\pm}0.06$ &$0.83{\pm}0.07$ &$0.90{\pm}0.05$ &$0.83{\pm}0.07$ &$0.80{\pm}0.07$ &$\mathbf{1.00{\pm}0.00}$ \\
VILA &$0.43{\pm}0.09$ &$0.00{\pm}0.00$ &$\mathbf{1.00{\pm}0.00}$ &$0.17{\pm}0.07$ &$0.00{\pm}0.00$ &$0.03{\pm}0.03$ &$0.00{\pm}0.00$ &$0.00{\pm}0.00$ &$0.00{\pm}0.00$ &$0.07{\pm}0.05$ \\
\rowblue\name &$\mathbf{0.93{\pm}0.05}$ &$0.90{\pm}0.05$ &$0.97{\pm}0.03$ &$0.87{\pm}0.06$ &$0.83{\pm}0.07$ &$0.90{\pm}0.05$ &$0.90{\pm}0.05$ &$0.80{\pm}0.07$ &$0.93{\pm}0.05$ &$0.93{\pm}0.05$ \\
\midrule
\multicolumn{11}{l}{\textit{Window Open}} \\
ResNet &$0.00{\pm}0.00$ &$0.00{\pm}0.00$ &$\mathbf{1.00{\pm}0.00}$ &$0.00{\pm}0.00$ &$0.00{\pm}0.00$ &$0.00{\pm}0.00$ &$0.00{\pm}0.00$ &$0.00{\pm}0.00$ &$0.07{\pm}0.05$ &$0.00{\pm}0.00$ \\
VC-1 &$0.00{\pm}0.00$ &$0.00{\pm}0.00$ &$0.67{\pm}0.09$ &$0.00{\pm}0.00$ &$0.23{\pm}0.08$ &$0.00{\pm}0.00$ &$0.00{\pm}0.00$ &$0.00{\pm}0.00$ &$0.40{\pm}0.09$ &$0.00{\pm}0.00$ \\
DINOv2 &$0.00{\pm}0.00$ &$0.00{\pm}0.00$ &$0.83{\pm}0.07$ &$0.00{\pm}0.00$ &$0.00{\pm}0.00$ &$0.00{\pm}0.00$ &$0.00{\pm}0.00$ &$0.00{\pm}0.00$ &$\mathbf{0.83{\pm}0.07}$ &$0.00{\pm}0.00$ \\
V-JEPA2 &$0.00{\pm}0.00$ &$0.00{\pm}0.00$ &$0.40{\pm}0.09$ &$0.00{\pm}0.00$ &$0.00{\pm}0.00$ &$0.00{\pm}0.00$ &$0.00{\pm}0.00$ &$0.00{\pm}0.00$ &$0.00{\pm}0.00$ &$0.00{\pm}0.00$ \\
DynaMo &$0.07{\pm}0.05$ &$0.00{\pm}0.00$ &$0.47{\pm}0.09$ &$0.00{\pm}0.00$ &$0.00{\pm}0.00$ &$0.00{\pm}0.00$ &$0.00{\pm}0.00$ &$0.00{\pm}0.00$ &$0.30{\pm}0.08$ &$0.00{\pm}0.00$ \\
ReViWo &$\mathbf{0.50{\pm}0.09}$ &$\mathbf{0.63{\pm}0.09}$ &$0.63{\pm}0.09$ &$0.27{\pm}0.08$ &$0.47{\pm}0.09$ &$\mathbf{0.67{\pm}0.09}$ &$0.27{\pm}0.08$ &$0.20{\pm}0.07$ &$0.07{\pm}0.05$ &$0.50{\pm}0.09$ \\
VILA &$0.00{\pm}0.00$ &$0.17{\pm}0.07$ &$0.37{\pm}0.09$ &$0.37{\pm}0.09$ &$0.00{\pm}0.00$ &$0.13{\pm}0.06$ &$0.07{\pm}0.05$ &$0.47{\pm}0.09$ &$0.00{\pm}0.00$ &$0.00{\pm}0.00$ \\
\rowblue\name &$0.40{\pm}0.09$ &$0.53{\pm}0.09$ &$0.67{\pm}0.09$ &$\mathbf{0.43{\pm}0.09}$ &$\mathbf{0.60{\pm}0.09}$ &$0.47{\pm}0.09$ &$\mathbf{0.50{\pm}0.09}$ &$\mathbf{0.60{\pm}0.09}$ &$0.40{\pm}0.09$ &$\mathbf{0.77{\pm}0.08}$ \\
\bottomrule
\end{tabular}
\end{table}
\FloatBarrier

\begin{table}[!ht]
\centering
\caption{Harder-split per-camera success: centered vs.\ shifted aim point (DiTFlow). Centered aim point $(0,\,0.5,\,0)$.}
\label{tab:harder_percam_merged}
\scriptsize
\renewcommand{\arraystretch}{0.88}
\setlength{\tabcolsep}{2pt}
\begin{tabular}{@{}l *{6}{c} *{6}{c}@{}}
\toprule
& \multicolumn{6}{c}{\textbf{Centered}} & \multicolumn{6}{c}{\textbf{Shifted}} \\
\cmidrule(lr){2-7} \cmidrule(lr){8-13}
& \includegraphics[width=0.055\linewidth,keepaspectratio]{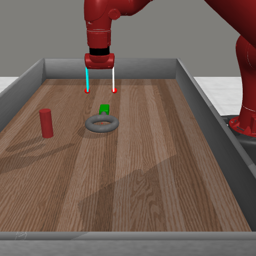} & \includegraphics[width=0.055\linewidth,keepaspectratio]{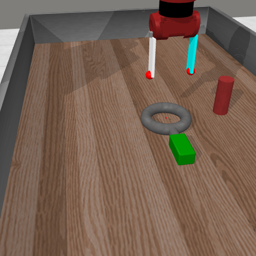} & \includegraphics[width=0.055\linewidth,keepaspectratio]{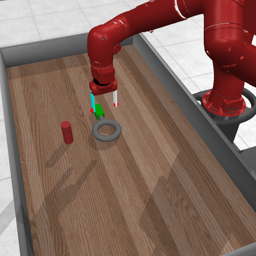} & \includegraphics[width=0.055\linewidth,keepaspectratio]{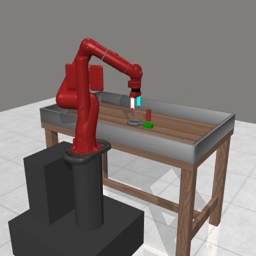} & \includegraphics[width=0.055\linewidth,keepaspectratio]{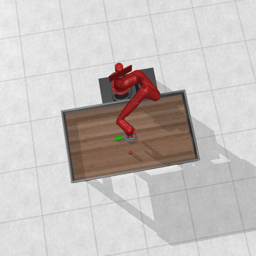} & \includegraphics[width=0.055\linewidth,keepaspectratio]{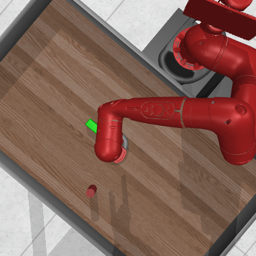} & \includegraphics[width=0.055\linewidth,keepaspectratio]{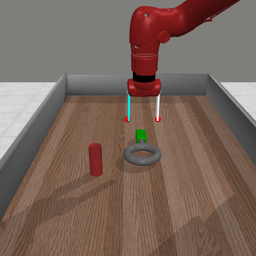} & \includegraphics[width=0.055\linewidth,keepaspectratio]{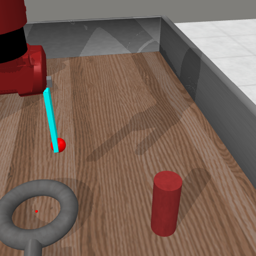} & \includegraphics[width=0.055\linewidth,keepaspectratio]{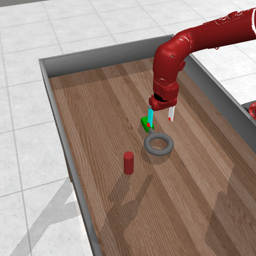} & \includegraphics[width=0.055\linewidth,keepaspectratio]{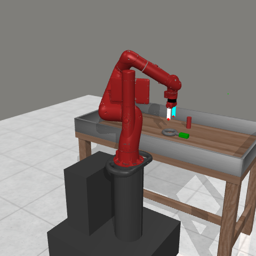} & \includegraphics[width=0.055\linewidth,keepaspectratio]{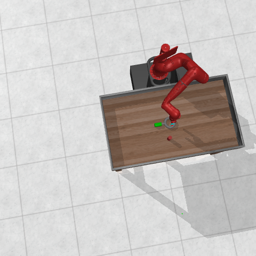} & \includegraphics[width=0.055\linewidth,keepaspectratio]{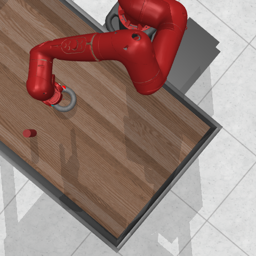} \\[2pt]
& \multicolumn{3}{c}{Interpolation} & \multicolumn{3}{c}{Extrapolation} & \multicolumn{3}{c}{Interpolation} & \multicolumn{3}{c}{Extrapolation} \\
\cmidrule(lr){2-4} \cmidrule(lr){5-7} \cmidrule(lr){8-10} \cmidrule(lr){11-13}
\textbf{Method} & $0^\circ$ & $170^\circ$ & $340^\circ$ & $125^\circ$ & $260^\circ$ & $310^\circ$ & $0^\circ$ & $170^\circ$ & $340^\circ$ & $125^\circ$ & $260^\circ$ & $310^\circ$ \\
Elevation ($^\circ$) & $-25$ & $-35$ & $-45$ & $-20$ & $-80$ & $-90$ & $-25$ & $-35$ & $-45$ & $-20$ & $-80$ & $-90$ \\
Distance (m) & $1.2$ & $0.8$ & $1.4$ & $2.5$ & $3.5$ & $1.5$ & $1.2$ & $0.8$ & $1.4$ & $2.5$ & $3.5$ & $1.5$ \\
Offset $(\Delta x,\Delta y)$ (m) & & & & & & & $(0.15,0.15)$ & $(-0.30,0.30)$ & $(0.12,0.20)$ & $(-0.25,-0.15)$ & $(0.45,0.05)$ & $(-0.35,0.00)$ \\
\midrule
\multicolumn{13}{l}{\textit{Assembly}} \\
ResNet & $0.00$ & $0.00$ & $0.00$ & $0.00$ & $0.00$ & $0.00$ & $0.00$ & $0.00$ & $0.00$ & $0.00$ & $0.00$ & $0.00$ \\
VC-1 & $0.00$ & $0.00$ & $0.00$ & $0.00$ & $0.00$ & $0.00$ & $0.00$ & $0.00$ & $0.00$ & $0.00$ & $0.00$ & $0.00$ \\
DINOv2 & $0.00$ & $0.00$ & $0.00$ & $0.00$ & $0.00$ & $0.00$ & $0.00$ & $0.00$ & $0.00$ & $0.00$ & $0.00$ & $0.00$ \\
V-JEPA2 & $0.00$ & $0.00$ & $0.00$ & $0.00$ & $0.00$ & $0.00$ & $0.00$ & $0.00$ & $0.00$ & $0.00$ & $0.00$ & $0.00$ \\
DynaMo & $0.00$ & $0.00$ & $0.00$ & $0.00$ & $0.00$ & $0.00$ & $0.00$ & $0.00$ & $0.00$ & $0.00$ & $0.00$ & $0.00$ \\
ReViWo & $0.33$ & $0.00$ & $0.23$ & $0.00$ & $0.00$ & $0.00$ & $0.00$ & $0.00$ & $0.00$ & $0.00$ & $0.00$ & $0.00$ \\
VILA & $0.00$ & $0.00$ & $0.00$ & $0.00$ & $0.00$ & $0.00$ & $0.00$ & $0.00$ & $0.00$ & $0.00$ & $0.00$ & $0.00$ \\
\rowblue\name & $\mathbf{0.47}$ & $\mathbf{0.23}$ & $\mathbf{0.50}$ & $\mathbf{0.07}$ & $0.00$ & $\mathbf{0.10}$ & $\mathbf{0.07}$ & $0.00$ & $\mathbf{0.57}$ & $\mathbf{0.07}$ & $0.00$ & $0.00$ \\
\midrule
\multicolumn{13}{l}{\textit{Door Open}} \\
ResNet & $0.00$ & $0.00$ & $0.00$ & $0.00$ & $0.00$ & $0.00$ & $0.00$ & $0.00$ & $0.00$ & $0.00$ & $0.00$ & $0.00$ \\
VC-1 & $0.00$ & $0.00$ & $0.00$ & $0.00$ & $0.00$ & $0.00$ & $0.00$ & $0.00$ & $0.00$ & $0.07$ & $0.00$ & $0.00$ \\
DINOv2 & $0.00$ & $0.00$ & $0.00$ & $0.00$ & $0.00$ & $0.00$ & $0.00$ & $0.00$ & $0.00$ & $0.00$ & $0.00$ & $0.00$ \\
V-JEPA2 & $0.00$ & $0.00$ & $0.00$ & $0.00$ & $0.00$ & $0.00$ & $0.00$ & $0.00$ & $0.00$ & $0.00$ & $0.00$ & $0.00$ \\
DynaMo & $0.00$ & $0.00$ & $0.00$ & $0.00$ & $0.00$ & $0.00$ & $0.00$ & $0.00$ & $0.00$ & $0.00$ & $0.00$ & $0.00$ \\
ReViWo & $\mathbf{0.73}$ & $0.33$ & $0.30$ & $0.00$ & $0.00$ & $0.00$ & $0.03$ & $0.00$ & $0.03$ & $0.00$ & $0.00$ & $0.00$ \\
VILA & $0.43$ & $0.00$ & $0.20$ & $0.00$ & $0.00$ & $0.00$ & $0.33$ & $0.00$ & $0.40$ & $0.00$ & $0.00$ & $0.00$ \\
\rowblue\name & $0.60$ & $\mathbf{0.43}$ & $\mathbf{0.67}$ & $\mathbf{0.33}$ & $\mathbf{0.33}$ & $\mathbf{0.73}$ & $\mathbf{0.70}$ & $\mathbf{0.40}$ & $\mathbf{0.73}$ & $\mathbf{0.37}$ & $\mathbf{0.30}$ & $\mathbf{0.23}$ \\
\midrule
\multicolumn{13}{l}{\textit{Drawer Close}} \\
ResNet & $0.07$ & $0.43$ & $0.77$ & $0.00$ & $0.37$ & $0.97$ & $0.33$ & $0.07$ & $\mathbf{0.93}$ & $0.00$ & $\mathbf{1.00}$ & $0.00$ \\
VC-1 & $0.73$ & $0.00$ & $0.00$ & $0.27$ & $0.03$ & $0.00$ & $0.77$ & $0.60$ & $0.00$ & $0.23$ & $0.00$ & $0.00$ \\
DINOv2 & $\mathbf{1.00}$ & $0.00$ & $0.47$ & $0.47$ & $0.10$ & $\mathbf{1.00}$ & $\mathbf{1.00}$ & $0.00$ & $0.10$ & $\mathbf{0.97}$ & $0.00$ & $0.20$ \\
V-JEPA2 & $0.33$ & $\mathbf{1.00}$ & $\mathbf{1.00}$ & $0.07$ & $0.03$ & $0.97$ & $0.13$ & $0.03$ & $0.20$ & $0.00$ & $0.03$ & $0.60$ \\
DynaMo & $0.13$ & $0.17$ & $\mathbf{1.00}$ & $0.80$ & $0.07$ & $0.00$ & $0.47$ & $0.70$ & $0.03$ & $0.47$ & $0.03$ & $\mathbf{0.97}$ \\
ReViWo & $0.80$ & $0.77$ & $0.90$ & $0.27$ & $0.03$ & $0.60$ & $0.13$ & $0.10$ & $0.37$ & $0.23$ & $0.07$ & $0.03$ \\
VILA & $0.20$ & $0.27$ & $0.10$ & $0.00$ & $0.00$ & $0.00$ & $0.40$ & $0.00$ & $0.00$ & $0.00$ & $0.00$ & $0.00$ \\
\rowblue\name & $0.90$ & $0.93$ & $0.93$ & $\mathbf{0.87}$ & $\mathbf{0.87}$ & $0.90$ & $\mathbf{1.00}$ & $\mathbf{0.93}$ & $0.87$ & $0.93$ & $0.87$ & $0.87$ \\
\midrule
\multicolumn{13}{l}{\textit{Window Open}} \\
ResNet & $0.00$ & $0.13$ & $0.00$ & $0.00$ & $0.00$ & $0.00$ & $0.00$ & $0.00$ & $0.00$ & $0.00$ & $0.00$ & $0.00$ \\
VC-1 & $0.00$ & $0.00$ & $0.00$ & $0.00$ & $0.00$ & $0.00$ & $\mathbf{0.50}$ & $0.00$ & $0.00$ & $0.00$ & $0.00$ & $0.00$ \\
DINOv2 & $0.00$ & $0.00$ & $0.00$ & $0.00$ & $0.00$ & $0.00$ & $0.00$ & $0.10$ & $0.00$ & $0.00$ & $0.00$ & $0.00$ \\
V-JEPA2 & $0.23$ & $0.00$ & $0.00$ & $0.00$ & $0.00$ & $0.00$ & $0.00$ & $0.03$ & $0.00$ & $0.00$ & $0.00$ & $0.00$ \\
DynaMo & $0.23$ & $0.00$ & $0.00$ & $0.00$ & $0.00$ & $0.00$ & $0.10$ & $0.00$ & $0.00$ & $0.00$ & $0.00$ & $0.00$ \\
ReViWo & $0.40$ & $0.13$ & $\mathbf{0.47}$ & $0.00$ & $0.00$ & $0.13$ & $0.17$ & $0.17$ & $0.17$ & $0.00$ & $0.00$ & $0.00$ \\
VILA & $0.43$ & $0.13$ & $0.00$ & $0.00$ & $0.00$ & $0.00$ & $0.20$ & $0.00$ & $0.00$ & $0.00$ & $0.00$ & $0.00$ \\
\rowblue\name & $\mathbf{0.67}$ & $\mathbf{0.57}$ & $0.37$ & $\mathbf{0.60}$ & $\mathbf{0.40}$ & $\mathbf{0.57}$ & $\mathbf{0.50}$ & $\mathbf{0.63}$ & $\mathbf{0.40}$ & $\mathbf{0.77}$ & $\mathbf{0.43}$ & $\mathbf{0.53}$ \\
\bottomrule
\end{tabular}
\end{table}

\enlargethispage{\baselineskip}
\subsection{Per-Camera Results by Task}
\label{app:mw_per_camera}

Baselines often succeed away from their training camera on drawer-close (Table~\ref{tab:cam_results_tasks_merged}), which also remains forgiving across pretraining-camera configurations (Table~\ref{tab:cam_count}). High success on this task is therefore a limited test of viewpoint robustness. Each camera is evaluated over 30 trials. The ID cameras are encoder-pretraining cameras spanning cluster 1 ($\approx 0^\circ$) and cluster 2 ($\approx 180^\circ$). The policy is trained at $136^\circ$ only.

\vspace{-4pt}
\subsection{Harder-Split Per-Camera Results}
\label{app:harder_per_camera}

Table~\ref{tab:harder_percam_merged} shows the six harder-split cameras and their per-camera success (Section~\ref{sec:ablations}). Each shifted view also applies a small vertical adjustment ($|\Delta z|\le0.15$m, not shown in the table) so the workspace reaches the frame corners.

On the harder centered split, \name's success falls noticeably from interpolation to extrapolation cameras (Table~\ref{tab:harder_percam_merged}), unlike the flat pattern under the main protocol (Section~\ref{sec:main_results_mw}).

\vspace{-4pt}
\section{LIBERO-Goal: Additional Evaluations}
\label{app:libero-goal-evals}

\vspace{-4pt}
\subsection{Per-Camera Success Rates}
\label{app:per_condition_figures}

Table~\ref{tab:libero_percam_merged} gives the per-camera success rates behind Table~\ref{tab:libero_main}, for the policy trained at $\theta_{\mathrm{train}}=0^\circ$. Binomial SEs use 30 trials per camera. Column means reproduce Table~\ref{tab:libero_main}.

\begin{table}[h!]
\centering
\caption{Per-camera success rates on LIBERO-Goal (mean$\pm$SE, \textbf{bold}: best per column, $^\dagger$: outside the encoder pretraining pool). The bold $\pm30^\circ$ headers are beyond the evaluation range and excluded from Table~\ref{tab:libero_main}'s OOD mean.}
\label{tab:libero_percam_merged}
\scriptsize
\renewcommand{\arraystretch}{0.9}
\setlength{\tabcolsep}{2.7pt}
\begin{tabular}{@{}l *{5}{c} *{7}{c}@{}}
\toprule
& \multicolumn{5}{c}{\textbf{In-Distribution}} & \multicolumn{7}{c}{\textbf{Out-of-Distribution}} \\
\cmidrule(lr){2-6} \cmidrule(lr){7-13}
& \includegraphics[width=0.060\linewidth,keepaspectratio]{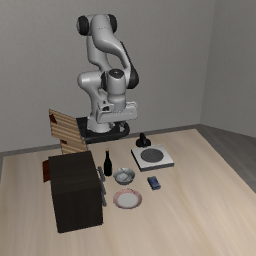}
& \includegraphics[width=0.060\linewidth,keepaspectratio]{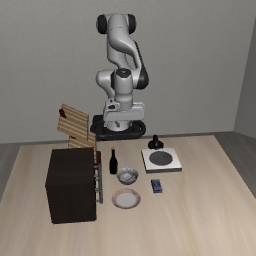}
& \includegraphics[width=0.060\linewidth,keepaspectratio]{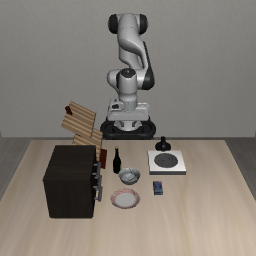}
& \includegraphics[width=0.060\linewidth,keepaspectratio]{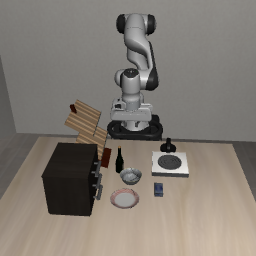}
& \includegraphics[width=0.060\linewidth,keepaspectratio]{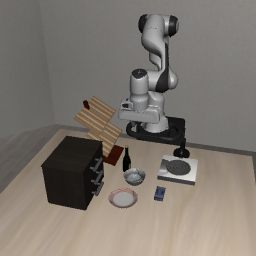}
& \includegraphics[width=0.060\linewidth,keepaspectratio]{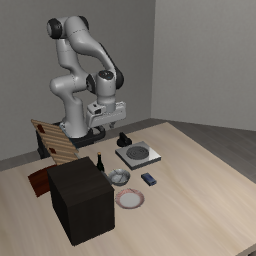}
& \includegraphics[width=0.060\linewidth,keepaspectratio]{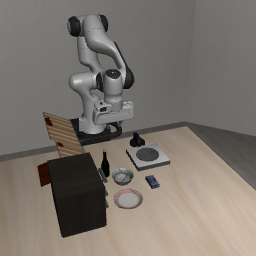}
& \includegraphics[width=0.060\linewidth,keepaspectratio]{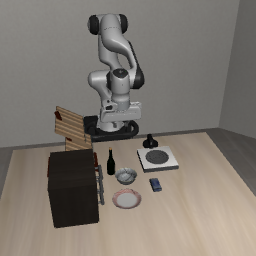}
& \includegraphics[width=0.060\linewidth,keepaspectratio]{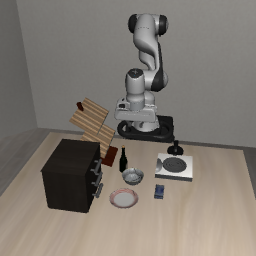}
& \includegraphics[width=0.060\linewidth,keepaspectratio]{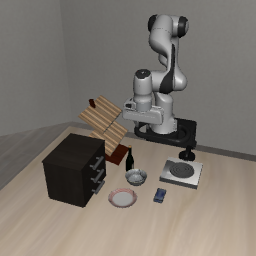}
& \includegraphics[width=0.060\linewidth,keepaspectratio]{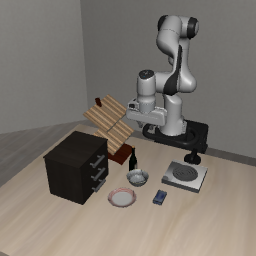}
& \includegraphics[width=0.060\linewidth,keepaspectratio]{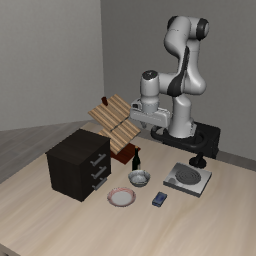} \\[2pt]
\diagbox{\textbf{Method}}{\textbf{Az.}}
  & $-15.45$ & $-5.83$ & $0.00$ & $4.05$ & $15.18$ & $\mathbf{-30^\circ}$ & $-20^{\dagger}$ & $-10^{\dagger}$ & $10^{\dagger}$ & $20^{\dagger}$ & $25^{\dagger}$ & $\mathbf{+30^\circ}$ \\
Elevation ($^\circ$) & $30$ & $30$ & $30$ & $30$ & $30$ & $30$ & $30$ & $30$ & $30$ & $30$ & $30$ & $30$ \\
Distance (m) & $1.3$ & $1.3$ & $1.3$ & $1.3$ & $1.3$ & $1.3$ & $1.3$ & $1.3$ & $1.3$ & $1.3$ & $1.3$ & $1.3$ \\
\midrule
\multicolumn{13}{l}{\small\textit{Pretrained}} \\
ResNet (ImageNet) & $0.07{\pm}0.05$ & $0.07{\pm}0.05$ & $0.57{\pm}0.09$ & $0.17{\pm}0.07$ & $0.07{\pm}0.05$ & $0.00{\pm}0.00$ & $0.00{\pm}0.00$ & $0.07{\pm}0.05$ & $0.07{\pm}0.05$ & $0.10{\pm}0.05$ & $0.03{\pm}0.03$ & $0.07{\pm}0.05$ \\
VC-1 & $0.00{\pm}0.00$ & $0.03{\pm}0.03$ & $0.27{\pm}0.08$ & $0.00{\pm}0.00$ & $0.00{\pm}0.00$ & $0.00{\pm}0.00$ & $0.00{\pm}0.00$ & $0.00{\pm}0.00$ & $0.00{\pm}0.00$ & $0.00{\pm}0.00$ & $0.00{\pm}0.00$ & $0.00{\pm}0.00$ \\
DINOv2 & $0.10{\pm}0.05$ & $0.30{\pm}0.08$ & $\mathbf{0.83{\pm}0.07}$ & $0.23{\pm}0.08$ & $0.07{\pm}0.05$ & $0.00{\pm}0.00$ & $0.07{\pm}0.05$ & $0.17{\pm}0.07$ & $0.13{\pm}0.06$ & $0.00{\pm}0.00$ & $0.00{\pm}0.00$ & $0.00{\pm}0.00$ \\
V-JEPA2 & $0.00{\pm}0.00$ & $0.00{\pm}0.00$ & $0.50{\pm}0.09$ & $0.03{\pm}0.03$ & $0.00{\pm}0.00$ & $0.00{\pm}0.00$ & $0.00{\pm}0.00$ & $0.00{\pm}0.00$ & $0.00{\pm}0.00$ & $0.00{\pm}0.00$ & $0.00{\pm}0.00$ & $0.00{\pm}0.00$ \\
\midrule
\multicolumn{13}{l}{\small\textit{In-Domain SSL}} \\
DynaMo & $0.00{\pm}0.00$ & $0.03{\pm}0.03$ & $0.40{\pm}0.09$ & $0.20{\pm}0.07$ & $0.00{\pm}0.00$ & $0.00{\pm}0.00$ & $0.00{\pm}0.00$ & $0.00{\pm}0.00$ & $0.07{\pm}0.05$ & $0.00{\pm}0.00$ & $0.00{\pm}0.00$ & $0.00{\pm}0.00$ \\
\midrule
\multicolumn{13}{l}{\small\textit{Multi-View / View-Invariant}} \\
ReViWo & $0.67{\pm}0.09$ & $0.60{\pm}0.09$ & $0.70{\pm}0.08$ & $0.67{\pm}0.09$ & $0.60{\pm}0.09$ & $0.00{\pm}0.00$ & $0.47{\pm}0.09$ & $0.73{\pm}0.08$ & $0.70{\pm}0.08$ & $0.60{\pm}0.09$ & $0.00{\pm}0.00$ & $0.07{\pm}0.05$ \\
VILA & $0.23{\pm}0.08$ & $0.40{\pm}0.09$ & $0.53{\pm}0.09$ & $0.43{\pm}0.09$ & $0.40{\pm}0.09$ & $0.00{\pm}0.00$ & $0.40{\pm}0.09$ & $0.30{\pm}0.08$ & $0.40{\pm}0.09$ & $0.47{\pm}0.09$ & $0.03{\pm}0.03$ & $0.00{\pm}0.00$ \\
\midrule
\rowblue\name & $\mathbf{0.87{\pm}0.06}$ & $\mathbf{1.00{\pm}0.00}$ & $0.77{\pm}0.08$ & $\mathbf{0.83{\pm}0.07}$ & $\mathbf{0.90{\pm}0.05}$ & $\mathbf{0.17{\pm}0.07}$ & $\mathbf{0.87{\pm}0.06}$ & $\mathbf{0.80{\pm}0.07}$ & $\mathbf{0.83{\pm}0.07}$ & $\mathbf{0.73{\pm}0.08}$ & $\mathbf{0.67{\pm}0.09}$ & $\mathbf{0.20{\pm}0.07}$ \\
\bottomrule
\end{tabular}
\end{table}

\subsection{Beyond the Evaluation Range}
\label{app:wide_azimuth}

LIBERO-Goal's evaluation cameras span $[-20^\circ, 25^\circ]$ because tabletop objects begin to occlude the workspace past roughly that point (Appendix~\ref{app:angles}). We evaluate two wider cameras at $\pm30^\circ$ to see how performance falls off, folded into Table~\ref{tab:libero_percam_merged}'s bold outer columns.
Success is generally near zero at these wider views. The results do not distinguish an occlusion limit from representation or policy failure, and are not directly comparable to MetaWorld, where the camera can circle the scene freely. \name achieves the highest success in this range (Table~\ref{tab:libero_percam_merged}).

\section{xArm: Additional Evaluations}
\label{app:xarm-evals}

\begin{wrapfigure}[38]{l}{0.515\linewidth}
\centering
\scriptsize
\setlength{\tabcolsep}{1.5pt}
\begin{tabular}{@{}l *{4}{c}@{}}
  \toprule
  & \multicolumn{2}{c}{\textbf{In-Distribution}} & \multicolumn{2}{c}{\textbf{Out-of-Distribution}} \\
  \cmidrule(lr){2-3} \cmidrule(lr){4-5}
  & \includegraphics[width=0.08\textwidth,keepaspectratio]{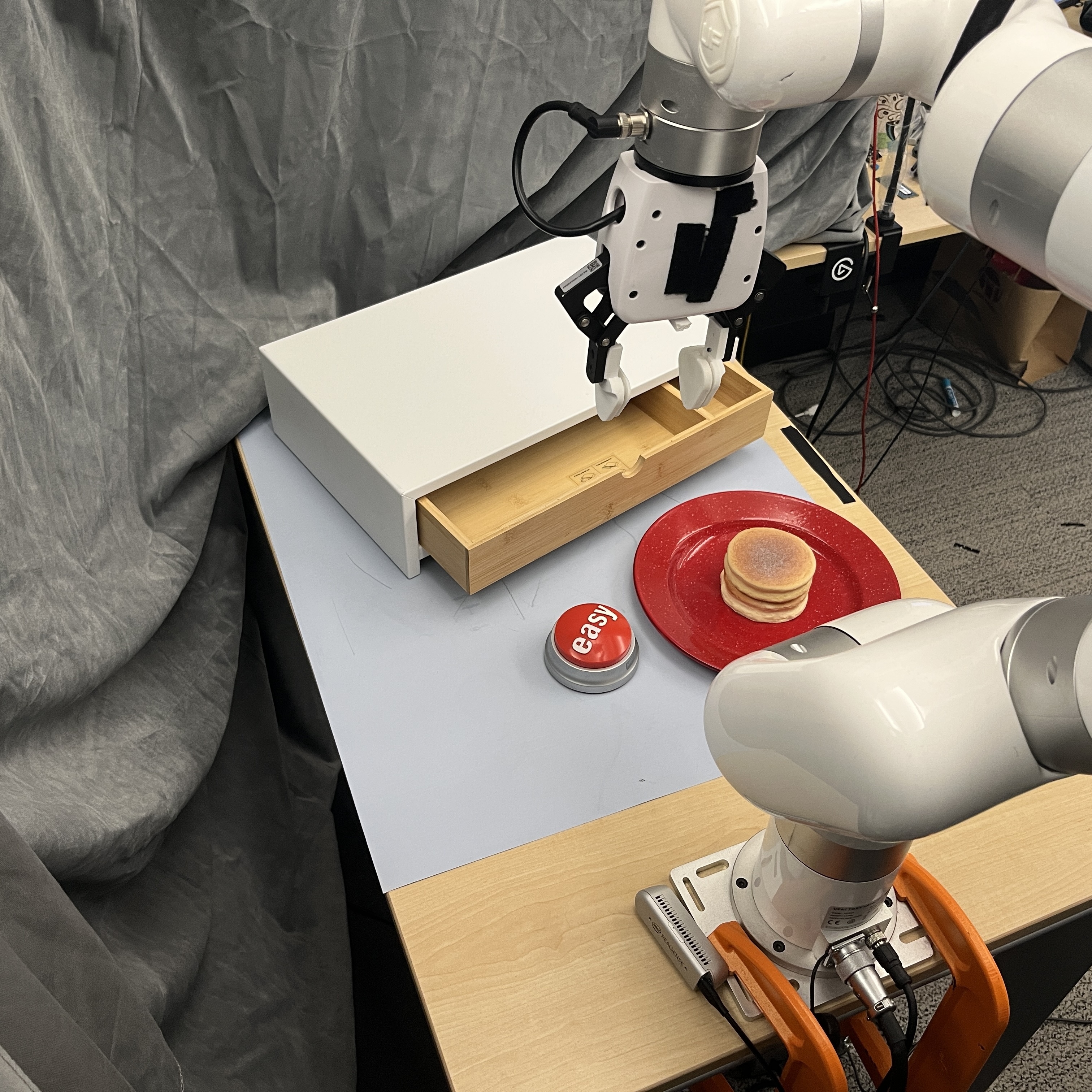}
  & \includegraphics[width=0.08\textwidth,keepaspectratio]{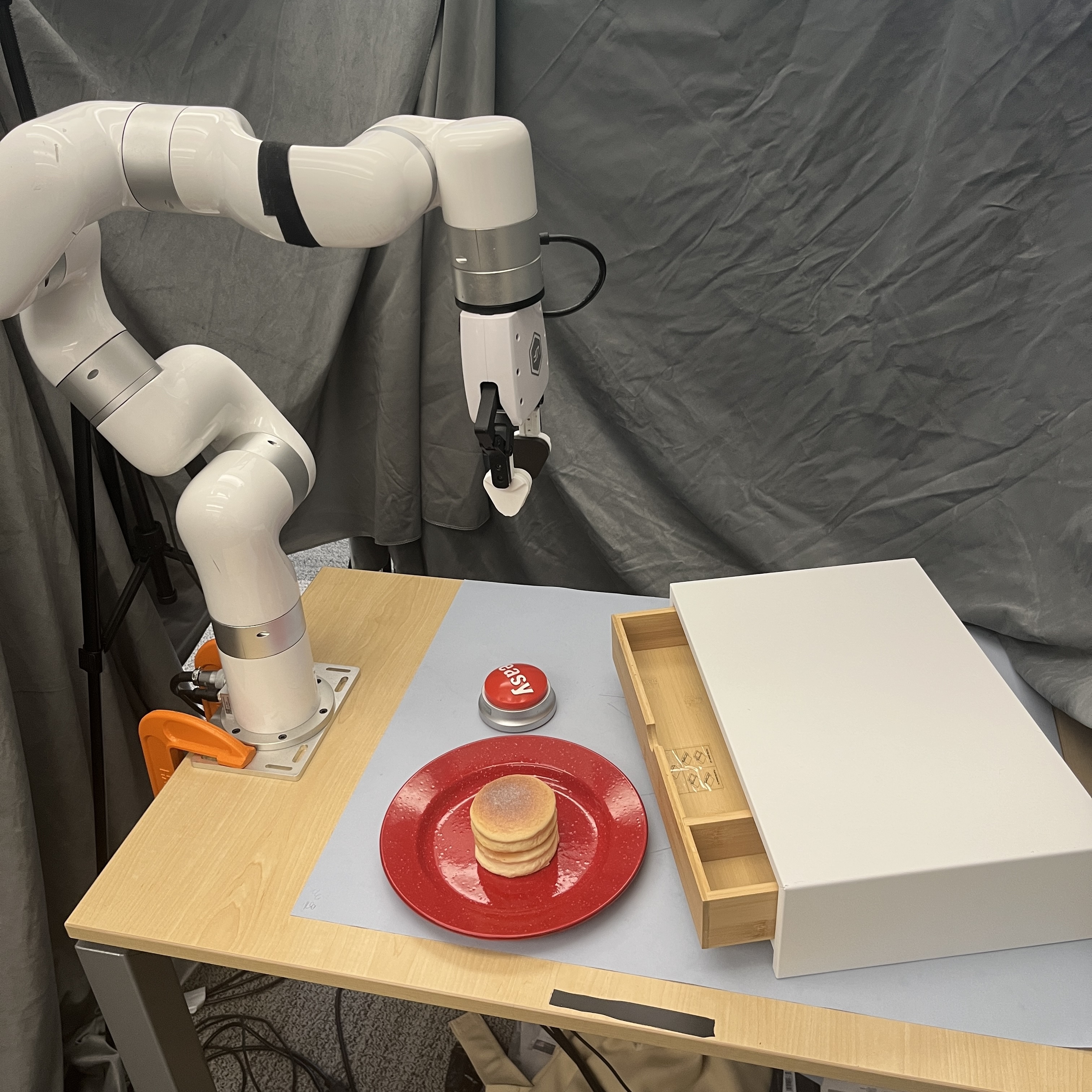}
  & \includegraphics[width=0.08\textwidth,keepaspectratio]{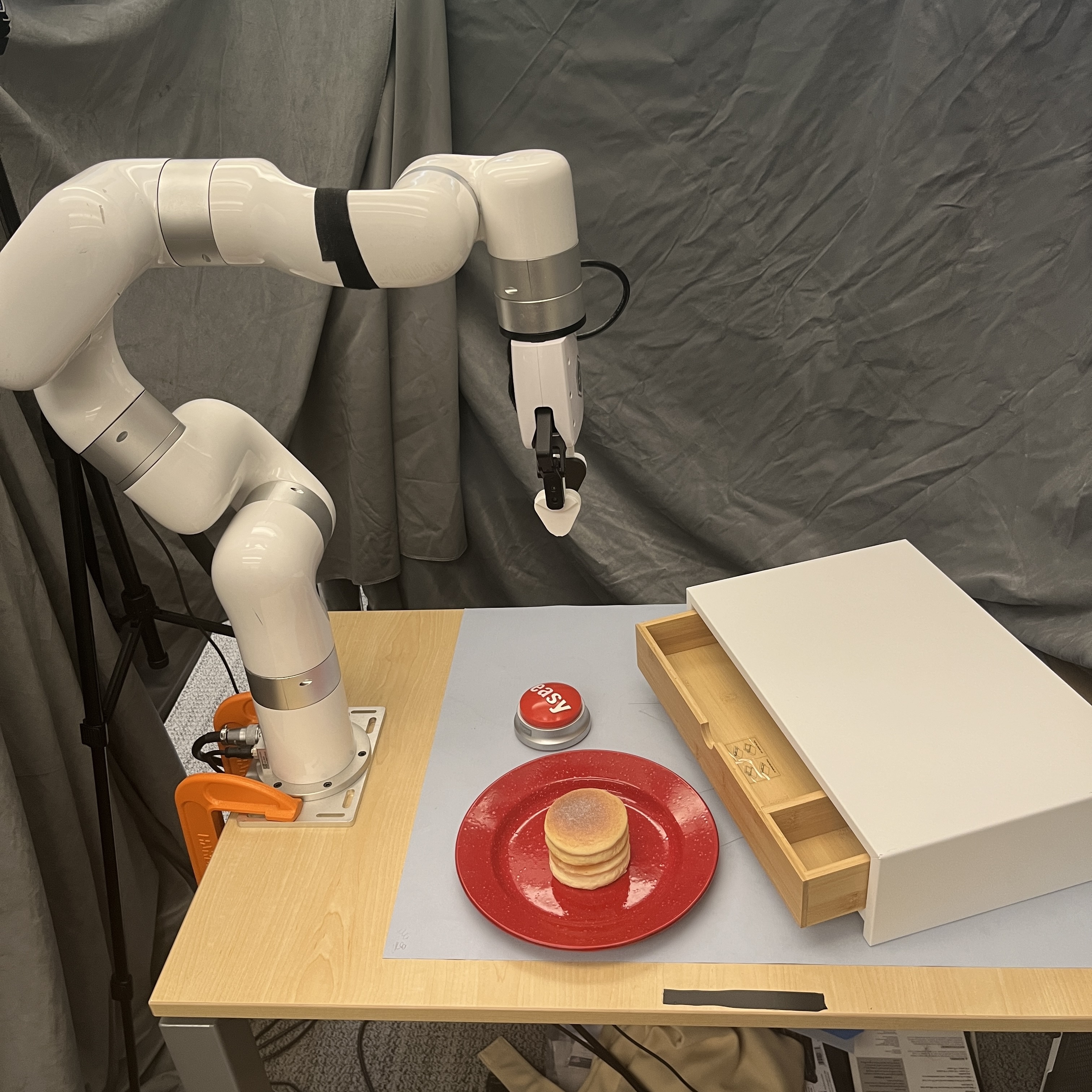}
  & \includegraphics[width=0.08\textwidth,keepaspectratio]{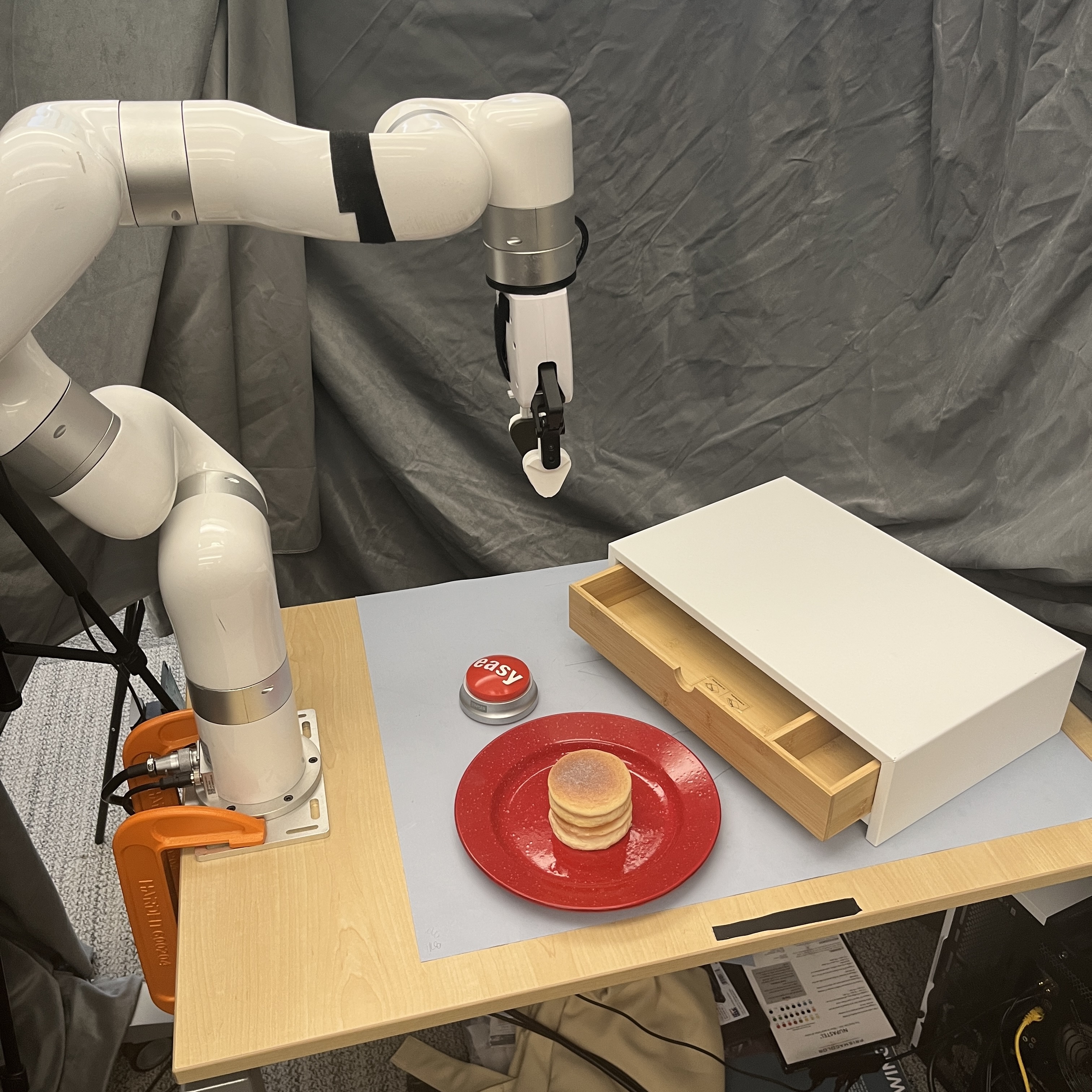} \\[2pt]
  \diagbox{\textbf{Method}}{\textbf{Az.}}
    & $160^\circ$ & $300^\circ$ & $280^\circ$ & $250^\circ$ \\
  Elevation ($^\circ$) & $50$ & $35$ & $37$ & $32$ \\
  \midrule
  \multicolumn{5}{l}{\textit{Button Press}} \\
  DynaMo & $3/10$ & $5/10$ & $1/10$ & $0/10$ \\
  ReViWo & $3/10$ & $4/10$ & $1/10$ & $0/10$ \\
  VILA   & $2/10$ & $5/10$ & $2/10$ & $0/10$ \\
  \rowblue\name & $\mathbf{4/10}$ & $\mathbf{6/10}$ & $\mathbf{4/10}$ & $\mathbf{4/10}$ \\
  \midrule
  \multicolumn{5}{l}{\textit{Pick-and-Place}} \\
  DynaMo & $2/10$ & $3/10$ & $2/10$ & $0/10$ \\
  ReViWo & $\mathbf{4/10}$ & $\mathbf{5/10}$ & $2/10$ & $1/10$ \\
  VILA   & $3/10$ & $\mathbf{5/10}$ & $1/10$ & $1/10$ \\
  \rowblue\name & $3/10$ & $\mathbf{5/10}$ & $\mathbf{4/10}$ & $\mathbf{3/10}$ \\
  \midrule
  \multicolumn{5}{l}{\textit{Drawer Close}} \\
  DynaMo & $3/10$ & $5/10$ & $3/10$ & $4/10$ \\
  ReViWo & $\mathbf{7/10}$ & $\mathbf{10/10}$ & $8/10$ & $6/10$ \\
  VILA   & $2/10$ & $4/10$ & $2/10$ & $1/10$ \\
  \rowblue\name & $\mathbf{7/10}$ & $9/10$ & $\mathbf{10/10}$ & $\mathbf{7/10}$ \\
  \bottomrule
\end{tabular}
\captionof{figure}{
  Per-camera xArm success rates (DiTFlow).
}
\label{fig:xarm_per_camera}
\end{wrapfigure}

Figure~\ref{fig:xarm_per_camera} breaks Table~\ref{tab:xarm}'s pooled success rates down by camera for all four methods. Cells ($n{=}10$ per task and camera) are too small for individual significance tests. Because task and camera difficulty may differ, we use a Cochran--Mantel--Haenszel test across strata instead of pooling counts. OOD, \name's advantage is significant against all three baselines (Table~\ref{tab:xarm_cmh}). ID, it does not differ significantly from ReViWo ($\chi^2{=}0.0$, $p{=}1.0$). Methods reuse object placements (Appendix~\ref{app:xarm}'s $\approx\!5$-position grid), a paired rather than independent design. ID and OOD refer to encoder pretraining cameras, not the policy's single training camera.

\noindent\begin{minipage}{0.46\textwidth}
\centering
\captionof{table}{CMH test of \name's xArm OOD advantage (6 strata: 3 tasks $\times$ 2 OOD cameras).}
\label{tab:xarm_cmh}
\small
\begin{tabular}{l cc}
\toprule
\textbf{Baseline} & $\chi^2$ & \textbf{$p$} \\
\midrule
ReViWo & $7.76$ & $\approx 0.005$ \\
DynaMo & $18.1$ & $\ll 0.001$ \\
VILA   & $22.8$ & $\ll 0.001$ \\
\bottomrule
\end{tabular}
\end{minipage}

\end{document}